%% file: arxiv.tex
\documentclass[10pt,twocolumn,letterpaper]{article}

\usepackage[pagenumbers]{paper}

\input{preamble}

\definecolor{linkblue}{rgb}{0.21,0.49,0.74}
\usepackage[pagebackref,breaklinks,colorlinks,allcolors=linkblue]{hyperref}

\title{LaRenderer: Latent-Space Rendering for Physically-Based Scene Representation}

\author{
  {Sicheng Zhou}$^{1,2}$ \quad
  {Qingcheng Zhao}$^{1,2}$ \quad
  {Ruofan Liang}$^{1,2,\dagger}$ \quad
  {Alec Jacobson}$^{1,2,\dagger}$ \\[4pt]
  $^1$University of Toronto \quad
  $^2$Vector Institute \quad
}

\begin{document}
\maketitle
\input{fig/teaser}
\input{sec/0_abstract}
{\renewcommand{\thefootnote}{$\dagger$}\footnotetext{Joint advising.}}
\input{sec/1_intro}
\input{sec/2_related_works}
\input{sec/3_method}
\input{sec/4_experiments}

\input{sec/5_ablations}

{
    \small
    \bibliographystyle{ieeenat_fullname}
    \bibliography{main}
}

\maketitlesupplementary
\appendix
\setcounter{figure}{0}
\setcounter{table}{0}
\setcounter{equation}{0}
\renewcommand{\thefigure}{S\arabic{figure}}
\renewcommand{\thetable}{S\arabic{table}}
\renewcommand{\theequation}{S\arabic{equation}}
\providecommand{\theHfigure}{supp.\arabic{figure}}
\renewcommand{\theHfigure}{supp.\arabic{figure}}
\providecommand{\theHtable}{supp.\arabic{table}}
\renewcommand{\theHtable}{supp.\arabic{table}}
\providecommand{\theHequation}{supp.\arabic{equation}}
\renewcommand{\theHequation}{supp.\arabic{equation}}
\input{supp/meta}

\end{document}

%% file: preamble.tex
\usepackage{cuted} %

\usepackage{currfile} %

\usepackage{caption} %

\usepackage{xspace}
\usepackage{pdfrender}
\usepackage{booktabs}
\usepackage{multirow}
\usepackage{amsmath,amssymb}
\usepackage{enumitem}

\newcommand{\paper}{LaRenderer\xspace}
\newcommand{\rfone}{RenderFormer\xspace}
\newcommand{\rftwo}{RenderFormer-v2\xspace}

\makeatletter
\renewcommand{\paragraph}{%
  \@startsection{paragraph}{4}{\z@}%
  {1.0ex \@plus 0.2ex \@minus 0.2ex}%
  {-1em}%
  {\normalfont\normalsize\bfseries}%
}
\makeatother

%% file: fig/teaser.tex
\begin{strip}
\vspace*{-12mm}  %
\centering
\includegraphics[width=\linewidth]{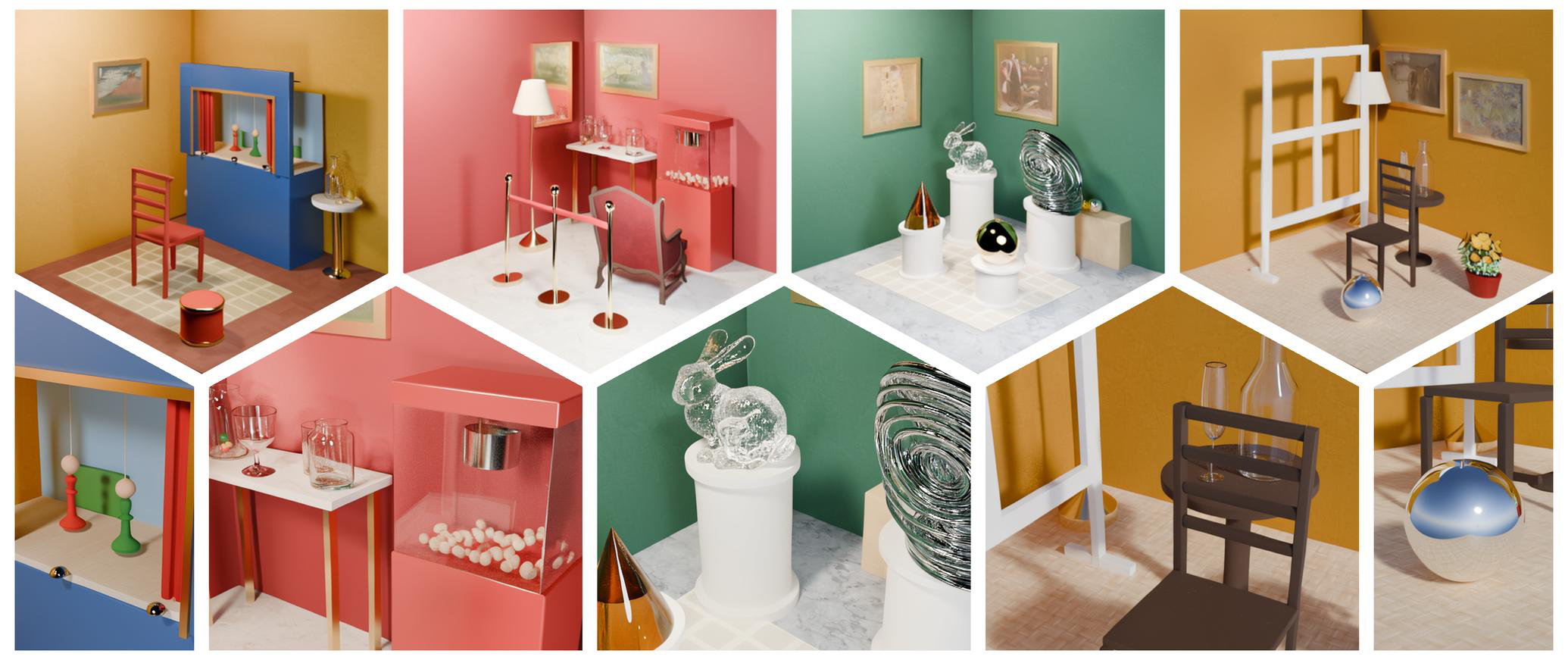}
\captionsetup{hypcap=false}
\captionof{figure}{\textbf{\paper renders global illumination for complex scenes in a single feed-forward model without per-scene optimization.}
\emph{Top:} four corner-room scenes combining clear and tinted glass, polished metals, and glossy/diffuse surfaces under point lights (left three) or a sun-and-sky environment map (right).
\emph{Bottom:} novel-view close-ups showing glass refraction, curved metallic reflections, soft shadows, and a chrome sphere mirroring the exterior sky.
Project page: \href{https://larenderer.github.io/}{https://larenderer.github.io/}.}
\captionsetup{hypcap=true}
\label{fig:\currfilebase}%
\end{strip}

%% file: sec/0_abstract.tex
\begin{abstract}
Generalizable neural rendering aims to synthesize photorealistic global illumination without per-scene optimization.
However, existing methods either operate in screen space, missing off-screen light transport, or bind tokens directly to surface triangles, suffering from scalability bottlenecks on dense meshes and struggling with complex effects such as caustics.
We present \textbf{\paper}, a two-stage latent-space neural rendering framework for physically-based scene representation.
Rather than operating on raw geometric primitives, \paper lifts the 3D scene into a compact sparse voxel latent volume jointly encoding surface geometry, physically-based materials, local emitters, and dielectric media, decoupling rendering complexity from mesh tessellation.
A view-independent scene encoder built on a non-causal hybrid linear-softmax transformer resolves global light transport once per scene, while a ray-conditioned flow-matching camera decoder synthesizes view-coherent reflections, shadows, and caustics.
We curate a dataset of over $660\text{k}$ physically-based scenes covering diverse assets, illumination, and caustics.
Across synthetic, indoor, and high-tessellation benchmarks, \paper outperforms prior screen-space and primitive-based renderers while supporting downstream gradient-based inverse rendering in latent space.
\end{abstract}

%% file: sec/1_intro.tex
\section{Introduction}
\label{sec:intro}

Synthesizing photorealistic imagery of virtual 3D scenes requires resolving global light transport across geometry, materials, and illumination~\cite{kajiya1986rendering,pharr2023physically}. While Monte Carlo path tracing~\cite{dutre2018advanced} achieves high accuracy, its recursive ray sampling is computationally demanding. Conversely, neural reconstruction methods such as NeRF~\cite{mildenhall2021nerf} and 3D Gaussian Splatting (3DGS)~\cite{kerbl20233d} rely on per-scene fitting to static multi-view captures rather than feed-forward rendering of editable virtual scenes under novel lighting~\cite{tewari2022advances}.
To enable generalizable rendering without per-scene optimization, recent work has explored two paradigms: \emph{screen-space models}~\cite{nalbach2017deep,zeng2024rgb,liang2025diffusion}, which synthesize global illumination from 2D G-buffers; and \emph{feed-forward primitive-based transformers} (\eg, \rfone~\cite{zeng2025renderformer}, \rftwo~\cite{zeng2026renderformer}), which map 3D scene triangles directly to image patches.
Despite their promise, existing generalizable renderers face critical limitations:
(1) screen-space models observe only visible 2D G-buffers, missing off-screen light paths, indirect illumination, and refractive caustics;
(2) primitive-based models are typically confined to narrow, toy scene distributions;
(3) primitive-based transformers scale poorly to high-polygon scenes, where binding tokens to triangles causes severe context dilution and latency blowup; and
(4) primitive-based pipelines still require surfaces as triangle meshes, leaving them sensitive to mesh tessellation quality.

In this paper, we introduce \textbf{\paper}, a latent-space neural rendering framework for physically-based scene representation that addresses these limitations (\cref{fig:teaser}).
Instead of binding tokens to raw triangles, \paper lifts the 3D scene into a unified \emph{sparse voxel latent (SLat)} representation~\cite{xiang2026native} before resolving light transport.
Through flexible dual-grid voxelization and spatial compression, we convert scene geometry, physically-based materials, local emitters, and dielectric media into compact 3D latent tokens.
Operating on this structured latent volume makes rendering complexity independent of raw polygon count and specific surface discretizations such as triangle meshes, avoiding the attention dilution and tessellation sensitivity of primitive-bound transformers.

To resolve global light transport over this unordered 3D latent volume, \paper adopts a two-stage architecture comprising a view-independent scene encoder and a view-dependent camera decoder, echoing classical radiosity and radiance caching pipelines~\cite{cohen1988progressive,muller2021real} that separate scene-level illumination from per-view shading.
Executed once per scene, the encoder employs a hybrid transformer interleaving non-causal global linear attention~\cite{xi2026video} with full softmax attention and attention residuals~\cite{team2026attention}, combining scalable permutation-equivariant global aggregation with full pairwise detail preservation.
In the view-dependent stage, rather than directly regressing output pixels~\cite{zeng2025renderformer,zeng2026renderformer}, which blurs sharp highlights and caustics, the camera decoder formulates view synthesis as conditional flow matching queried by camera rays over the cached scene latents, recovering crisp view-dependent effects in a few denoising steps and supporting one-step distillation.

Finally, to move beyond prior datasets with limited object, lighting, and dielectric diversity, we curate and will publicly release a large-scale dataset of over $660\text{k}$ physically-based scenes rendered with Blender Cycles and Mitsuba~3~\cite{jakob2022mitsuba}, covering diverse 3D assets and materials, multi-light and HDRI illumination, varied camera viewpoints and fields of view, and refractive and absorptive caustics.
Across held-out synthetic scenes, refractive caustics, furnished 3D-Front indoor rooms, classical graphics assets, and densely tessellated CAD assemblies, \paper consistently outperforms state-of-the-art feed-forward renderers including \rftwo~\cite{zeng2026renderformer} and DiffusionRenderer~\cite{liang2025diffusion}, while keeping token complexity decoupled from raw mesh density.
Furthermore, because view synthesis is anchored to a shared 3D scene latent volume, \paper maintains view-coherent shading across varying viewpoints and lighting conditions while supporting gradient-based inverse rendering through the frozen renderer.
In summary, our main contributions are:
\begin{itemize}[leftmargin=*,nosep]
    \item \textbf{Latent-Space Scene Representation:} Extending sparse voxel latents~\cite{xiang2026native} to physically-based rendering to encode surface BSDFs, local emitters, and dielectric media while decoupling rendering from mesh tessellation.
    \item \textbf{Non-Causal Hybrid Transport Encoder:} A view-independent scene encoder interleaving non-causal linear attention with full softmax attention and attention residuals to combine scalable global aggregation with fine-grained detail preservation.
    \item \textbf{Flow Camera Decoding:} A ray-conditioned flow-matching camera decoder that synthesizes crisp view-dependent shading over cached scene latents and supports one-step distillation for fast rendering.
    \item \textbf{Public Dataset \& Generalization:} A publicly released dataset of over $660\text{k}$ physically-based scenes with multi-bounce illumination and caustics, advancing generalizable neural rendering across complex geometries and downstream latent inverse rendering.
\end{itemize}

%% file: sec/2_related_works.tex
\section{Related Work}
\label{sec:related}

\begin{figure*}[t]
\centering
\includegraphics[width=\linewidth]{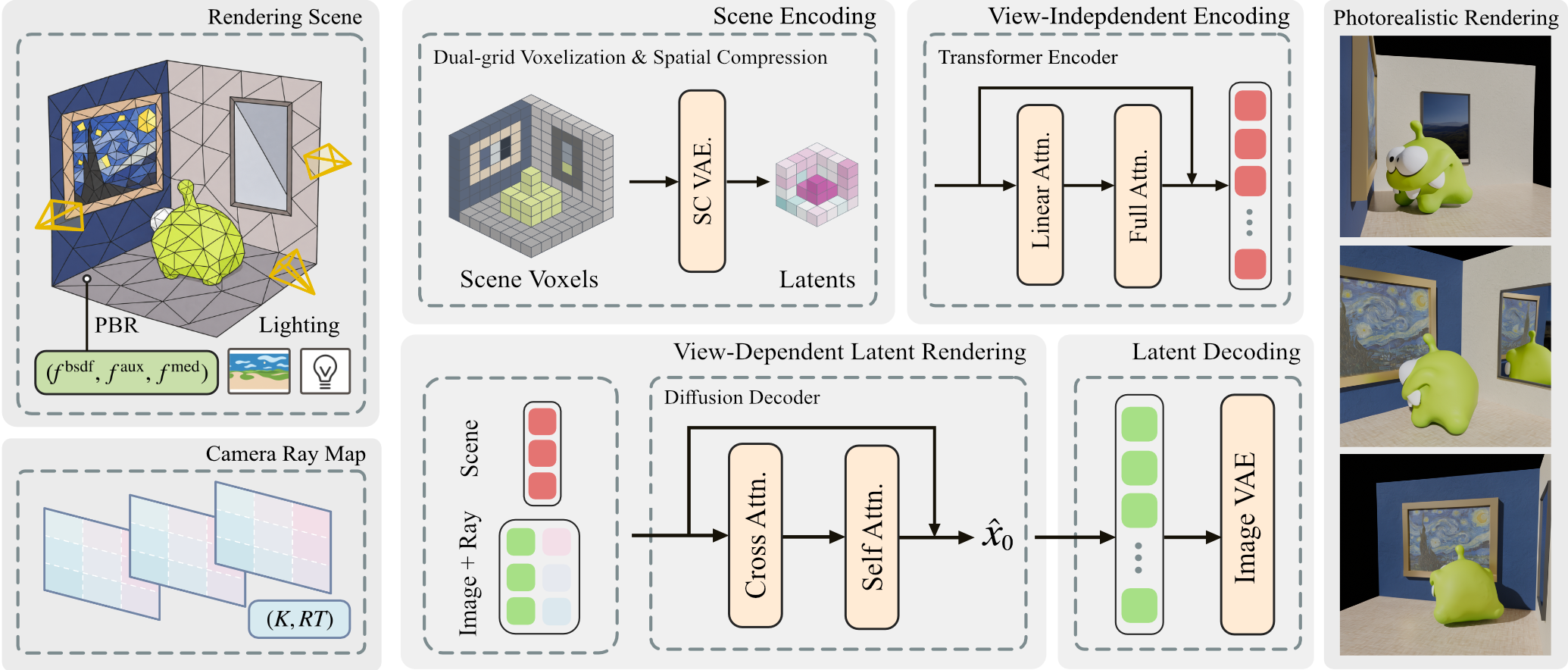}
\caption{\textbf{Overview of the \paper Architecture.}
\textbf{Top (Scene Encoding, Once per Scene):} A 3D scene $(\mathcal{G}, \mathcal{M}, \mathcal{L})$ with volumetric surface, emitter, and medium attributes $(\boldsymbol{f}^{\text{bsdf}}, \boldsymbol{f}^{\text{aux}}, \boldsymbol{f}^{\text{med}})$ is discretized onto a sparse voxel grid via dual-grid voxelization and compressed by a frozen SC-VAE into 3D scene latents. A hybrid transformer interleaving non-causal linear attention~\cite{xi2026video} and full softmax attention resolves global light transport into view-independent radiance tokens.
\textbf{Bottom (View-Dependent Latent Rendering, Per Camera):} Given camera parameters $\Pi = (K, RT)$, patch-level ray features are paired channel-wise with noisy 2D image latents to query the cached scene tokens via alternating cross-attention and self-attention blocks, predicting clean image latents $\hat{\boldsymbol{x}}_0$ for decoding by a frozen 2D image VAE.}
\label{fig:pipeline}
\end{figure*}

\paragraph{Traditional Physics-Based Rendering Pipelines.}
Classical light transport is governed by the Rendering Equation~\cite{kajiya1986rendering}, which relates outgoing radiance at a surface point to emitted radiance, the surface BSDF~\cite{cook1982reflectance,walter2007microfacet,burley2012physically}, and the hemispherical integral of incident illumination.
Solving this integral typically relies on recursive Monte Carlo path tracing~\cite{veach1997metropolis,dutre2018advanced,pharr2023physically,parker2010optix,jakob2022mitsuba}, often accelerated by learned denoising~\cite{bako2017kernel,wang2023state}, scattering approximations~\cite{kallweit2017deep,hermosilla2019deep}, or neural radiance caching~\cite{muller2021real,coomans2024real}.
Classic graphics pipelines also distinguish view-independent scene lighting from view-dependent shading: finite-element radiosity~\cite{goral1984modeling,cohen1988progressive} formulates diffuse inter-reflection as a linear operator over scene surfaces without modeling specular effects, while Precomputed Radiance Transfer (PRT)~\cite{sloan2023precomputed} and neural radiosity methods~\cite{hadadan2021neural,rainer2022neural,gao2022neural,su2024dynamic} precompute scene transport prior to per-view evaluation.
However, these methods still require runtime ray tracing or costly per-scene precomputation, whereas \paper resolves global illumination across scenes in a single feed-forward pipeline.

\paragraph{Neural Scene Representations and Screen-Space Rendering.}
Per-scene neural representations, including implicit feature fields~\cite{sitzmann2019deepvoxels,sitzmann2019scene}, NeRF~\cite{mildenhall2021nerf,verbin2022refnerf}, and 3DGS~\cite{kerbl20233d}, achieve photorealistic view synthesis~\cite{tewari2020state,tewari2022advances} via per-scene optimization under fixed lighting, requiring specialized editing or differentiable inverse rendering~\cite{yuan2022nerf,zheng2024neural,laine2020modular,zhang2021physg,zhang2021nerfactor,liang2023envidr,munkberg2022extracting,hasselgren2022shape,jiang2024gaussianshader} to alter materials or illumination.
For feed-forward generalization, screen-space neural renderers map rasterized 2D G-buffers~\cite{deering1988triangle} to shaded images using convolutional networks~\cite{nalbach2017deep,philip2019multi,pandey2021total,liu2023real} or image and video diffusion priors~\cite{kocsis2024lightit,zeng2024dilightnet,jin2024neural,zeng2024rgb,he2026unirelight}; in particular, DiffusionRenderer~\cite{liang2025diffusion} represents the state of the art by adapting video diffusion models to forward and inverse rendering.
Because 2D G-buffers record only visible surfaces, screen-space methods must hallucinate off-screen emitters, occluders, inter-reflections, and refractive caustics.

\paragraph{3D Latent Representations and Feed-Forward Rendering.}
To reason directly over 3D geometry without per-scene optimization, early feed-forward renderers operated on uniform voxel grids~\cite{nguyenphuoc2018rendernet,rematas2020neural} or point clouds~\cite{sanzenbacher2020learning,zhang2024papr,xu2025generalizable}, mostly limited to local shading or diffuse transport.
Building on Transformers~\cite{vaswani2017attention} for ray-based view synthesis~\cite{sajjadi2022scene,jin2024lvsm} and light gathering~\cite{ren2024lightformer}, \rfone~\cite{zeng2025renderformer} translates 3D triangle tokens into pixel patches, while \rftwo~\cite{zeng2026renderformer} incorporates spatial serialization~\cite{wu2024point}, sliding window attention with sink tokens~\cite{liu2021swin,xiao2024efficient}, and neural BRDFs~\cite{zheng2021compact} to handle larger meshes.
Yet binding tokens to triangles still bottlenecks dense-mesh scalability and leaves rendering sensitive to tessellation.
Meanwhile, sparse 3D structured latent representations such as TRELLIS.2~\cite{xiang2026native} achieve strong geometric and material compactness for 3D generation, though not yet for physically-based global illumination.
\paper bridges this gap by extending sparse voxel latents to full renderable scenes, resolving transport with a non-causal hybrid linear-softmax encoder~\cite{xi2026video}, and decoding views via ray-conditioned flow matching.

%% file: sec/3_method.tex
\section{Method}
\label{sec:method}

\subsection{Preliminaries}
\label{sec:method_prelim}
\paragraph{Problem Formulation.}
Given a 3D scene $(\mathcal{G}, \mathcal{M}, \mathcal{L})$ comprising geometry $\mathcal{G}$, material properties $\mathcal{M}$, and illumination $\mathcal{L}$, together with virtual camera parameters $\Pi$, forward rendering learns the global illumination mapping:
\begin{equation}
    \mathcal{R}: (\mathcal{G}, \mathcal{M}, \mathcal{L}; \Pi) \longmapsto I \in \mathbb{R}^{H\times W\times 3}.
\end{equation}
Inspired by radiosity~\cite{cohen1988progressive} and PRT~\cite{sloan2023precomputed}, we decouple scene-level light transport from view synthesis via a view-independent scene encoder (\cref{fig:pipeline}, top).
We decompose $\mathcal{R}$ into a \emph{view-independent encoding stage} executed once per scene over $(\mathcal{G}, \mathcal{M}, \mathcal{L})$ and a \emph{view-dependent decoding stage} queried per camera $\Pi$ (\cref{fig:pipeline}).

\paragraph{Structured 3D Sparse Voxels.}
To represent 3D geometry without mesh topology constraints, TRELLIS.2~\cite{xiang2026native} discretizes a surface onto an $N \times N \times N$ sparse voxel grid as $\boldsymbol{f} = \{(\boldsymbol{f}^{\text{shape}}_i, \boldsymbol{f}^{\text{mat}}_i, \boldsymbol{p}_i)\}_{i=1}^{M}$, where $\boldsymbol{p}_i \in \{1,\dots,N\}^3$ is the active voxel coordinate, $\boldsymbol{f}^{\text{shape}}_i$ stores flexible dual-grid geometry, and $\boldsymbol{f}^{\text{mat}}_i$ stores surface material attributes.
A convolutional Sparse Compression VAE (SC-VAE) then downsamples $\boldsymbol{f}$ spatially into a compact sparse latent volume~\cite{xiang2026native}.
While TRELLIS.2 employs this for object-level 3D generation, \paper extends it to full renderable scenes $\mathcal{Z} = \mathcal{E}(\mathcal{G}, \mathcal{M}, \mathcal{L})$ and learns a two-stage latent-space renderer $I = \mathcal{D}_\theta(\mathcal{Z}, \Pi)$ over the sparse latent volume.

\subsection{Sparse Voxel Latent Scene Representation}
\label{sec:method_slat}
\paragraph{Multi-Attribute Volumetric Scene Representation.}
To extend object-level sparse voxels to full scenes $(\mathcal{G}, \mathcal{M}, \mathcal{L})$, we discretize all scene surfaces and local light sources onto the $N \times N \times N$ grid.
Alongside $\boldsymbol{f}^{\text{shape}}_i$, we expand the material representation at each active voxel $\boldsymbol{p}_i$ into three physical attribute branches:
\begin{equation}
    \mathcal{F} = \Big\{\big(\boldsymbol{f}^{\text{bsdf}}_i,\; \boldsymbol{f}^{\text{aux}}_i,\; \boldsymbol{f}^{\text{med}}_i,\; \boldsymbol{p}_i\big)\Big\}_{i=1}^{M},
\end{equation}
encoding:
(1) \emph{Principled BSDF} ($\boldsymbol{f}^{\text{bsdf}}_i$)~\cite{burley2012physically}, comprising diffuse albedo $c_d \in [0,1]^3$, metallic $m \in [0,1]$, roughness $r \in [0,1]$, and opacity $\alpha \in [0,1]$;
(2) \emph{Auxiliary Geometry and Local Lighting} ($\boldsymbol{f}^{\text{aux}}_i$), comprising surface normal $n_i \in \mathbb{S}^2$, ambient occlusion, and emitter radiance for light-source voxels; and
(3) \emph{Dielectric Media} ($\boldsymbol{f}^{\text{med}}_i$), parameterizing a homogeneous refractive medium via index of refraction (IOR) $\nu$, extinction spectrum $\sigma_t \in [0,1]^3$, single-scattering albedo $\alpha_s \in [0,1]$, and dimensionless optical transmittance $\xi \in (0,1]$.

\paragraph{Dimensionless and Shape-Invariant Transmittance.}
Because the frozen SC-VAE expects bounded attributes in $[0,1]$, directly feeding an unbounded, scale-dependent density scale $s_{\text{med}} \in [0,\infty)$ requires dataset-specific clipping and breaks invariance when scenes are normalized into the voxel cube.
We therefore parameterize homogeneous medium attenuation by the dimensionless transmittance over half the object diameter $D/2$:
\begin{equation}
    \xi = \exp\!\left(-\tfrac{1}{2} s_{\text{med}} D\right) \in (0, 1], \qquad
    s_{\text{med}} = -\frac{2\ln\xi}{D},
\end{equation}
mapping clear media to $\xi = 1$ and strong attenuation to $\xi \to 0$ independent of object scale.

\paragraph{Scene and Illumination Tokens.}
The dual-grid geometry $\boldsymbol{f}^{\text{shape}}_i$ and each attribute branch in $\mathcal{F}$ are independently compressed by the frozen $16\times$ SC-VAE onto a shared $(N/16)^3$ sparse lattice, linearly projected, and summed with an additive 3D sinusoidal positional embedding of $\tilde{\boldsymbol{p}}_j$ to form the input 3D scene tokens $\mathcal{Z}_0 = \{(\boldsymbol{z}_j, \tilde{\boldsymbol{p}}_j)\}_{j=1}^{T}$.
Unlike the 3D RoPE~\cite{su2024roformer,zeng2025renderformer} applied to queries and keys inside the attention layers to encode relative offsets, this input-level additive embedding injects absolute 3D coordinates directly into the token features.
    Following~\cite{liang2025diffusion,zeng2026renderformer}, when distant illumination is present, we encode the HDR environment map via clipped LDR and normalized log-HDR VAE latents augmented with directional and log-peak embeddings into illumination tokens $\mathcal{Z}_{\text{env}}$ and combine them with $\mathcal{Z}_0$.

\input{fig/capabilities}

\subsection{Two-Stage Latent Rendering Pipeline}
\label{sec:method_hybrid}

\paragraph{View-Independent Scene Encoding.}
Given the input 3D scene tokens $\mathcal{Z}_0$ and illumination tokens $\mathcal{Z}_{\text{env}}$ from \cref{sec:method_slat}, the encoder resolves global intra-scene light transport with $L$ hybrid blocks that interleave non-causal global linear attention for scene-wide context with full softmax attention for fine pairwise detail (both detailed below).
Within each attention layer, queries and keys of the 3D voxel tokens are rotated by 3D RoPE~\cite{su2024roformer,zeng2025renderformer} using their lattice coordinates $\tilde{\boldsymbol{p}}_j$ to encode relative 3D spatial offsets.
Executed only once per scene, this stage outputs the view-independent radiance tokens $\mathcal{Z} = \mathcal{E}(\mathcal{G}, \mathcal{M}, \mathcal{L})$, caching the global illumination state for arbitrary camera viewpoints.

\paragraph{Non-Causal Global Linear Attention.}
Resolving global light transport across a 3D scene requires modeling long-range, all-to-all interactions among spatial tokens (\eg, distant emitters, occluders, and multi-bounce inter-reflections in the rendering equation~\cite{kajiya1986rendering}), which local windowed attention~\cite{zeng2026renderformer} truncates.
To scale scene-wide context aggregation efficiently, we incorporate global linear attention into our transformer backbone; however, modern linear-attention variants typically rely on sequential 1D causal scans that impose artificial ordering bias when applied to unordered 3D voxels and 2D image patches in steady-state radiative equilibrium.
To achieve global aggregation without causal ordering bias, we adopt a non-causal global linear attention operator~\cite{xi2026video}.
Specifically, from each input token $\boldsymbol{x}_t$, each attention head projects $L_2$-normalized $\boldsymbol{q}_t, \boldsymbol{k}_t, \boldsymbol{v}_t \in \mathbb{R}^d$, and a learned scalar gate $\beta_t = \sigma(\mathbf{w}_\beta^\top \boldsymbol{x}_t) \in (0,1)$ that weights token $\boldsymbol{x}_t$'s contribution to the global state.
The global transport state $\mathbf{S} \in \mathbb{R}^{d\times d}$ is then obtained in closed form:
\begin{align}
    \mathbf{A} &= \sum_{t=1}^{T} \beta_t \boldsymbol{k}_t \boldsymbol{k}_t^\top, &
    \mathbf{B} &= \sum_{t=1}^{T} \beta_t \boldsymbol{v}_t \boldsymbol{k}_t^\top, \\
    \mathbf{S} &= \mathbf{B} (\mathbf{I} + \mathbf{A})^{-1}, &
    \boldsymbol{o}_t &= \mathbf{S} \boldsymbol{q}_t.
\end{align}
Because $\mathbf{A}$ and $\mathbf{B}$ are symmetric sums over all tokens, the operator is strictly permutation-equivariant and captures global all-to-all interactions across the scene, mirroring the global linear operator inverse of classical radiosity.

\paragraph{Hybrid Linear-Softmax Block.}
While the linear state $\mathbf{S} \in \mathbb{R}^{d\times d}$ scales global illumination across the scene, compressing interactions into a summary state can smooth out fine-grained, high-frequency details such as hard visibility boundaries, specular reflections, and focused caustics.
Because our SC-VAE compression keeps the spatial token count compact, we couple non-causal linear attention with full softmax attention in each hybrid block (\cref{fig:pipeline}) to preserve full pairwise detail, stabilized across deep stacks via attention residuals~\cite{team2026attention}.

\paragraph{View-Dependent Flow Decoding.}
Rather than directly regressing output pixels, which blurs high-frequency view-dependent effects such as specular reflections and caustics, we formulate view synthesis from camera $\Pi$ (with optical center $\boldsymbol{o} \in \mathbb{R}^3$) as conditional flow matching in the latent space of a frozen 2D image VAE~\cite{labs2025flux} with spatial downsampling factor $p$ (\cref{fig:pipeline}, bottom).
Given a target image $I \in \mathbb{R}^{H\times W\times 3}$ with clean VAE latent $\boldsymbol{x}_0 \in \mathbb{R}^{(H/p)\times(W/p)\times c}$ and Gaussian noise $\boldsymbol{\varepsilon} \sim \mathcal{N}(\mathbf{0}, \mathbf{I})$ scaled by $\sigma$, we construct the noisy latent at flow time $t \in [0, 1]$ as
\begin{equation}
    \boldsymbol{x}_t = t\,\boldsymbol{x}_0 + (1 - t)\,\sigma\,\boldsymbol{\varepsilon}.
\end{equation}
To ground each 2D latent token in 3D viewing geometry, we pair it with the bundle of camera rays passing through its corresponding $p\times p$ pixel patch; both are projected to the same feature dimension and concatenated along the channel axis to form the decoder input tokens.
The camera decoder $\mathcal{D}_\theta$ then queries the cached 3D radiance tokens $\mathcal{Z}$ via alternating cross-attention and self-attention layers to predict the clean image latent $\hat{\boldsymbol{x}}_0 = \mathcal{D}_\theta(\boldsymbol{x}_t, \Pi, \mathcal{Z})$.
Similar to \rfone~\cite{zeng2025renderformer,zeng2026renderformer}, cross-attention applies 3D RoPE using the camera center $\boldsymbol{o}$ and voxel coordinates $\tilde{\boldsymbol{p}}_j$ to capture relative 3D camera-to-scene displacement $\tilde{\boldsymbol{p}}_j - \boldsymbol{o}$, while self-attention applies 2D RoPE over the $(H/p)\times(W/p)$ patch grid to preserve image-plane coherence.
The predicted $\hat{\boldsymbol{x}}_0$ defines the flow velocity field
\begin{equation}
    \boldsymbol{v}_\theta(\boldsymbol{x}_t, t) = \frac{\hat{\boldsymbol{x}}_0 - \boldsymbol{x}_t}{1 - t}, \qquad
    \mathrm{d}\boldsymbol{x} = \boldsymbol{v}_\theta(\boldsymbol{x}_t, t)\,\mathrm{d}t.
    \label{eq:flow_velocity}
\end{equation}
At inference, integrating \cref{eq:flow_velocity} over a few Euler steps (with classifier-free guidance on $\mathcal{Z}$) and decoding $\hat{\boldsymbol{x}}_0$ through the 2D VAE yields the rendered image $I$.

\subsection{Training Setup}
\label{sec:method_training}

\paragraph{Synthetic Dataset.}
Training a generalizable physically-based neural renderer requires high-quality supervision pairing diverse 3D object geometries with complex light transport effects, which is largely absent from existing public datasets.
To bridge this gap, we construct a large-scale dataset of over $660\text{k}$ scenes by placing Objaverse~\cite{deitke2023objaverse} objects inside open or walled enclosures and Cornell box-like scenes, assigning textured Principled BSDFs~\cite{burley2012physically} as well as refractive and absorptive dielectric media to capture multi-bounce inter-reflections, glossy reflections, and focused caustics.
Scenes are illuminated by multiple local light sources or rotating HDRI environment maps and path-traced from varied viewpoints and fields of view using Blender Cycles and Mitsuba~3~\cite{jakob2022mitsuba} (further dataset details in the supplementary material).
\paragraph{End-to-End Flow-Matching Training.}
Initializing from a backbone pretrained with the MuonH optimizer~\cite{wen2026fantastic}, we jointly train the view-independent scene encoder and view-dependent flow decoder with AdamW by sampling flow times $t$ from a logit-normal distribution and minimizing the velocity-space flow-matching objective:
\begin{equation}
    \mathcal{L}_{\text{flow}} = \mathbb{E}_{t,\, \boldsymbol{\varepsilon}} \big\| \boldsymbol{v}_\theta(\boldsymbol{x}_t, t) - \boldsymbol{v}_t \big\|_2^2,
    \label{eq:flow_loss}
\end{equation}
where $\boldsymbol{v}_t = \frac{\boldsymbol{x}_0 - \boldsymbol{x}_t}{1 - t} = \boldsymbol{x}_0 - \sigma\boldsymbol{\varepsilon}$ is the target velocity, with $10\%$ dropout on the radiance tokens $\mathcal{Z}$ to support classifier-free guidance (CFG) at inference.

\paragraph{One-Step Distillation.}
To eliminate iterative ODE sampling and CFG at inference, we distill the multi-step flow decoder $\mathcal{D}_\theta$ into a single-step student decoder $\mathcal{D}_\phi$ while keeping the scene encoder and 2D VAE frozen.
Starting from a shared initial noise tensor $\boldsymbol{x}_{\text{init}} = \sigma\boldsymbol{\varepsilon}$, the frozen teacher integrates \cref{eq:flow_velocity} with CFG to produce target latent $\boldsymbol{x}_0^{\text{T}}$, whereas the student directly predicts $\hat{\boldsymbol{x}}_0 = \mathcal{D}_\phi(\boldsymbol{x}_{\text{init}}, \Pi, \mathcal{Z})$ in one conditional pass and decodes it into $\hat{I}$ via the VAE.
We train $\mathcal{D}_\phi$ with a joint latent and image-space objective:
\begin{equation}
    \mathcal{L}_{\text{dist}} = \lambda_1\|\hat{\boldsymbol{x}}_0 - \boldsymbol{x}_0^{\text{T}}\|_2^2 + \lambda_2\mathcal{L}_{\text{H}}(\hat{\boldsymbol{x}}_0, \boldsymbol{x}_0) + \lambda_3\mathcal{L}_{\text{H}}(\hat{I}, I),
    \label{eq:distill_loss}
\end{equation}
where $\mathcal{L}_{\text{H}}$ denotes the Huber loss.
Finally, we promote $\boldsymbol{x}_{\text{init}}$ to a single shared learnable noise parameter, initialized from a fixed Gaussian draw and jointly fine-tuned with $\mathcal{D}_\phi$ under an $L_2$ drift constraint, yielding a fast, deterministic one-step renderer with high multi-view consistency.

%% file: fig/capabilities.tex
\newcommand{\capW}{0.1190\linewidth}%
\newcommand{\capS}{0.1051\linewidth}%
\newcommand{\capRow}[2]{\rotatebox{90}{\makebox[#1][c]{\scriptsize #2}}}
\newcommand{\capImg}[1]{\includegraphics[width=\capW]{fig/capabilities/#1.jpg}}
\newcommand{\capImgTag}[2]{\capImg{#1}\hspace{-\capW}\rlap{\raisebox{\dimexpr\capW-8.5pt\relax}{\hspace{1.5pt}{\setlength{\fboxsep}{1pt}\colorbox{black!60}{\color{white}\tiny #2}}}}\hspace{\capW}}
\begin{figure*}[t]
    \centering
    \setlength{\tabcolsep}{0.5pt}
    \renewcommand{\arraystretch}{0.5}
    \begin{tabular}{@{}c*{4}{c}@{\hspace{3pt}}*{4}{c}@{}}
        & \multicolumn{4}{c@{\hspace{3pt}}}{\footnotesize Light transport effects}
        & \multicolumn{4}{c@{}}{\footnotesize Complex scenes} \\
        \cmidrule(lr){2-5}\cmidrule(l){6-9}
        & {\scriptsize Inter-reflection} & {\scriptsize Mirror \& metal} & {\scriptsize Refraction} & {\scriptsize Tinted glass}
        & \multicolumn{2}{c}{\scriptsize Furnished rooms~\cite{fu20213d}}
        & \multicolumn{2}{c@{}}{\scriptsize Classical scenes~\cite{bitterli2016rendering}} \\[2pt]
        \capRow{\capW}{Reference}
        & \capImg{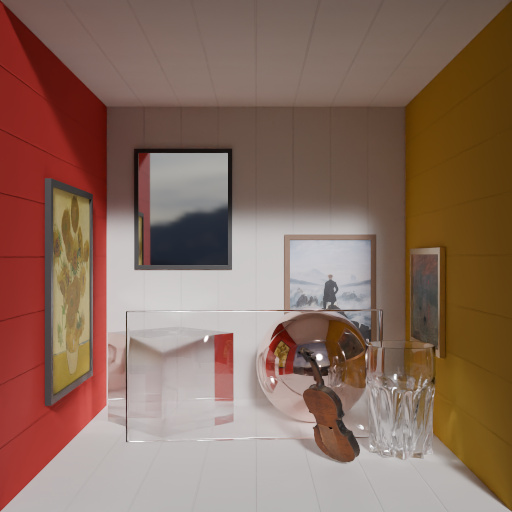} & \capImg{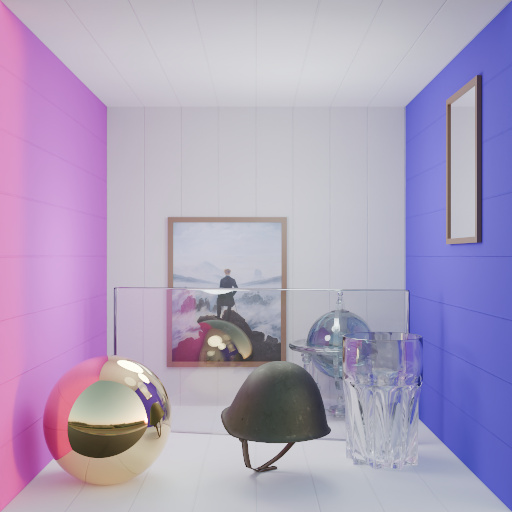} & \capImg{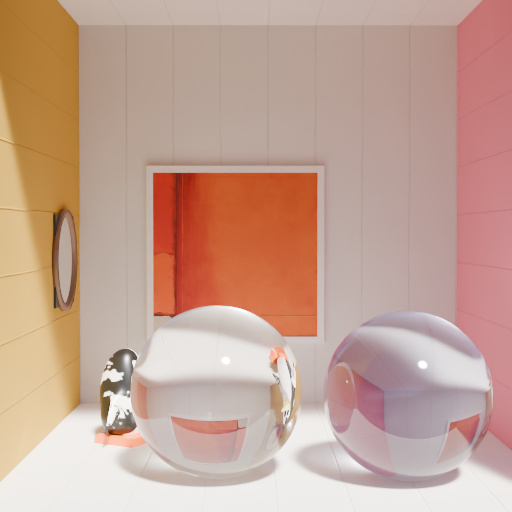} & \capImg{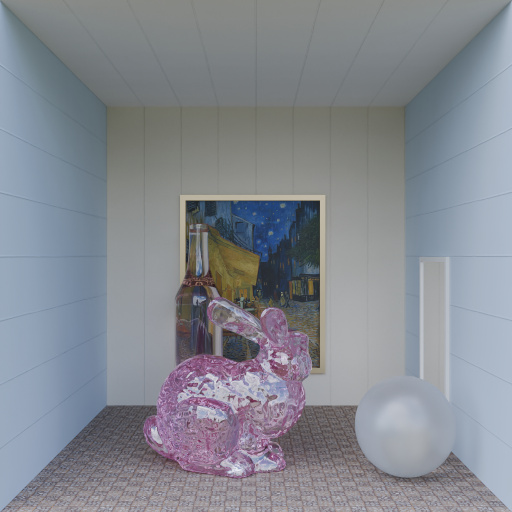}
        & \capImgTag{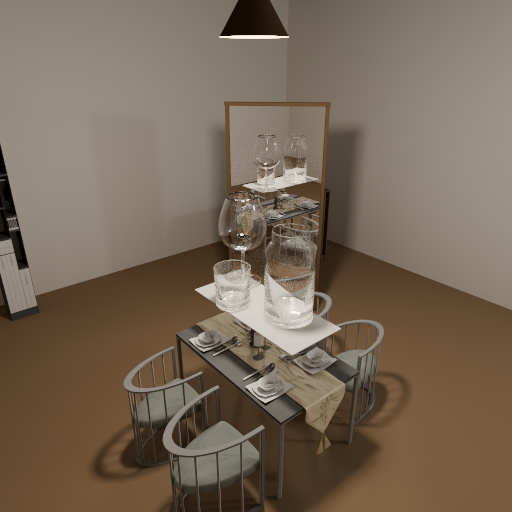}{97k tris} & \capImgTag{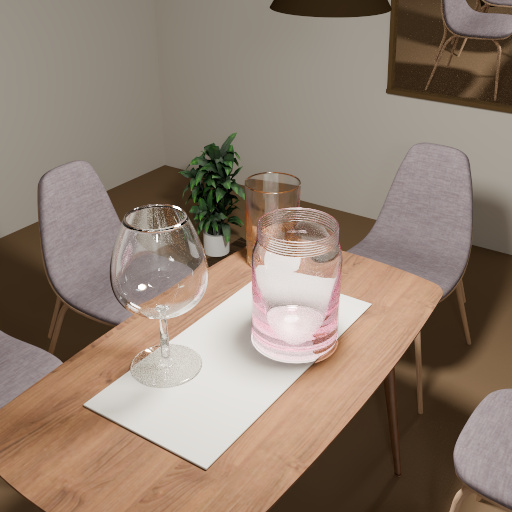}{172k tris} & \capImgTag{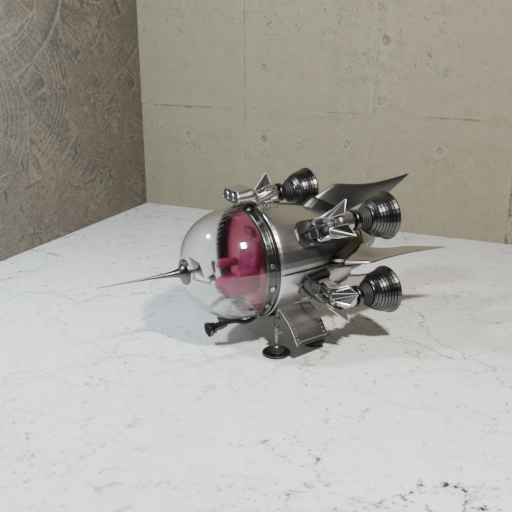}{458k tris} & \capImgTag{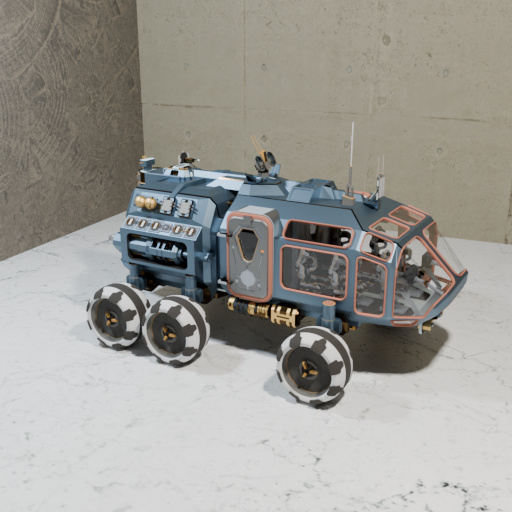}{2.6M tris} \\
        \capRow{\capW}{Ours}
        & \capImg{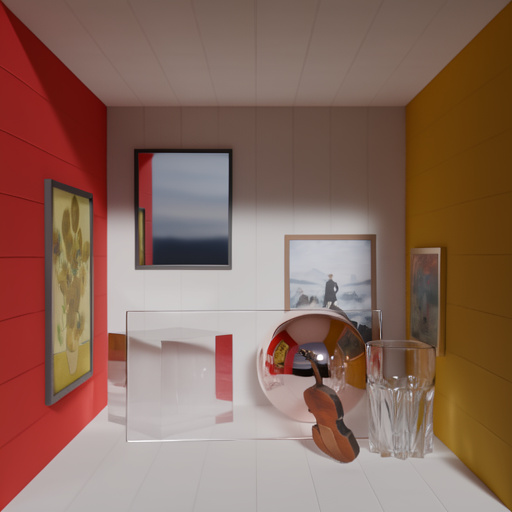} & \capImg{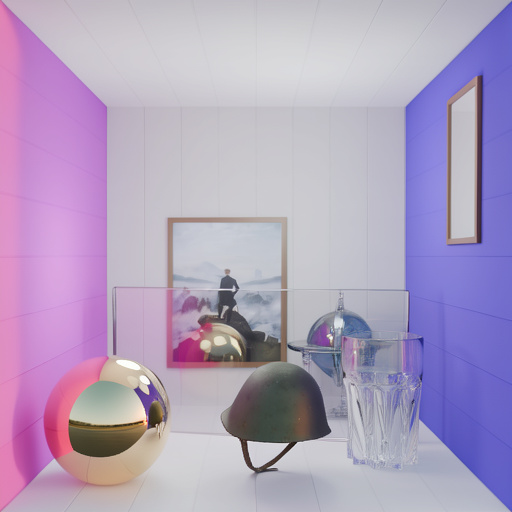} & \capImg{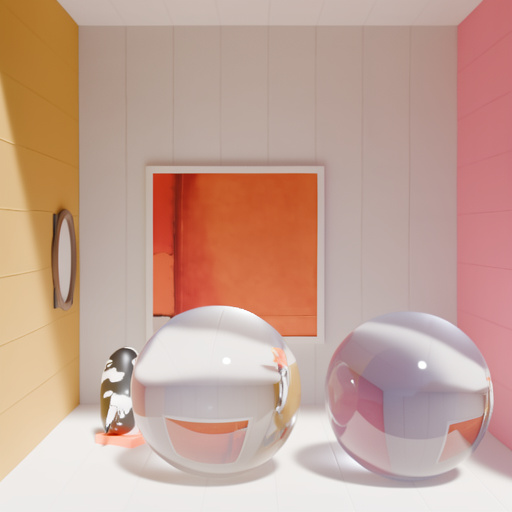} & \capImg{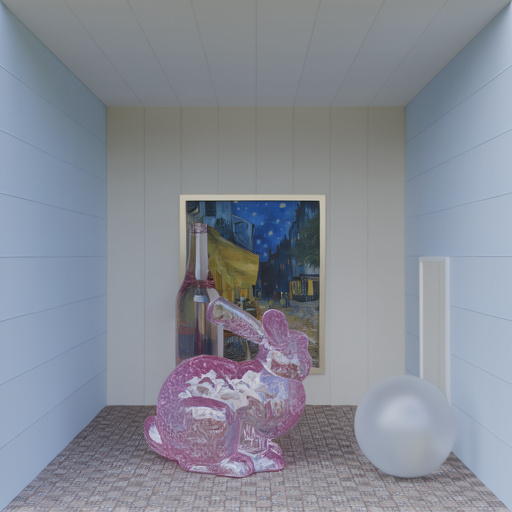}
        & \capImg{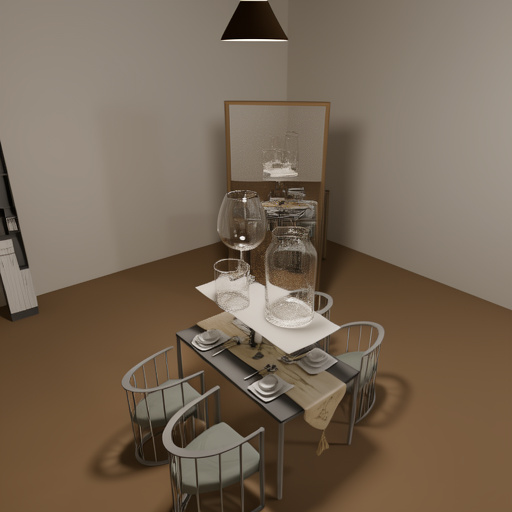} & \capImg{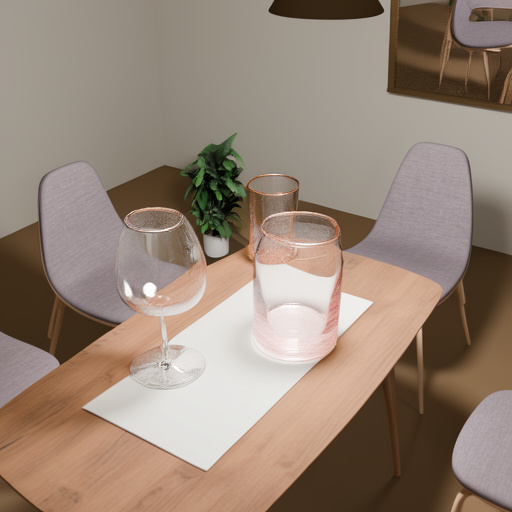} & \capImg{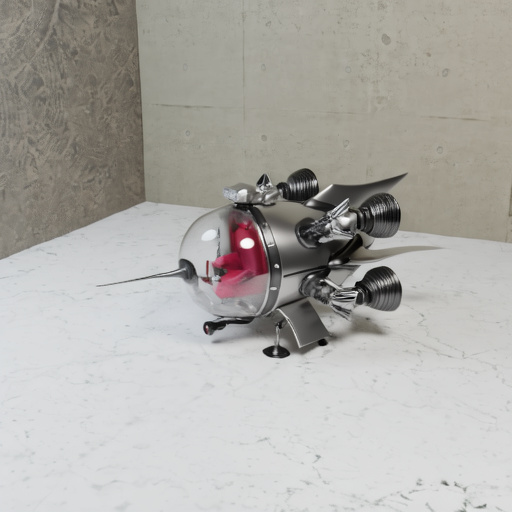} & \capImg{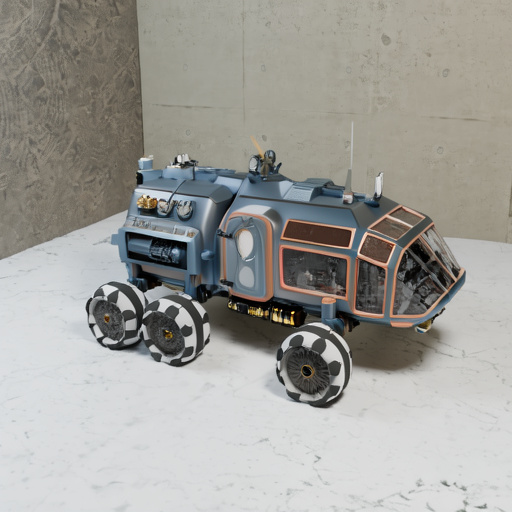} \\
    \end{tabular}\\[3pt]
    \begin{tabular}{@{}c*{3}{c}@{\hspace{3pt}}*{3}{c}@{\hspace{3pt}}*{3}{c}@{}}
        & \multicolumn{3}{c}{\scriptsize Camera orbit}
        & \multicolumn{3}{c}{\scriptsize Dolly zoom (field of view $104^\circ\!\rightarrow\!35^\circ$)}
        & \multicolumn{3}{c}{\scriptsize Moving light} \\
        \capRow{\capS}{Ours}
        & \includegraphics[width=\capS,trim=0 0 28 28,clip]{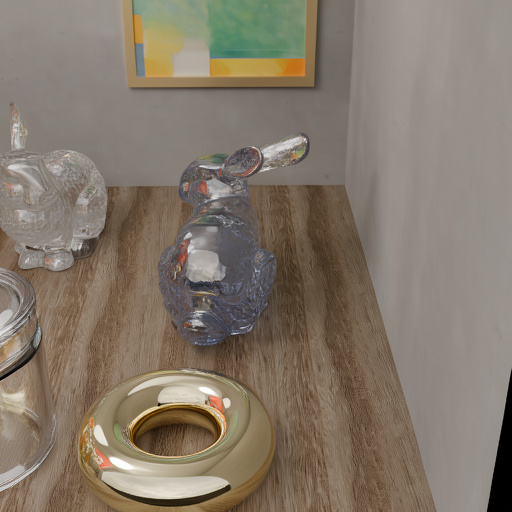}
        & \includegraphics[width=\capS]{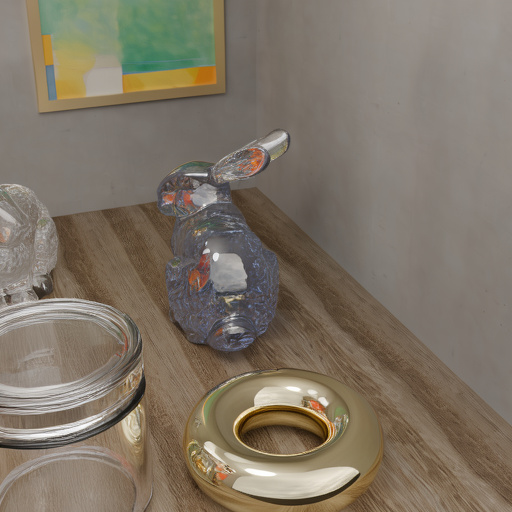}
        & \includegraphics[width=\capS]{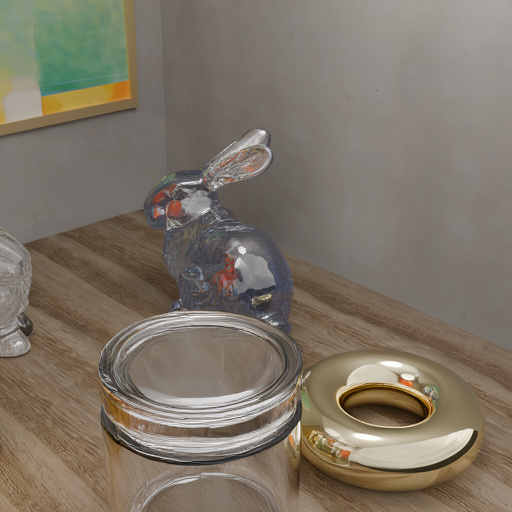}
        & \includegraphics[width=\capS]{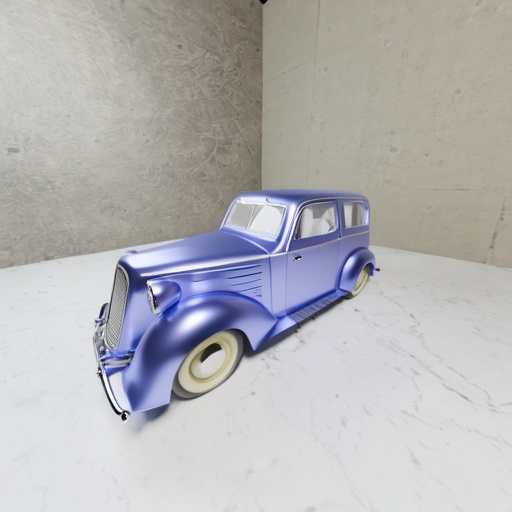}
        & \includegraphics[width=\capS]{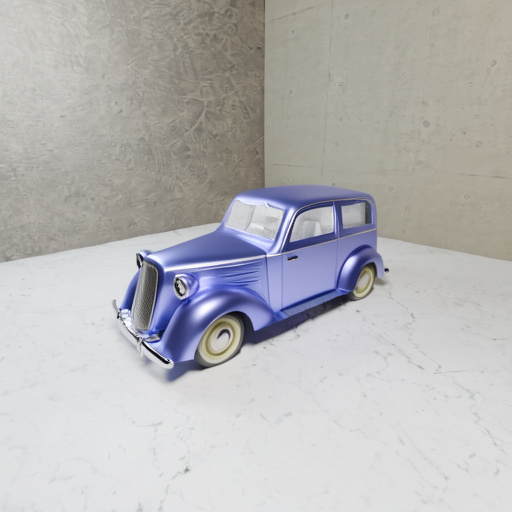}
        & \includegraphics[width=\capS]{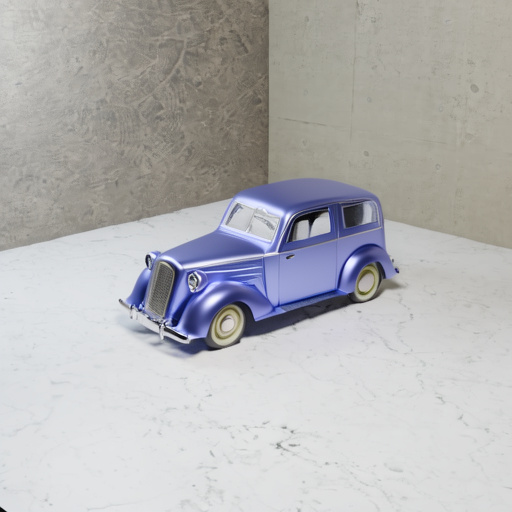}
        & \includegraphics[width=\capS]{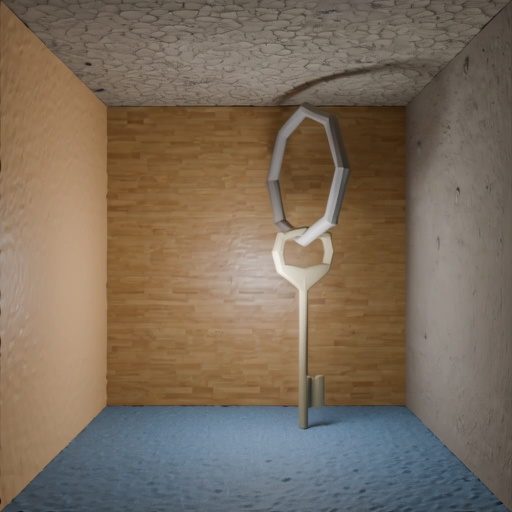}
        & \includegraphics[width=\capS]{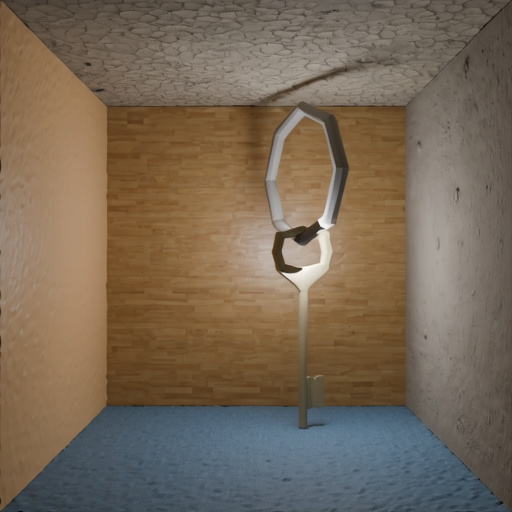}
        & \includegraphics[width=\capS]{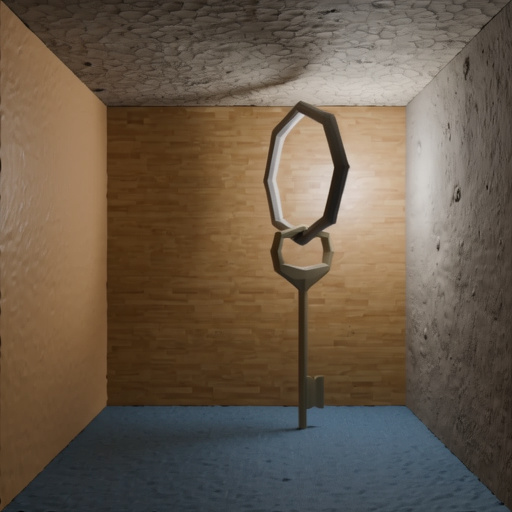} \\
    \end{tabular}
    \caption{\textbf{Light transport synthesized by \paper on held-out scenes} ($5$-step mode).
    \emph{Top:} path-traced references and our renders.
    \emph{Bottom:} our renders along a camera orbit, a dolly zoom, and a moving light.}
    \label{fig:qual_showcase}
\end{figure*}

%% file: sec/4_experiments.tex
\section{Experiments}
\label{sec:experiments}

\input{fig/comparison}

\paragraph{Implementation Details.}
Both the scene encoder and camera decoder stack $L=20$ transformer blocks.
Unless otherwise stated, scenes are discretized at up to $N=1024$ voxel resolution, and views are rendered at $512\times 512$ resolution via the frozen FLUX.2 VAE~\cite{labs2025flux}. \paper has two inference modes: the $5$-step mode samples $5$ Euler steps with CFG $2$ (the flow teacher), and the $1$-step mode runs the distilled decoder (\cref{eq:distill_loss}) once, deterministically, from a fixed noise; qualitative figures show the $5$-step mode unless noted. All runtime and training-throughput benchmarks are evaluated on NVIDIA H100 ($80\text{ GB}$) GPUs in BF16 precision (further details in the supplementary material).

\paragraph{Benchmarks and Metrics.}
We evaluate on four benchmarks (\cref{tab:main_comparison}): our held-out \textbf{Synthetic Test Set} of $20$ procedural scenes with unseen objects, covering diverse camera trajectories, dolly zooms, and Cornell boxes with moving lights ($80$ views); $16$ furnished \textbf{3D-Front} rooms~\cite{fu20213d} ($64$ views); a \textbf{Caustic Benchmark} of $24$ glass-filled furnished rooms ($72$ views); and five \textbf{High-Poly CAD} scenes assembled from Thingi10K~\cite{zhou2016thingi10k} with $585\text{k}$--$1.04\text{M}$ triangles ($40$ views).
\cref{fig:qual_showcase} additionally includes classical scenes from Bitterli~\cite{bitterli2016rendering}.
All methods are evaluated in AgX tone-mapped sRGB space at $512\times 512$ resolution using PSNR, SSIM~\cite{wang2004image}, and LPIPS (VGG)~\cite{zhang2018unreasonable} averaged over views.

\paragraph{Baselines.}
We compare against \textbf{\rftwo}~\cite{zeng2026renderformer}, a two-stage triangle-token transformer evaluated at its native $64\text{k}$-triangle budget (via quadric decimation), $200\text{k}$ triangles, and full resolution, and \textbf{Cosmos-DiffusionRenderer (Cosmos-DR)}~\cite{liang2025diffusion}, a $7\text{B}$ G-buffer-conditioned neural renderer.

\subsection{Capabilities and Qualitative Results}
\label{sec:exp_capabilities}

\cref{fig:teaser,fig:qual_showcase} showcase global light transport synthesized by \paper on held-out point-lit and HDRI scenes.
Saturated walls cast color bleeding onto adjacent surfaces, metallic spheres mirror off-screen room regions behind the camera, clear glass refracts inverted background imagery, and tinted glass darkens with optical thickness (\cref{sec:method_slat}).
\paper further generalizes to furnished 3D-Front rooms~\cite{fu20213d} with glassware and mirror reflections as well as classical Bitterli scenes~\cite{bitterli2016rendering}, compressing the $2.6\text{M}$-triangle rover scene into just $15\text{k}$ voxel tokens while preserving wheels, glass panels, and hull details.
Anchoring view synthesis in the cached radiance tokens $\mathcal{Z}$ keeps shading, highlights, and shadows coherent across camera orbits, dolly zooms, and moving lights (\cref{fig:qual_showcase}, bottom).

\subsection{Comparison with Prior Methods}
\label{sec:exp_comparisons}

\paragraph{Accuracy Across Benchmarks.}
As shown in \cref{tab:main_comparison,fig:qual_comparison}, both inference modes of \paper outperform \rftwo and Cosmos-DR across all benchmarks.
On the \textbf{Synthetic Test Set} ($>10\text{ dB}$ $1$-step PSNR gain) and \textbf{3D-Front} rooms, \paper produces sharper shadows and indirect shading, whereas Cosmos-DR's screen-space G-buffers force it to hallucinate off-screen emitters and occluders.
On the \textbf{Caustic Benchmark}, the gap widens further: Cosmos-DR lacks a transmission channel and renders glass as opaque, while \rftwo struggles to focus multi-bounce refractive paths.
Between our two modes, the $1$-step distilled model matches or exceeds the $5$-step mode in PSNR owing to direct pixel-space supervision (\cref{eq:distill_loss}) and deterministic fixed-noise inference, whereas the $5$-step mode retains slightly sharper fine detail (\cref{fig:decoder_ablation}), reflecting the perception--distortion trade-off~\cite{blau2018perception}.
We thus showcase $5$-step renders in qualitative galleries and adopt the $1$-step mode where speed, determinism, or differentiability is critical (\cref{fig:mesh_scaling,fig:inverse_one_step}), with a perceptual user study in the supplementary material.

\paragraph{Mesh Complexity Scaling and Runtime.}
We time all methods on large-scale meshes using one H100 GPU, given the encoded scene (\cref{fig:mesh_scaling}).
In its native $64\text{k}$--$200\text{k}$ range, \rftwo renders decimated meshes in $0.8$--$3.2\text{ s/frame}$, but decimation degrades shading and collapses fine structures such as the Voronoi column at $200\text{k}$.
Toward $1\text{M}$ triangles, its cost grows superlinearly and its renders degrade further: full-resolution CAD meshes ($585$--$858\text{k}$) take $14.5$--$27.3\text{ s/frame}$, Grain Tower at $800\text{k}$ takes $24.4\text{ s/frame}$, and $939\text{k}$ or more triangles exhaust the $80\text{ GB}$ memory.
\paper instead encodes the full meshes into $9.6\text{k}$--$19.3\text{k}$ voxel tokens and renders them in $0.24$--$0.36\text{ s/frame}$ in the $1$-step mode, over $2\times$ faster than even $64\text{k}$ \rftwo.

\begin{table}[t]
\centering
\small
\caption{\textbf{Quantitative Comparison with Baselines.} Ours in both inference modes; best per benchmark in bold. On High-Poly CAD, \rftwo receives decimated meshes and Cosmos-DR was not run.}
\label{tab:main_comparison}
\resizebox{\linewidth}{!}{%
\begin{tabular}{llccc}
\toprule
\textbf{Benchmark} & \textbf{Method} & \textbf{PSNR} $\uparrow$ & \textbf{SSIM} $\uparrow$ & \textbf{LPIPS} $\downarrow$ \\
\midrule
\multirow{4}{*}{\shortstack[l]{Synthetic\\Test Set}}  %
& Cosmos-DR~\cite{liang2025diffusion} & $12.20$ & $0.648$ & $0.435$ \\
& \rftwo~\cite{zeng2026renderformer} & $11.48$ & $0.551$ & $0.430$ \\
& Ours (5-Step) & $21.87$ & $0.779$ & $0.270$ \\
& Ours (1-Step) & $\mathbf{23.12}$ & $\mathbf{0.798}$ & $\mathbf{0.251}$ \\
\midrule
\multirow{4}{*}{\shortstack[l]{3D-Front\\Rooms~\cite{fu20213d}}}  %
& Cosmos-DR~\cite{liang2025diffusion} & $15.84$ & $0.835$ & $0.379$ \\
& \rftwo~\cite{zeng2026renderformer} & $19.02$ & $0.830$ & $0.355$ \\
& Ours (5-Step) & $\mathbf{22.04}$ & $0.857$ & $\mathbf{0.254}$ \\
& Ours (1-Step) & $21.54$ & $\mathbf{0.868}$ & $0.259$ \\
\midrule
\multirow{4}{*}{\shortstack[l]{Caustic\\Benchmark}}  %
& Cosmos-DR~\cite{liang2025diffusion} & $13.00$ & $0.766$ & $0.374$ \\
& \rftwo~\cite{zeng2026renderformer} & $15.60$ & $0.817$ & $0.286$ \\
& Ours (5-Step) & $22.53$ & $0.901$ & $0.127$ \\
& Ours (1-Step) & $\mathbf{23.26}$ & $\mathbf{0.907}$ & $\mathbf{0.121}$ \\
\midrule
\multirow{4}{*}{\shortstack[l]{High-Poly\\CAD~\cite{zhou2016thingi10k}}}  %
& \rftwo ($200\text{k}$)~\cite{zeng2026renderformer} & $9.51$ & $0.702$ & $0.439$ \\
& \rftwo ($64\text{k}$)~\cite{zeng2026renderformer} & $12.04$ & $0.779$ & $0.371$ \\
& Ours (5-Step) & $\mathbf{23.86}$ & $0.910$ & $0.133$ \\
& Ours (1-Step) & $23.68$ & $\mathbf{0.918}$ & $\mathbf{0.132}$ \\
\bottomrule
\end{tabular}%
}
\end{table}

\input{fig/mesh_scaling}

\subsection{Ablation Studies and Analysis}
\label{sec:exp_ablations}

\paragraph{Scene Encoder Attention.}
We study how encoder attention design balances global light-transport aggregation, high-frequency fidelity, and training efficiency across four $20$-layer variants trained from scratch under the same frozen flow decoder without auxiliary sink or summary tokens (\cref{tab:ablation_encoder}):
(1)~\textbf{Full Linear} applies non-causal global linear attention in all $20$ layers, providing scene-wide coupling but compressing interactions into a fixed-size state that limits sharp visibility boundaries and specular detail;
(2)~\textbf{Full Softmax} applies global softmax attention in all $20$ layers, serving as an unpruned pairwise capacity reference;
(3)~\textbf{Hilbert SWA + Full} alternates \rftwo-style Hilbert-ordered sliding window attention~\cite{zeng2026renderformer} (window radius $256$) with full softmax ($10+10$ layers); and
(4)~\textbf{Hybrid (Linear + Full)} interleaves non-causal global linear attention with full softmax ($10+10$ layers), retaining scene-wide receptive fields in every layer while replacing half of the full softmax layers with global linear attention.
We train on $1{,}000$ hybrid scenes ($3{,}000$ views), using corrected RGB targets from the first update, and compare the $10{,}000$-update checkpoints on $32$ held-out scenes ($64$ views).
At this checkpoint, full softmax yields the best reconstruction metrics, followed by our hybrid, Hilbert SWA + Full, and Full Linear.

\input{fig/decoder_ablation}

\paragraph{Decoder Paradigm and One-Step Distillation.}
Following prior feed-forward renderers~\cite{zeng2025renderformer,zeng2026renderformer}, we also evaluated direct pixel regression via a DPT head~\cite{ranftl2021vision} on our backbone, which struggles to resolve sharp specular highlights, intricate shadows, and refractive caustics (\cref{tab:ablation_decoder,fig:decoder_ablation}), motivating our latent flow-matching decoder.
While $5$-step flow sampling with CFG restores sharp appearance at the cost of iterative decoder evaluations, running the un-distilled teacher for a single step reverts to blurred shading (\cref{fig:decoder_ablation}): starting from pure noise at $t=0$, a single velocity prediction approximates the conditional mean of the target latent, behaving like a latent-space regressor with high PSNR but washed-out high-frequency effects.
Distilling the teacher into a single conditional pass achieves the best reconstruction accuracy while matching the teacher's perceptual sharpness at single-step latency ($10\times$ faster than $5$-step CFG).

\paragraph{Sparse Voxel Resolution.}
Unlike triangle-token renderers whose sequence length scales with mesh tessellation, \paper's spatial granularity is governed by the sparse voxel resolution $N^3$ (\cref{tab:resolution_scaling}).
Because active voxels populate surfaces rather than empty volume, increasing $N$ from $256^3$ (zero-shot) and $512^3$ to $1024^3$ grows the active token count sub-cubically while substantially sharpening fine geometry, silhouettes, and caustic focal regions.
Meanwhile, because camera self-attention operates on a fixed 2D image latent grid, per-view decoding latency increases only modestly with $N$, concentrating the scaling cost in the once-per-scene encoder.

\paragraph{Downstream Application: Latent Inverse Rendering.}
Because our distilled renderer is deterministic and end-to-end differentiable, image gradients backpropagate directly into 3D scene latents in a single forward pass per view.
On a $21$-case self-rendered suite, optimizing appearance latents generalizes reliably to withheld viewpoints and recovers coarse albedo, while revealing physical ambiguity under fixed lighting and the requirement of active voxel support for shape recovery (see \cref{fig:inverse_one_step} for visuals and the supplementary material for full setup and quantitative details).

\begin{table}[t]
\centering
\small
\caption{\textbf{Ablation of Scene Encoder Attention} at $10$K updates on $32$ held-out scenes ($64$ views). Times are median seconds per training iteration and per rendered view.}
\label{tab:ablation_encoder}
\setlength{\tabcolsep}{3pt}
\resizebox{\linewidth}{!}{%
\begin{tabular}{lccccc}
\toprule
\textbf{Encoder} & \textbf{PSNR} $\uparrow$ & \textbf{SSIM} $\uparrow$ & \textbf{LPIPS} $\downarrow$ & \textbf{Train (s)} $\downarrow$ & \textbf{Render (s)} $\downarrow$ \\
\midrule
Full Linear & $20.895$ & $0.7597$ & $0.2308$ & $\underline{2.47}$ & $\underline{1.159}$ \\
Full Softmax & $\mathbf{21.502}$ & $\mathbf{0.7675}$ & $\mathbf{0.2225}$ & $2.66$ & $1.160$ \\
Hilbert SWA + Full~\cite{zeng2026renderformer} & $21.124$ & $0.7650$ & $0.2252$ & $\mathbf{2.35}$ & $\mathbf{1.146}$ \\
Hybrid (Linear + Full) & $\underline{21.250}$ & $\underline{0.7665}$ & $\underline{0.2227}$ & $2.60$ & $1.164$ \\
\bottomrule
\end{tabular}%
}
\end{table}

\begin{table}[t]
\centering
\small
\caption{\textbf{Ablation of Decoder Paradigm and Distillation} on $124$ held-out scenes ($494$ views). The flow teacher and the distilled decoder are the $5$-step and $1$-step inference modes of \paper.}
\label{tab:ablation_decoder}
\resizebox{\linewidth}{!}{%
\begin{tabular}{lcccc}
\toprule
\textbf{Decoder Variant} & \textbf{PSNR} $\uparrow$ & \textbf{SSIM} $\uparrow$ & \textbf{LPIPS} $\downarrow$ & \textbf{Dec.\ (s)} $\downarrow$ \\
\midrule
Direct Pixel Reg.\ (DPT)~\cite{ranftl2021vision} & $18.08$ & $0.472$ & $0.3868$ & $\mathbf{0.10}$ \\
Flow Teacher (1-Step) & $20.71$ & $0.710$ & $0.2928$ & $0.11$ \\
Flow Teacher (5-Step CFG) & $19.91$ & $0.738$ & $0.2531$ & $1.11$ \\
Distilled (1-Step) & $\mathbf{21.04}$ & $\mathbf{0.757}$ & $\mathbf{0.2503}$ & $0.11$ \\
\bottomrule
\end{tabular}%
}
\end{table}

\begin{table}[t]
\centering
\small
\caption{\textbf{Impact of Sparse Voxel Resolution} on the Caustic Benchmark with the $5$-step flow teacher; $256^3$ is zero-shot.}
\label{tab:resolution_scaling}
\resizebox{\linewidth}{!}{%
\begin{tabular}{lccccc}
\toprule
\textbf{Voxel (Latent)} & \textbf{Mean Tokens $T$} & \textbf{Enc.\ (s)} $\downarrow$ & \textbf{Dec.\ (s)} $\downarrow$ & \textbf{PSNR} $\uparrow$ & \textbf{LPIPS} $\downarrow$ \\
\midrule
$256^3$ ($16^3$) & $0.87\text{k}$ & $\mathbf{0.052}$ & $\mathbf{0.79}$ & $11.81$ & $0.398$ \\
$512^3$ ($32^3$) & $3.56\text{k}$ & $0.061$ & $0.83$ & $13.52$ & $0.288$ \\
$1024^3$ ($64^3$) & $18.1\text{k}$ & $0.209$ & $1.10$ & $\mathbf{22.53}$ & $\mathbf{0.127}$ \\
\bottomrule
\end{tabular}%
}
\end{table}

\input{fig/inverse_rendering}

%% file: fig/comparison.tex
\newcommand{\cmpW}{0.1165\linewidth}
\newcommand{\cmpRow}[1]{\rotatebox{90}{\makebox[\cmpW][c]{\scriptsize #1}}}
\newcommand{\cmpHead}[1]{{\scriptsize #1}}
\newcommand{\cmpImg}[1]{\includegraphics[width=\cmpW]{fig/comparison/#1.jpg}}
\newcommand{\cmpTag}[2]{\cmpImg{#1}\hspace{-\cmpW}\rlap{\raisebox{\dimexpr\cmpW-8.5pt\relax}{\hspace{1.5pt}{\setlength{\fboxsep}{1pt}\colorbox{black!60}{\color{white}\tiny #2}}}}\hspace{\cmpW}}
\begin{figure*}[t]
    \centering
    \setlength{\tabcolsep}{0.5pt}
    \renewcommand{\arraystretch}{0.5}
    \begin{tabular}{@{}c*{4}{c}@{\hspace{6pt}}c*{4}{c}@{}}
        & \cmpHead{Reference} & \cmpHead{Ours (5-step)} & \cmpHead{Cosmos-DR} & \cmpHead{\rftwo}
        & & \cmpHead{Reference} & \cmpHead{Ours (5-step)} & \cmpHead{Cosmos-DR} & \cmpHead{\rftwo} \\[2pt]
        \cmpRow{Synthetic} & \cmpImg{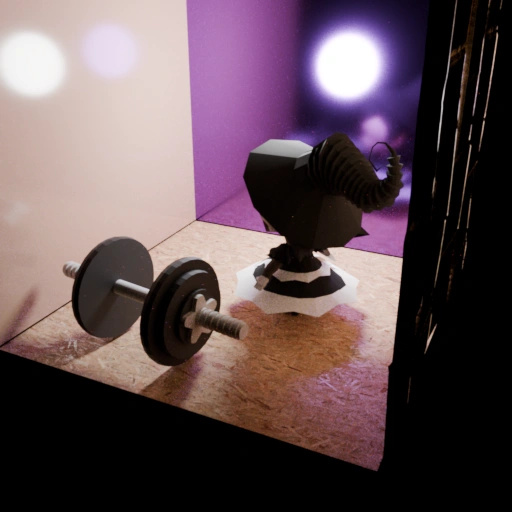} & \cmpTag{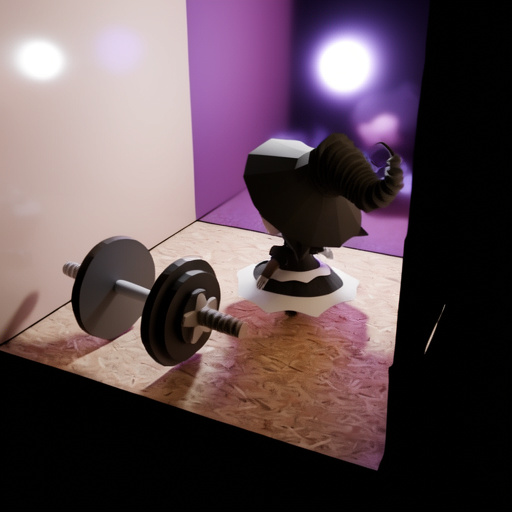}{23.80} & \cmpTag{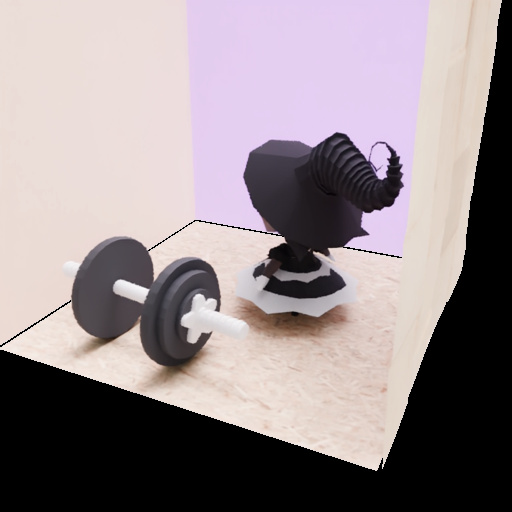}{8.98} & \cmpTag{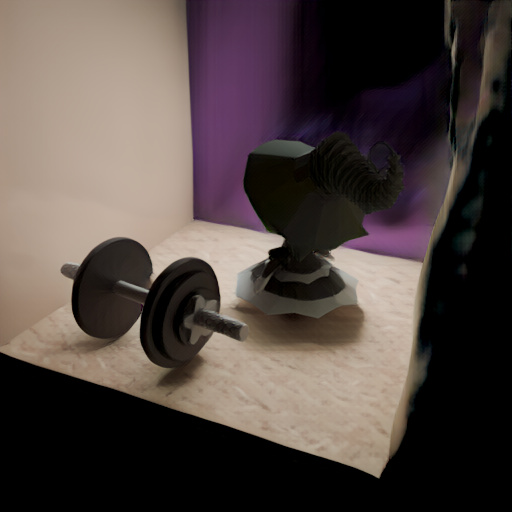}{12.81}
        & \cmpRow{3D-Front} & \cmpImg{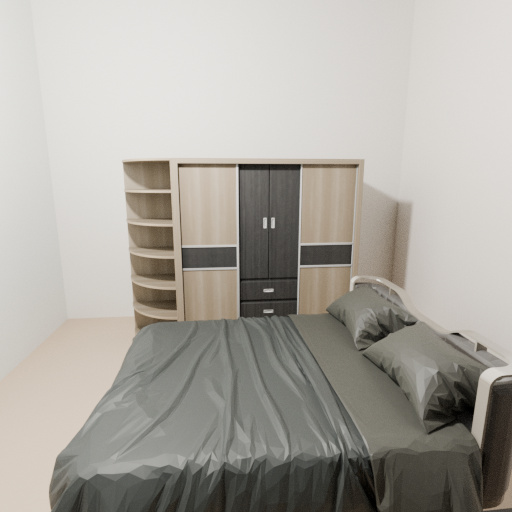} & \cmpTag{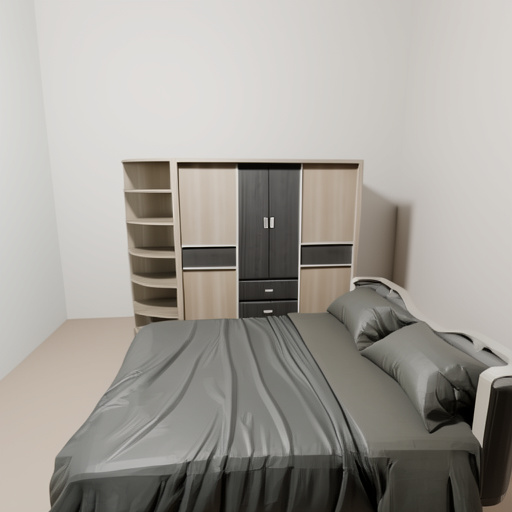}{23.81} & \cmpTag{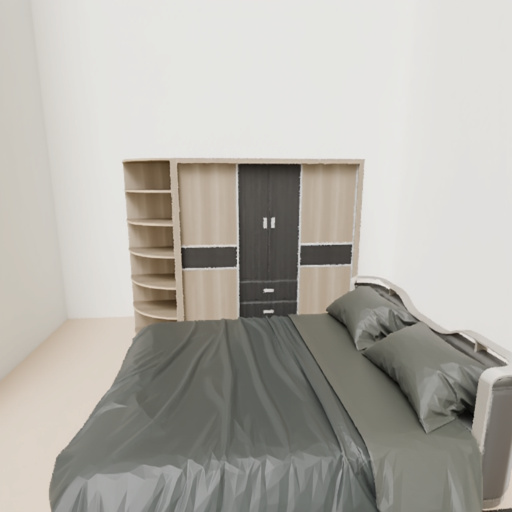}{18.52} & \cmpTag{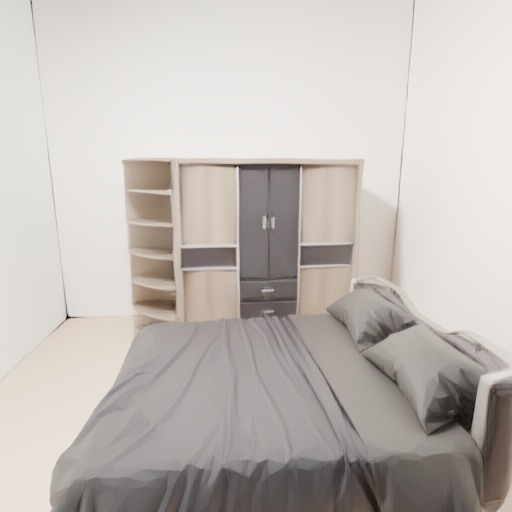}{19.33} \\
        \cmpRow{3D-Front} & \cmpImg{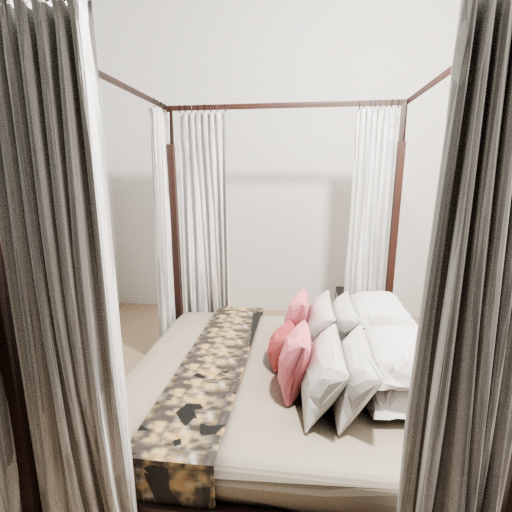} & \cmpTag{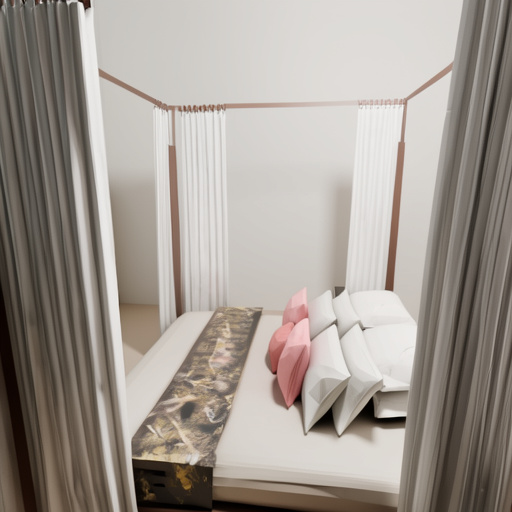}{19.13} & \cmpTag{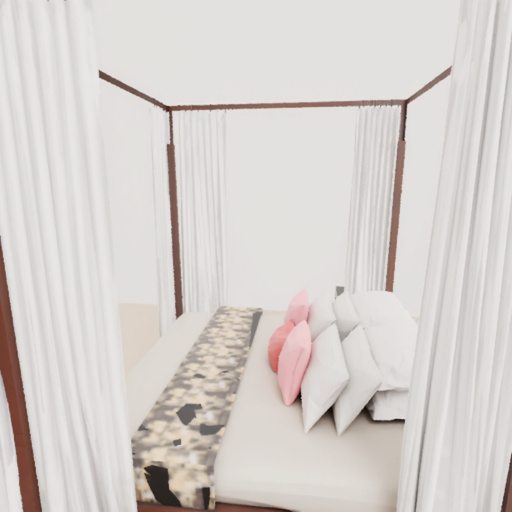}{10.63} & \cmpTag{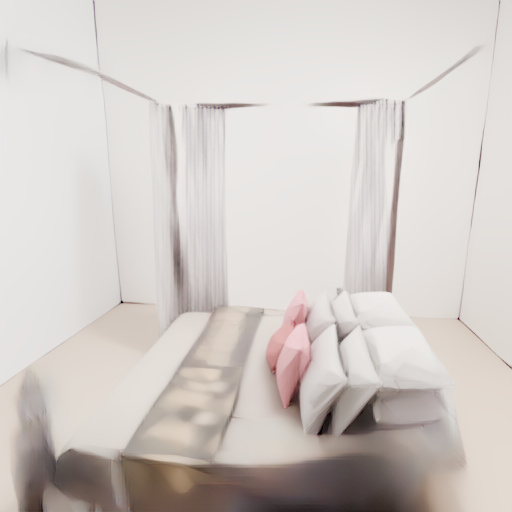}{10.38}
        & \cmpRow{Caustic} & \cmpImg{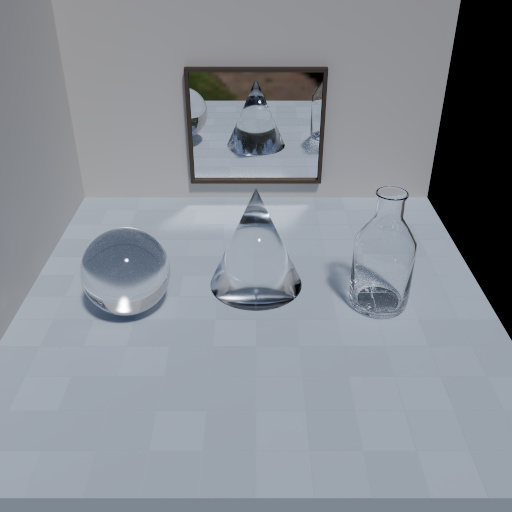} & \cmpTag{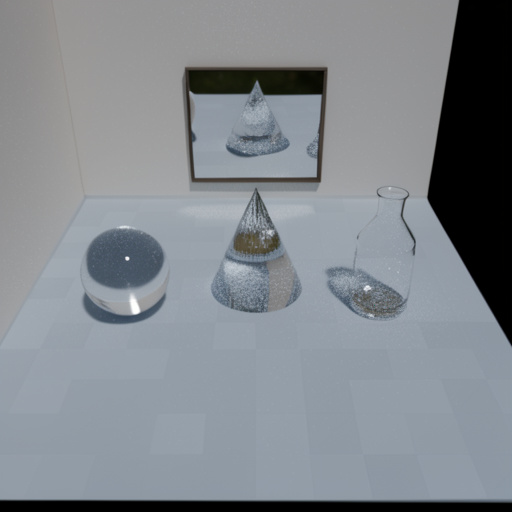}{19.93} & \cmpTag{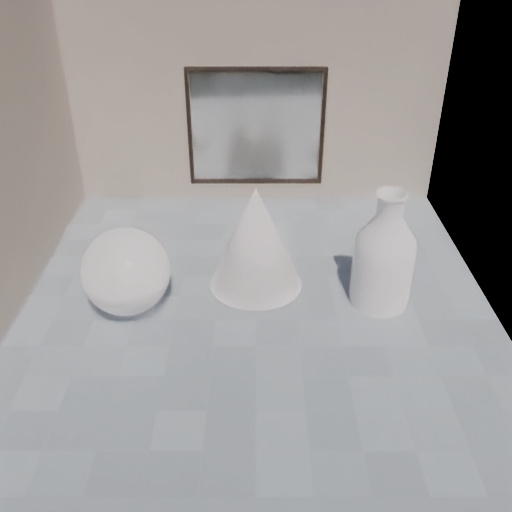}{20.27} & \cmpTag{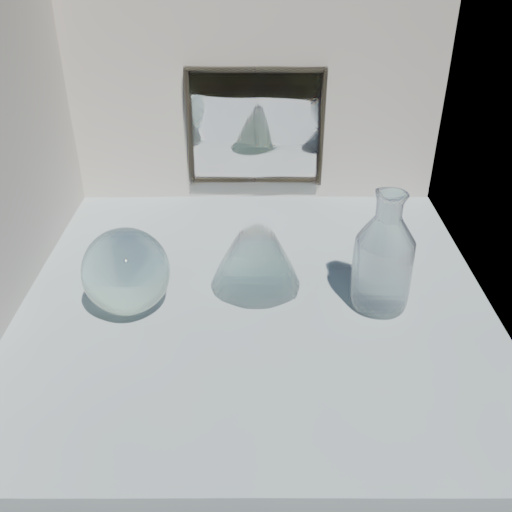}{17.39} \\
    \end{tabular}
    \caption{\textbf{Qualitative comparison with prior feed-forward renderers} on held-out views from the synthetic test set, 3D-Front rooms~\cite{fu20213d}, and the caustic benchmark (\cref{tab:main_comparison}); corner labels give PSNR (dB).}
    \label{fig:qual_comparison}
\end{figure*}

%% file: fig/mesh_scaling.tex
\newcommand{\msW}{0.2370\linewidth}
\newcommand{\msHead}[1]{{\scriptsize #1}}
\newcommand{\msRow}[1]{\rotatebox{90}{\makebox[\msW][c]{\scriptsize #1}}}
\newcommand{\msImg}[1]{\includegraphics[width=\msW]{fig/mesh_scaling/#1.jpg}}
\newcommand{\msLab}[1]{{\setlength{\fboxsep}{1pt}\colorbox{black!60}{\color{white}\tiny #1}}}
\newcommand{\msTag}[3]{\msImg{#1}\hspace{-\msW}\rlap{\raisebox{\dimexpr\msW-8.5pt\relax}{\hspace{1.5pt}\msLab{#2}}}\ifx\relax#3\relax\else\rlap{\raisebox{1.5pt}{\hspace{1.5pt}\msLab{#3}}}\fi\hspace{\msW}}
\newcommand{\msSep}{\,$\cdot$\,}
\newcommand{\msCadTok}{17.6k}
\newcommand{\msCadTime}{0.35}
\begin{figure}[t]
    \centering
    \setlength{\tabcolsep}{0.5pt}
    \renewcommand{\arraystretch}{0.5}
    \begin{tabular}{@{}ccccc@{}}
        & \msHead{Reference} & \msHead{Ours (1-step)} & \multicolumn{2}{c}{\msHead{\rftwo}} \\[2pt]
        \msRow{Grain Tower} & \msTag{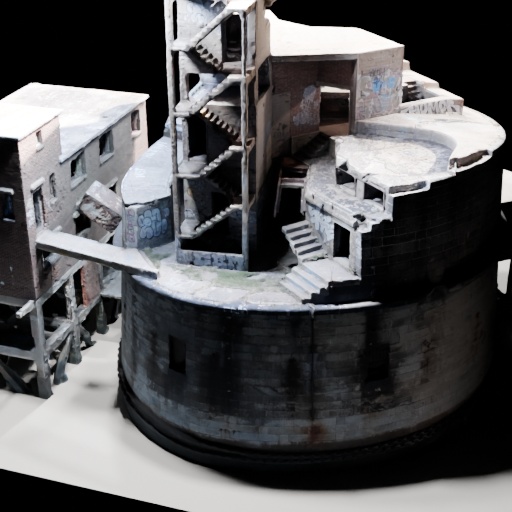}{939k tris}{} & \msTag{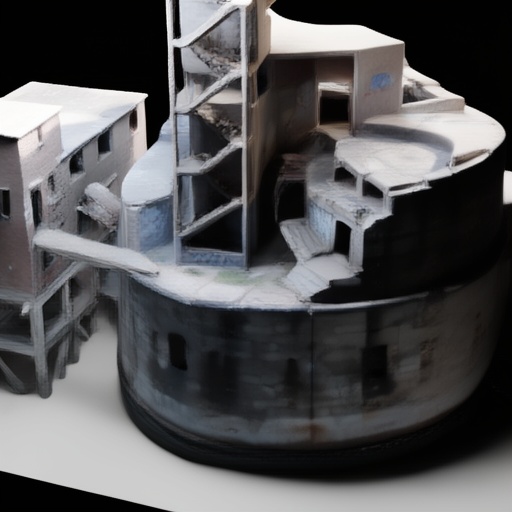}{9.6k tokens}{16.30 dB\msSep 0.24\,s} & \msTag{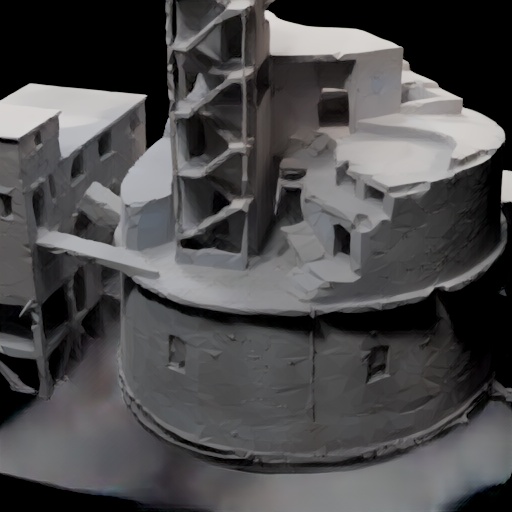}{64k tris}{11.87 dB\msSep 0.80\,s} & \msTag{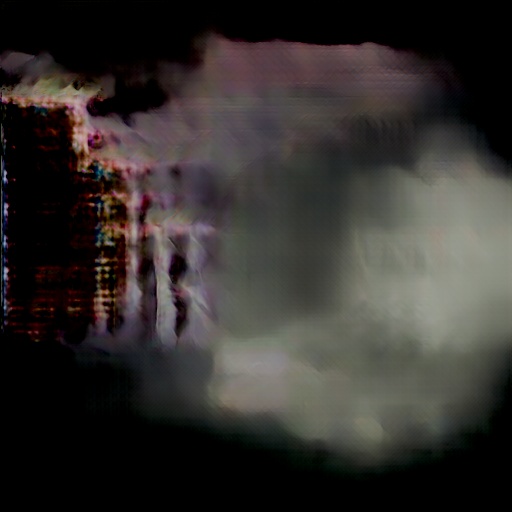}{939k tris (full)}{7.05 dB\msSep OOM} \\
        \msRow{Voronoi column} & \msTag{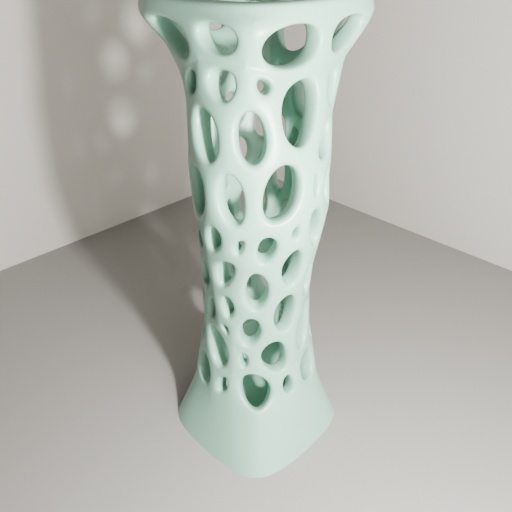}{755k tris}{} & \msTag{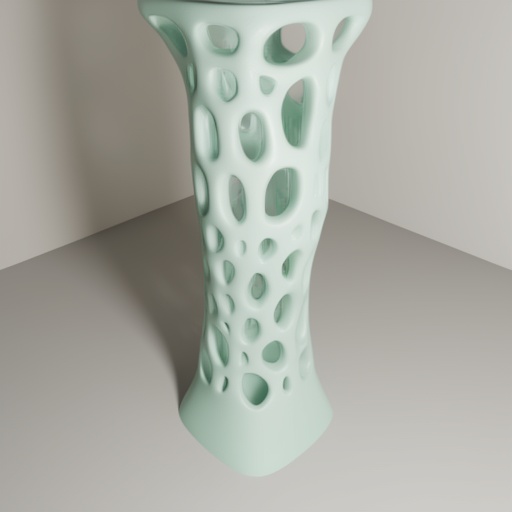}{\msCadTok\ tokens}{22.99 dB\msSep \msCadTime\,s} & \msTag{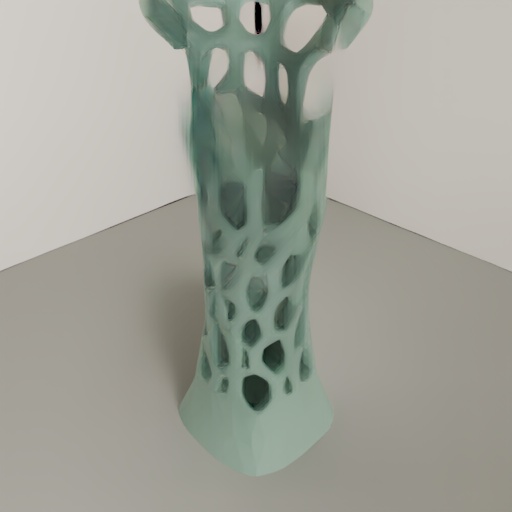}{64k tris}{14.67 dB\msSep 0.84\,s} & \msTag{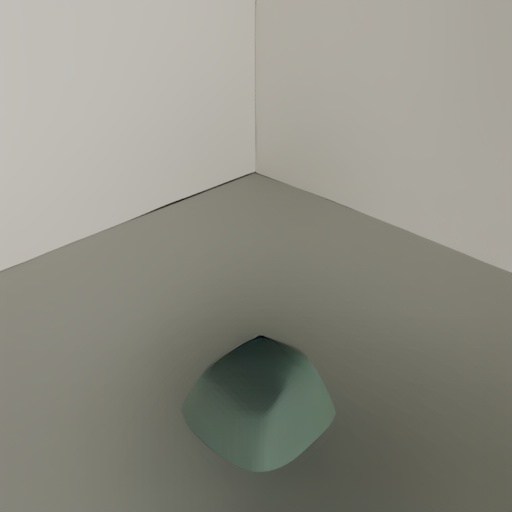}{200k tris}{12.14 dB\msSep 3.14\,s} \\
    \end{tabular}
    \caption{\textbf{Mesh Complexity Scaling} on an H100 ($939\text{k}$ exceeds $80\text{ GB}$ for \rftwo; collapsed with extended memory).}
    \label{fig:mesh_scaling}
\end{figure}

%% file: fig/decoder_ablation.tex
\newcommand{\daW}{0.1955\linewidth}
\newcommand{\daHead}[1]{{\scriptsize\shortstack{#1}}}
\newcommand{\daImg}[1]{\includegraphics[width=\daW]{fig/decoder_ablation/#1.jpg}}
\newcommand{\daTag}[2]{\daImg{#1}\hspace{-\daW}\rlap{\raisebox{\dimexpr\daW-8.5pt\relax}{\hspace{1.5pt}{\setlength{\fboxsep}{1pt}\colorbox{black!60}{\color{white}\tiny #2}}}}\hspace{\daW}}
\begin{figure}[t]
    \centering
    \setlength{\tabcolsep}{0.5pt}
    \renewcommand{\arraystretch}{0.5}
    \begin{tabular}{@{}ccccc@{}}
        \daHead{Reference} & \daHead{Pixel reg.\\(DPT)} & \daHead{Flow teacher\\(1-step)} & \daHead{Flow teacher\\(5-step)} & \daHead{Distilled\\(1-step)} \\[2pt]
        \daImg{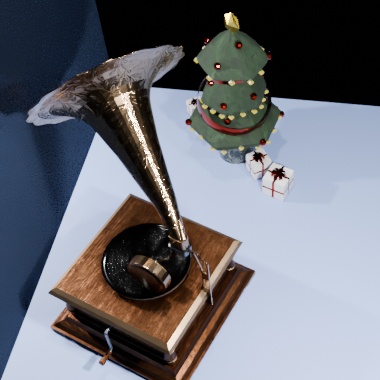} & \daImg{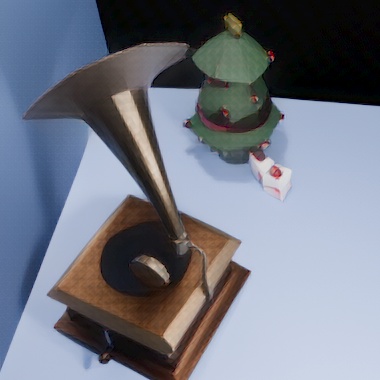} & \daImg{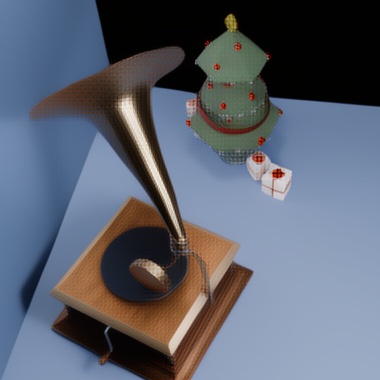} & \daImg{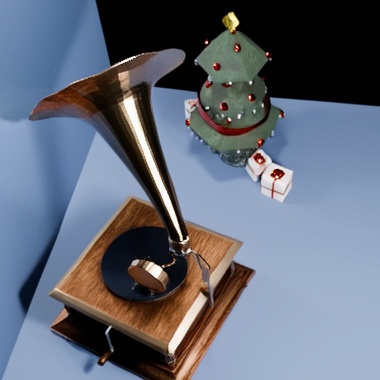} & \daImg{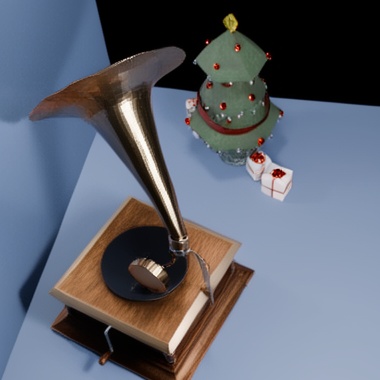} \\
        \daImg{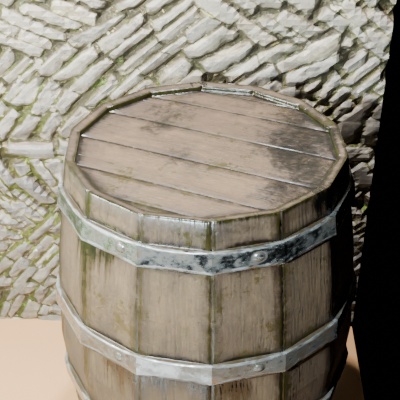} & \daImg{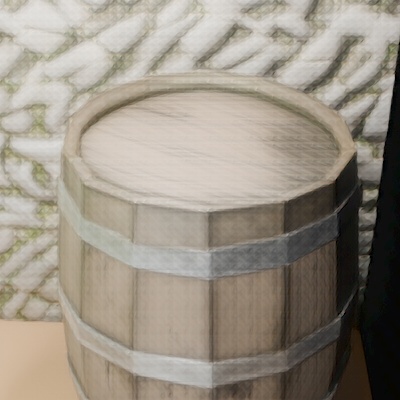} & \daImg{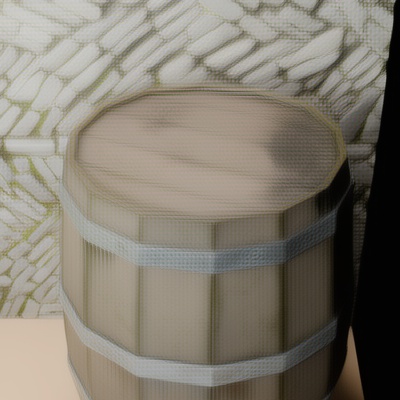} & \daImg{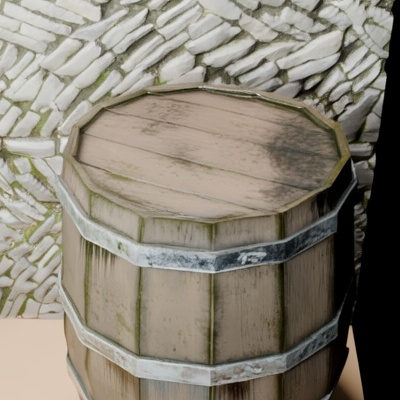} & \daImg{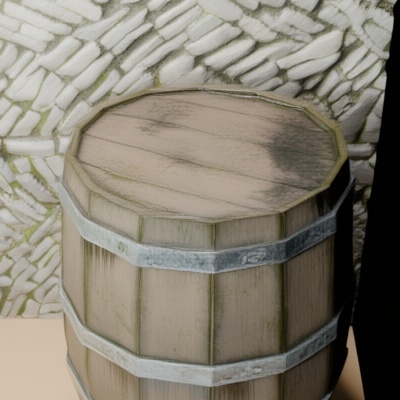} \\
        \daImg{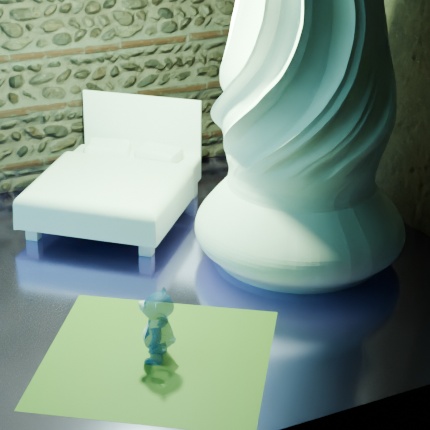} & \daImg{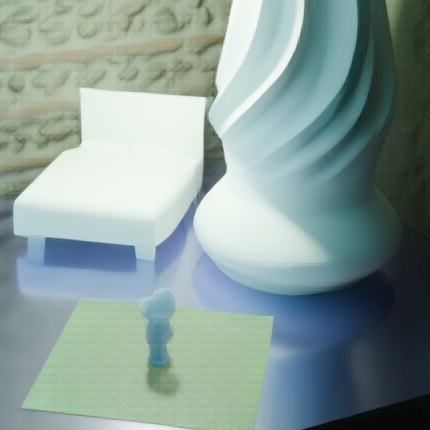} & \daImg{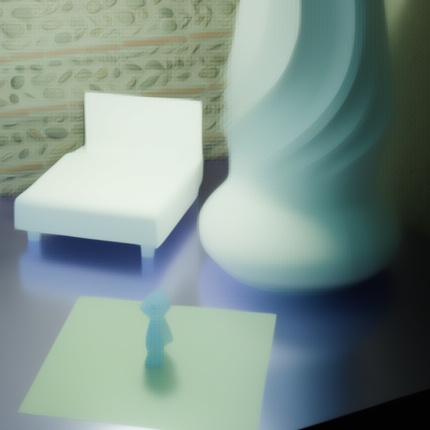} & \daImg{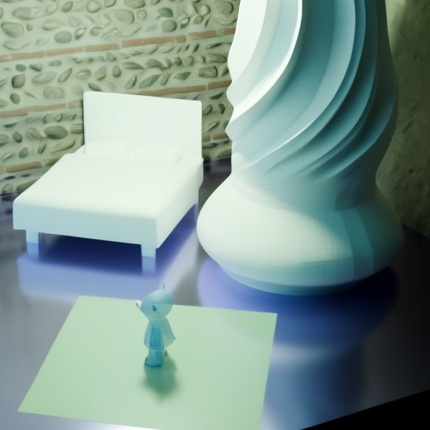} & \daImg{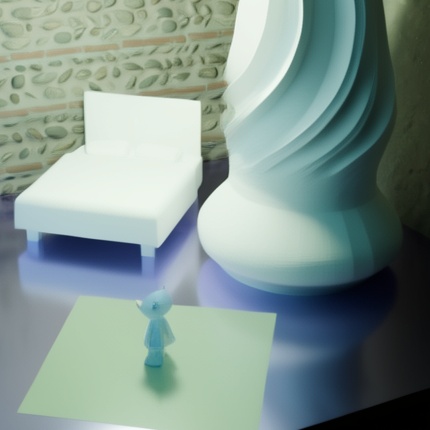} \\
    \end{tabular}
    \caption{\textbf{Decoder paradigm and distillation} (\cref{tab:ablation_decoder}). Direct pixel regression (DPT) and un-distilled $1$-step sampling blur specular and texture details, whereas our $1$-step distilled decoder matches the $5$-step teacher's sharpness in a single pass.}
    \label{fig:decoder_ablation}
\end{figure}

%% file: fig/inverse_rendering.tex
\begin{figure}[t]
    \centering
    \setlength{\tabcolsep}{1pt}
    \renewcommand{\arraystretch}{0.5}
    \begin{tabular}{@{}ccc@{}}
        \scriptsize Input & \scriptsize Recovered & \scriptsize Self-render target \\[2pt]
        \includegraphics[width=.25\linewidth,trim=90 110 90 148,clip]{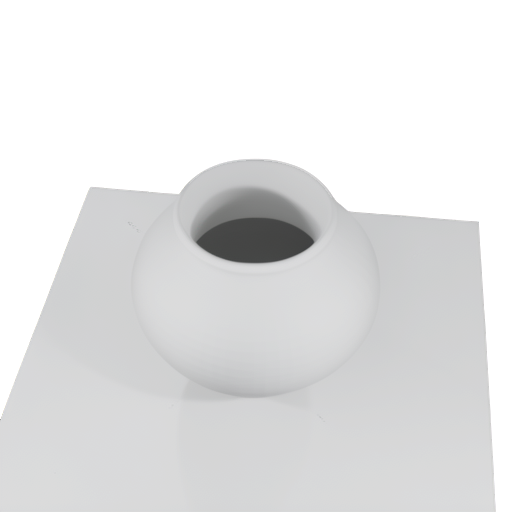} &
        \includegraphics[width=.25\linewidth,trim=90 110 90 148,clip]{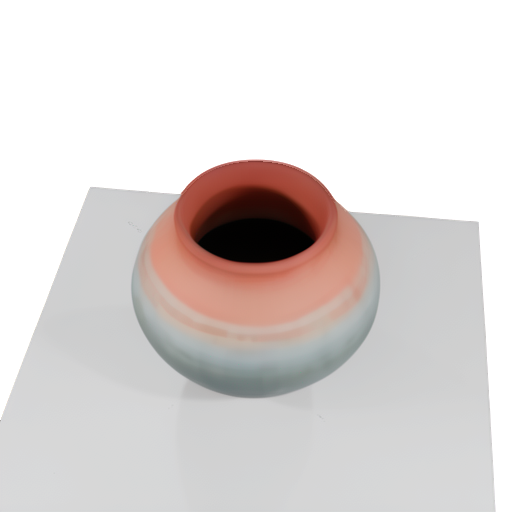} &
        \includegraphics[width=.25\linewidth,trim=90 110 90 148,clip]{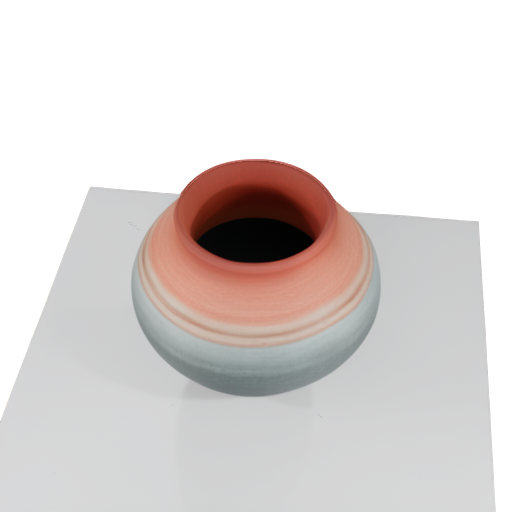}
    \end{tabular}
    \captionsetup{skip=4pt}
    \caption{\textbf{Latent-space inverse rendering.} Withheld-view albedo recovery on a ceramic pot against a self-rendered target.}
    \label{fig:inverse_one_step}
\end{figure}

%% file: sec/5_ablations.tex
\section{Limitations and Conclusion}
\label{sec:conclusion}

\paragraph{Limitations.}
While \paper scales to complex geometry and global illumination, two limitations remain:
the fixed latent grid $(N/16)^3$ (up to $64^3$ for $N=1024$) bounds sub-voxel detail under extreme close-up zoom, and our current training distribution assumes static, bounded scenes up to room scale rather than unbounded outdoor environments or heterogeneous volumetric scattering.

\paragraph{Conclusion.}
We presented \paper, a two-stage latent-space neural renderer for physically-based scene representations.
By encoding scene geometry, Principled BSDFs, and dielectric media into compact sparse voxel tokens, solving global light transport via a non-causal hybrid linear-softmax spatial transformer, and synthesizing views through a ray-conditioned latent flow decoder with one-step distillation, \paper delivers high-fidelity, view-coherent global illumination while decoupling rendering cost from polygon count.

\paragraph{Acknowledgements.}
The authors thank Chong Zeng, and Leo Kaixuan Cheng for their insightful discussion early in the project.

%% file: supp/meta.tex
\renewcommand{\topfraction}{0.92}
\renewcommand{\bottomfraction}{0.92}
\renewcommand{\dbltopfraction}{0.92}
\renewcommand{\textfraction}{0.05}
\renewcommand{\floatpagefraction}{0.88}
\renewcommand{\dblfloatpagefraction}{0.88}

\input{supp/7_method_details}

\input{supp/8_data_generation}
\input{fig/supp_high_poly_cad}
\input{supp/14_baselines}
\input{fig/supp_bitterli}
\input{supp/13_user_study}
\input{supp/5_high_poly_cad}
\input{supp/6_bitterli}
\input{fig/supp_envmap}
\input{fig/supp_consistency}
\input{supp/11_envmap_relighting}
\input{supp/9_multiview_consistency}
\input{fig/supp_runtime_scaling}
\input{supp/3_runtime_scaling}
\input{fig/supp_encoder_attention}
\input{supp/1_encoder_attention}
\input{supp/2_distillation}

\input{fig/supp_voxel_resolution}
\input{supp/4_voxel_resolution}
\input{supp/12_inverse_rendering}

\input{fig/supp_non_mesh}
\input{fig/supp_resolution_scaling}
\input{supp/7_non_mesh_primitives}

\input{supp/10_resolution_scaling}
\input{supp/0_video_material}

%% file: supp/7_method_details.tex
\section{Implementation and Training Details}
\label{sec:supp_method}

\paragraph{Architecture.}
The scene encoder stacks $20$ pre-norm transformer blocks of width $1024$ with $8$ heads, RMSNorm, and QK normalization, alternating non-causal linear and full softmax attention ($10+10$, as in \cref{tab:ablation_encoder}) with attention residuals~\cite{team2026attention} across groups of $4$ blocks.
Its inputs are SC-VAE~\cite{xiang2026native} tokens on a $64^3$ lattice ($1024^3$ voxels), $32$ register tokens, and, when present, $64$ environment-map tokens.
The $20$-block camera decoder (width $1536$, $12$ heads) concatenates the noisy FLUX.2~\cite{labs2025flux} latent ($64\times64\times32$ at $512^2$) with per-patch ray features, each projected to $768$ channels; each block applies scene cross-attention and shifted $8\times8$-window self-attention~\cite{liu2021swin}, with a convolutional readout head tapping four evenly spaced blocks ($1.07\text{B}$ total parameters, $0.72\text{B}$ in the decoder).

\vspace{-4pt}
\paragraph{Training.}
Chronologically, we first train \paper as a deterministic transformer in BF16 (Stage~0: $512^3\!\to\!1024^3$ voxels, $50\text{k}$ steps) using MuonH~\cite{wen2026fantastic} ($\text{lr}=2.5\times10^{-3}$, momentum $0.9$, $5$ Newton--Schulz steps) on 2D matrices and AdamW ($\text{lr}=3\times10^{-4}$) on remaining parameters.
While it quickly learns layout and coarse lighting, it hits a bottleneck: no matter how long it is trained, deterministic regression blurs sharp reflections, shadows, and caustics (\cref{tab:ablation_decoder,fig:decoder_ablation}).
Because even a brief phase of conditional flow matching already surpasses this converged transformer, we switch to flow matching (Stage~1) and continue from the Stage~0 backbone (retaining the encoder and adapting the decoder to noisy latents and rays), training end to end for $135\text{k}$ steps on $16$ NVIDIA H100 GPUs ($\sim$4 days) with AdamW ($\beta=(0.9, 0.95)$, no weight decay, grad clip $1$, $\text{lr}=4\times10^{-4}$), logit-normal flow-time sampling, noise scale $\sigma=2$, $10\%$ CFG dropout, and mixed $1024^3$ and $512^3$ batches.
We then fine-tune in two stages ($14\text{k}+5\text{k}$ steps) on the targeted subsets (\cref{sec:supp_data}), heavily weighted toward $1024^3$ scenes, with AdamW ($\text{lr}=10^{-4}$, $\sim$2 days on $16$ H100 GPUs).

\vspace{-4pt}
\paragraph{Distillation.}
The one-step student starts from the teacher decoder and trains for $5\text{k}$ updates with AdamW ($\text{lr}=5\times10^{-6}$, $\sim\!4\text{ h}$ on $4$ H100 GPUs) with the encoder and VAEs frozen.
Teacher targets use $5$ Euler steps with CFG $2$, and \cref{eq:distill_loss} sets $\lambda_1=0.5$, $\lambda_2=0.05$, and $\lambda_3=0.5$.
All reported one-step results keep $\boldsymbol{x}_{\text{init}}$ fixed to its Gaussian draw (\cref{sec:supp_distillation}).

\vspace{-4pt}
\paragraph{Inference.}
The $5$-step mode integrates \cref{eq:flow_velocity} over $5$ uniform Euler steps with CFG $2$ ($10$ decoder passes per view), whereas the $1$-step mode runs the student once.
Both run in BF16 with FlashAttention, evaluating the encoder once per scene (\cref{sec:supp_runtime}).

%% file: supp/8_data_generation.tex
\section{Training Data Generation}
\label{sec:supp_data}

To supervise physically based light transport at scale, including refractive and participating media, we curate over $660\text{k}$ procedural scenes pairing multi-view path-traced renders with full scene descriptions (geometry, PBR materials and textures, media, lights, and cameras), voxelized as in \cref{sec:method_slat}.

\vspace{-4.5pt}
\paragraph{Scene composition and textures.}
Each scene places $1$--$3$ Objaverse-LVIS objects~\cite{deitke2023objaverse} with their own PBR materials in a $4\text{ m}$ room ($0$--$3$ walls) or a Cornell box, scaled to similar footprints, randomly rotated, and kept apart.
Floor and walls use random CC0 PBR texture sets\footnote{Poly Haven (\url{https://polyhaven.com/textures}), ambientCG (\url{https://ambientcg.com}), and cgbookcase (\url{https://www.cgbookcase.com/textures}).} (albedo, roughness, normal, displacement) or random metal, dielectric, and semi-transparent materials.

\vspace{-4.5pt}
\paragraph{Camera view sampling.}
Views are drawn from five sampling modes: static open-side views, fixed frontal Cornell views, orbital views around the open room side, collision-free interior views facing nearby objects, and dolly-zoom views ($f \propto r$ to preserve subject size across distances), spanning telephoto to wide-angle focal lengths.

\vspace{-4.5pt}
\paragraph{Lighting modes.}
Point lights move along a B\'ezier curve, a spiral, or a mix of both, or form a rotating rig of up to six lights, taking white or random blackbody colors.
Other scenes use a Poly Haven HDRI\footnote{\url{https://polyhaven.com/hdris}.}, rotated across multi-view renders.

\vspace{-4.5pt}
\paragraph{Caustics and media.}
Each caustic scene includes at least one refractive object (a primitive or watertight glass-like Objaverse mesh) and optionally a refractive divider wall, modeled as clear glass, a glass shell over an opaque core, or a tinted homogeneous medium with sampled IOR, roughness, extinction color, transmittance $\xi$, and scattering albedo.

\vspace{-4.5pt}
\paragraph{Rendering.}
Non-refractive scenes use Blender Cycles, while caustic scenes use Mitsuba~3~\cite{jakob2022mitsuba} volumetric path tracing at $6{,}144$ spp to model refraction, absorption, and scattering.
Both renderers share consistent light units and AgX tone mapping\footnote{\url{https://github.com/sobotka/AgX}.}, with path-space regularization~\cite{kaplanyan2013path} suppressing fireflies on sunlit and 3D-Front glass scenes.

\vspace{-4.5pt}
\paragraph{Fine-tuning subsets.}
The final training stages add about $10\text{k}$ targeted scenes: sunlit glass rooms, Cornell boxes under sun and sky, reflective rooms with mirrors and chrome, and 3D-Front~\cite{fu20213d} rooms with glassware and mirrors.
No Bitterli scene and none of the 3D-Front rooms in our test benchmarks are used for training.

%% file: fig/supp_high_poly_cad.tex
\newcommand{\cadTileW}{1.318in}
\newcommand{\cadRow}[1]{\rotatebox{90}{\makebox[\cadTileW][c]{\scriptsize\textbf{#1}}}}
\newcommand{\cadHead}[1]{\textbf{#1}}
\newcommand{\cadImg}[1]{\includegraphics[width=\cadTileW]{fig/supp_high_poly_cad/#1.png}}
\newcommand{\cadLab}[1]{{\setlength{\fboxsep}{1.4pt}\colorbox{black!65}{\color{white}\scriptsize #1}}}
\newcommand{\cadTag}[2]{\cadImg{#1}\hspace{-\cadTileW}\rlap{\raisebox{2pt}{\hspace{2pt}\cadLab{#2}}}\hspace{\cadTileW}}
\begin{figure*}[!t]
    \centering
    \footnotesize
    \setlength{\tabcolsep}{0pt}
    \renewcommand{\arraystretch}{0}
    \resizebox{\textwidth}{!}{%
        \begin{tabular}{@{}p{0.18in}@{}*{5}{@{\hspace{0.03in}}c}@{}}
            \multicolumn{1}{c}{}
            & \cadHead{Reference}
            & \cadHead{Ours (1-Step)}
            & \cadHead{Cosmos-DR}
            & \cadHead{\rftwo ($64\text{k}$)}
            & \cadHead{\rftwo ($200\text{k}$)} \\[3pt]
            \cadRow{Tractor ($858\text{k}$)}
            & \cadImg{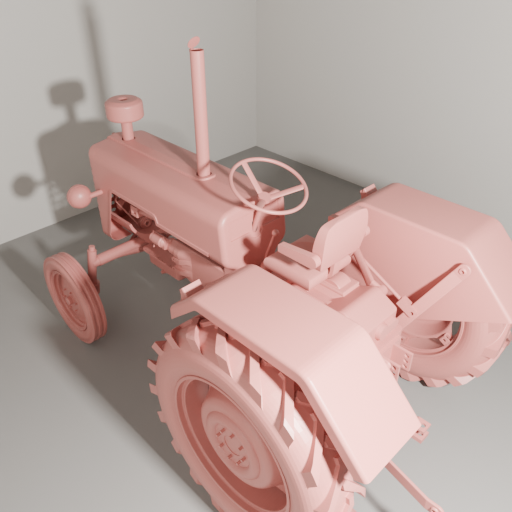}
            & \cadTag{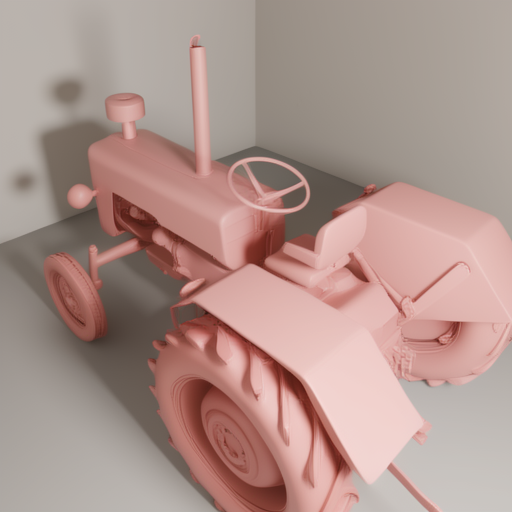}{21.47 dB}
            & \cadTag{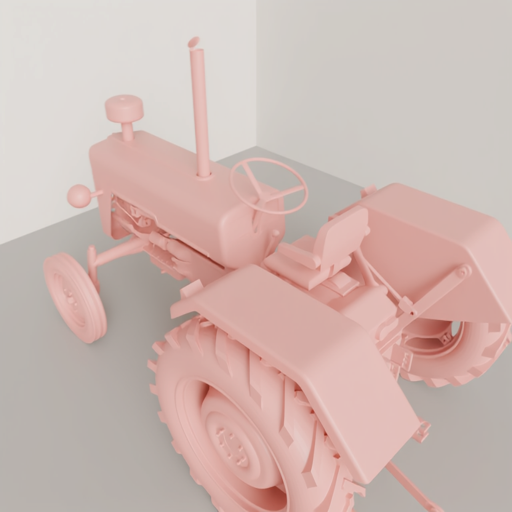}{16.65 dB}
            & \cadTag{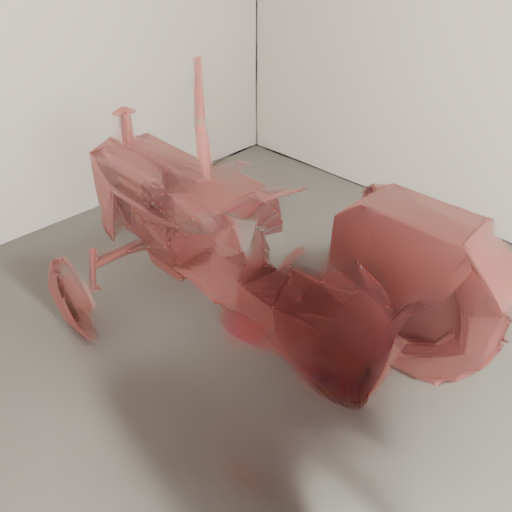}{14.18 dB}
            & \cadTag{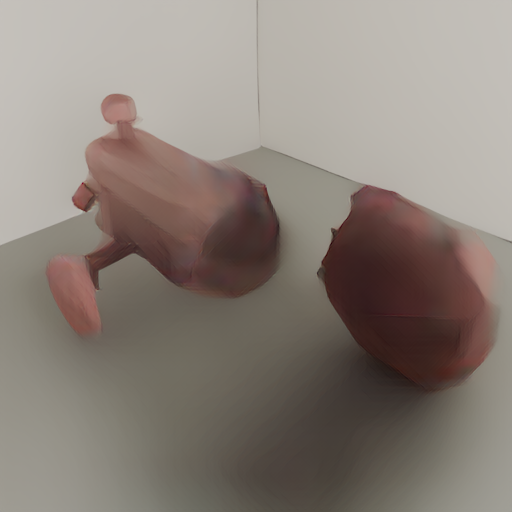}{11.32 dB} \\[0.03in]
            \cadRow{Voronoi ($755\text{k}$)}
            & \cadImg{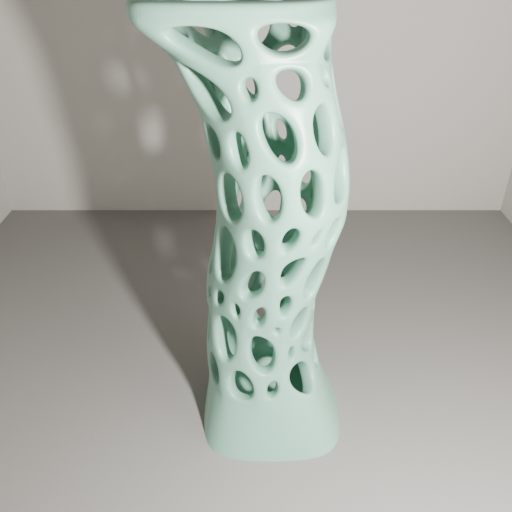}
            & \cadTag{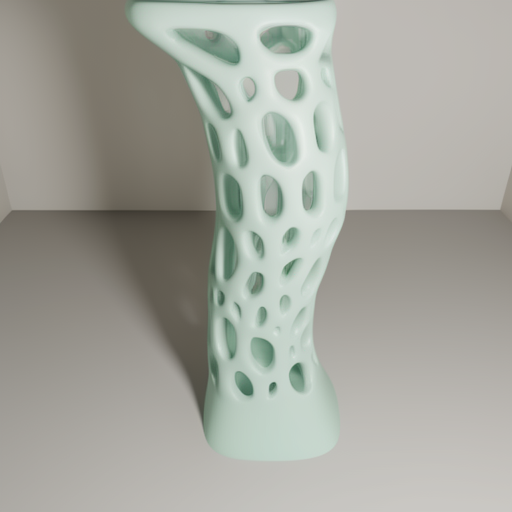}{24.92 dB}
            & \cadTag{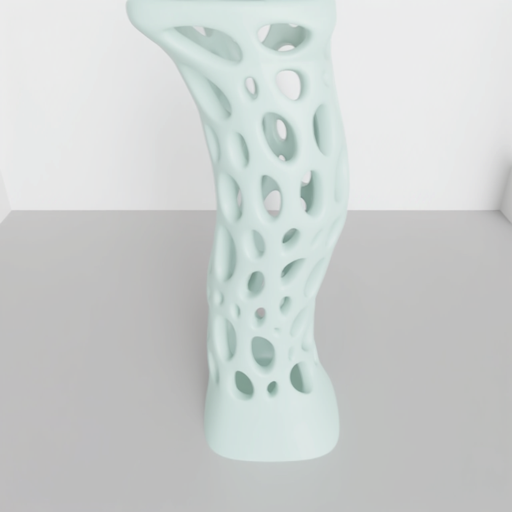}{14.55 dB}
            & \cadTag{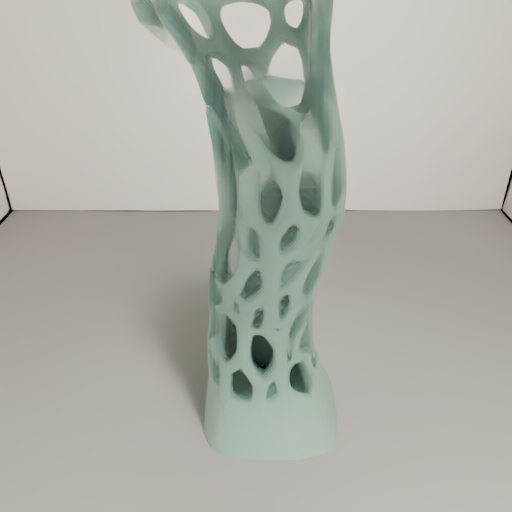}{17.16 dB}
            & \cadTag{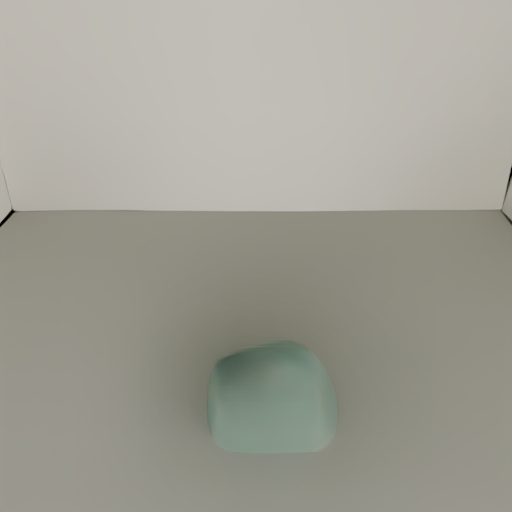}{16.31 dB} \\[0.03in]
            \cadRow{Hoist ($1.00\text{M}$)}
            & \cadImg{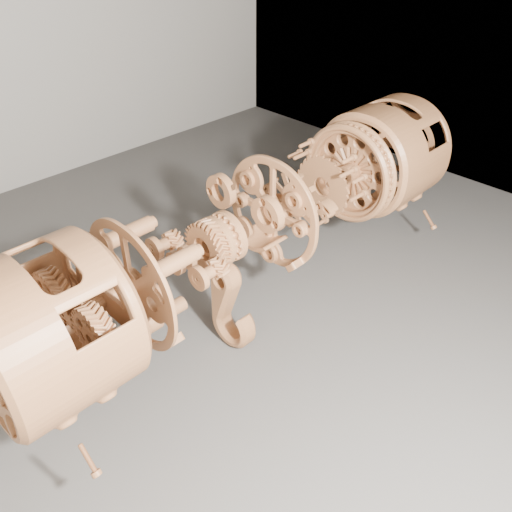}
            & \cadTag{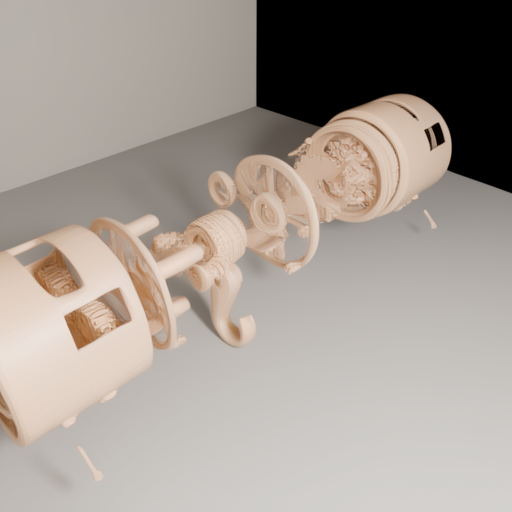}{23.77 dB}
            & \cadTag{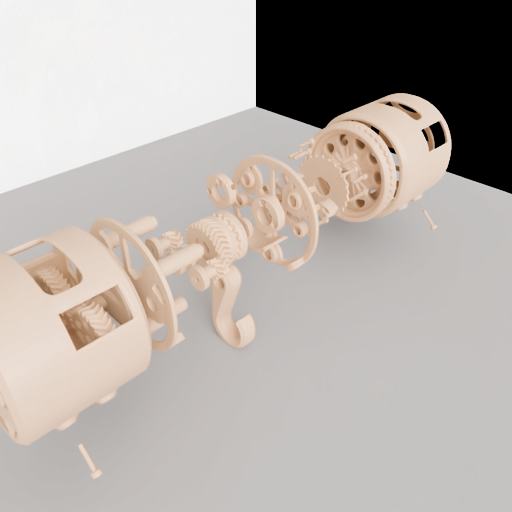}{19.11 dB}
            & \cadTag{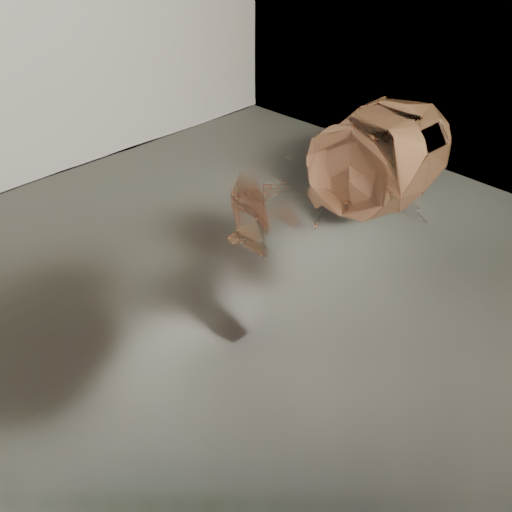}{13.07 dB}
            & \cadTag{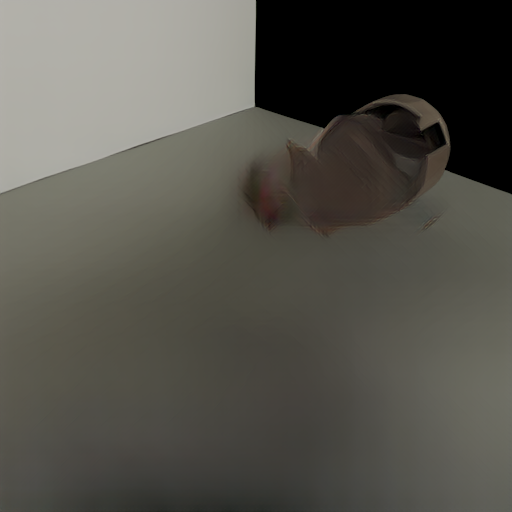}{8.16 dB} \\[0.03in]
            \cadRow{Lamp ($1.04\text{M}$)}
            & \cadImg{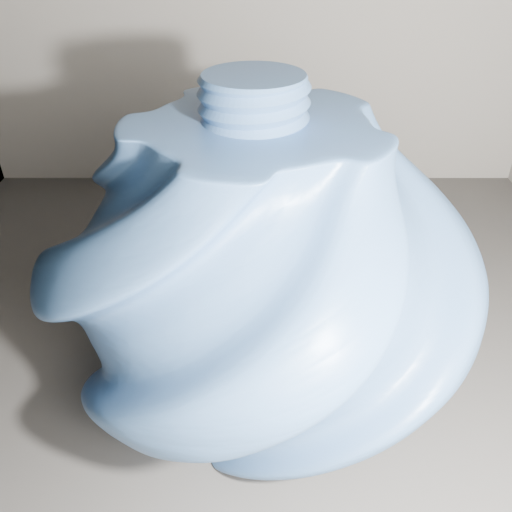}
            & \cadTag{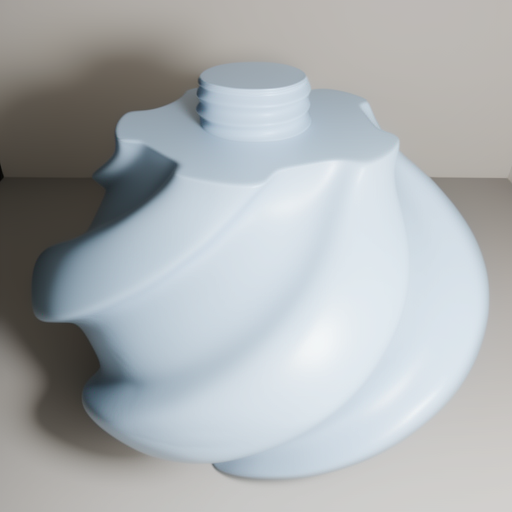}{22.78 dB}
            & \cadTag{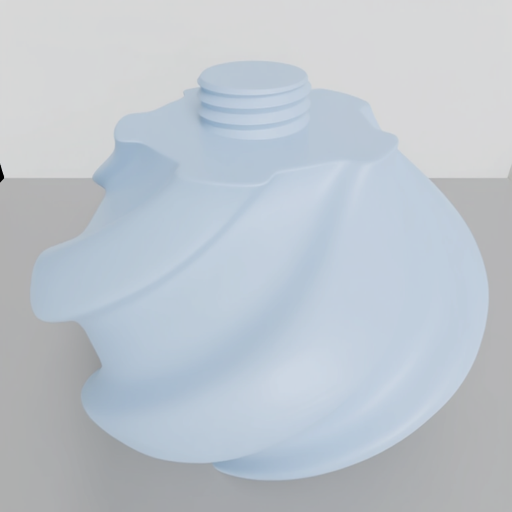}{15.95 dB}
            & \cadTag{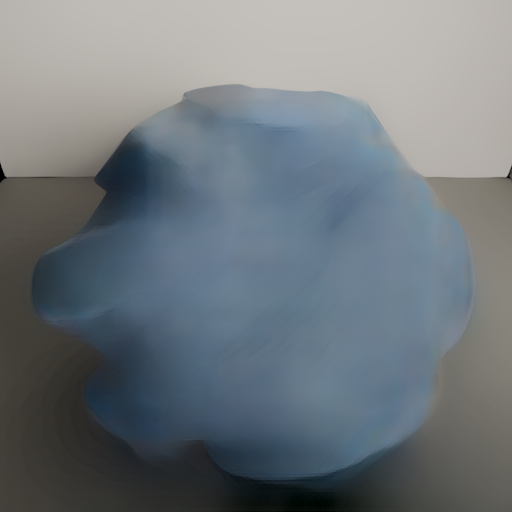}{8.91 dB}
            & \cadTag{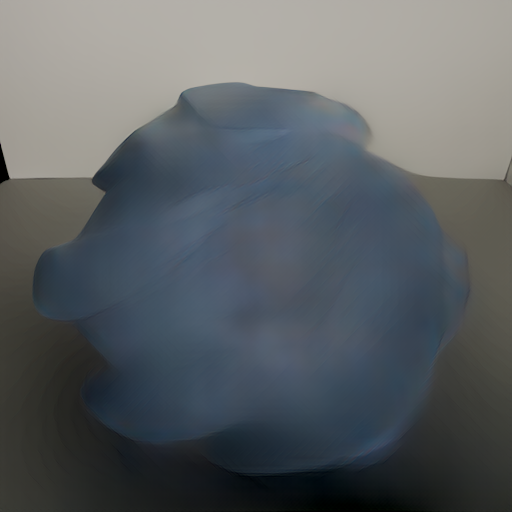}{6.86 dB}
        \end{tabular}%
    }
    \caption{\textbf{Qualitative comparison on High-Poly CAD~\cite{zhou2016thingi10k}} (\cref{tab:supp_high_poly_cad}), extending \cref{fig:mesh_scaling} with Cosmos-DR~\cite{liang2025diffusion}; corner labels report PSNR. While \rftwo~\cite{zeng2026renderformer} loses thin geometry under quadric decimation and Cosmos-DR preserves screen-space geometry but misses most cast shadows, \paper preserves both fine CAD structure and global light transport.}
    \label{fig:supp_high_poly_cad}
\end{figure*}

%% file: supp/14_baselines.tex
\section{Baseline Configuration}
\label{sec:supp_baselines}

All methods receive the same scenes, cameras, and lighting, and are scored with the same metrics at $512\times512$ output resolution against the same path-traced references.
\rftwo~\cite{zeng2026renderformer} was trained on scenes of at most $64\text{k}$ triangles, so larger meshes are simplified to $64\text{k}$ triangles by quadric decimation with exception of the High-Poly CAD experiment which additionally reports $200\text{k}$ in \cref{sec:supp_high_poly_cad}.
Cosmos-DR~\cite{liang2025diffusion} is inferenced with $15$ sampling steps, one draw per view and receives screen-space G-buffers rendered from the full-resolution ground-truth geometry, so its geometry is never simplified.
Because Cosmos-DR is conditioned on an environment map rather than on local lights, on our point-lit benchmarks it receives a camera-space environment map in which each point light appears as a spherical-Gaussian emitter in its direction from the scene center, with irradiance set by the light's power and distance; on the environment-map benchmark (\cref{sec:supp_envmap}) it receives the reference HDRI directly.
Cosmos-DR renders single frames for \cref{tab:main_comparison} and runs in video mode for the user study and the sequence benchmarks (\cref{sec:supp_user_study,sec:supp_envmap,sec:supp_consistency}).

%% file: fig/supp_bitterli.tex
\newcommand{\bitTileW}{0.922in}
\newcommand{\bitRow}[1]{\rotatebox{90}{\makebox[\bitTileW][c]{\scriptsize\textbf{#1}}}}
\newcommand{\bitHead}[1]{\scriptsize\textbf{#1}}
\newcommand{\bitImg}[1]{\includegraphics[width=\bitTileW]{fig/supp_bitterli/#1.jpg}}
\newcommand{\bitLab}[1]{{\setlength{\fboxsep}{1.1pt}\colorbox{black!65}{\color{white}\tiny #1}}}
\newcommand{\bitTag}[2]{\bitImg{#1}\hspace{-\bitTileW}\rlap{\raisebox{2pt}{\hspace{2pt}\bitLab{#2}}}\hspace{\bitTileW}}
\begin{figure*}[!t]
    \centering
    \footnotesize
    \setlength{\tabcolsep}{0pt}
    \renewcommand{\arraystretch}{0}
    \resizebox{\textwidth}{!}{%
        \begin{tabular}{@{}p{0.24in}@{}*{7}{@{\hspace{0.025in}}c}@{}}
            \multicolumn{1}{c}{}
            & \bitHead{Lego}
            & \bitHead{Bathroom 2}
            & \bitHead{Living Room}
            & \bitHead{Staircase}
            & \bitHead{Kitchen}
            & \bitHead{Dining Room}
            & \bitHead{Classroom} \\[3pt]
            \bitRow{Reference}
            & \bitImg{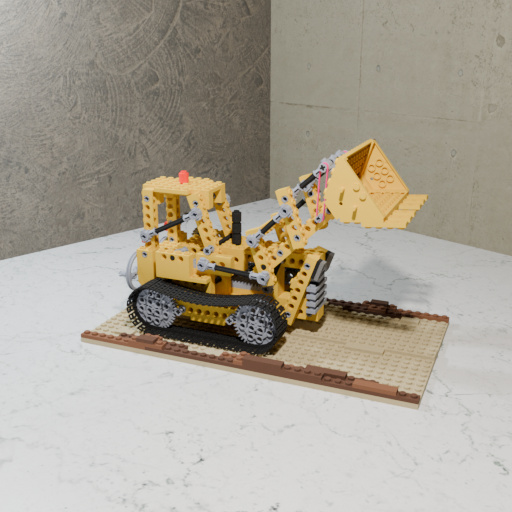}
            & \bitImg{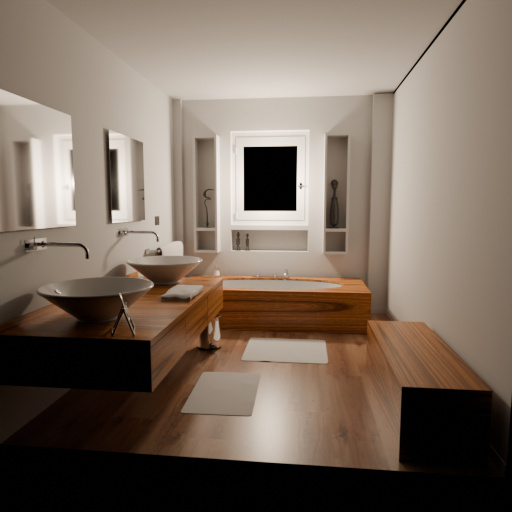}
            & \bitImg{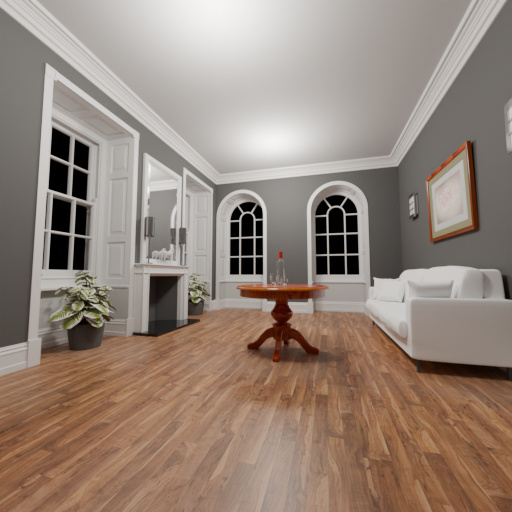}
            & \bitImg{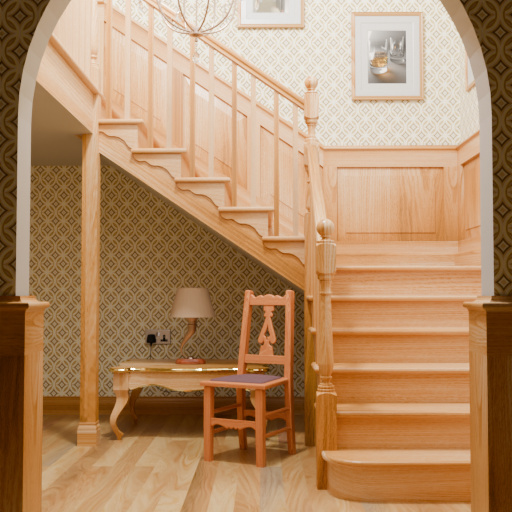}
            & \bitImg{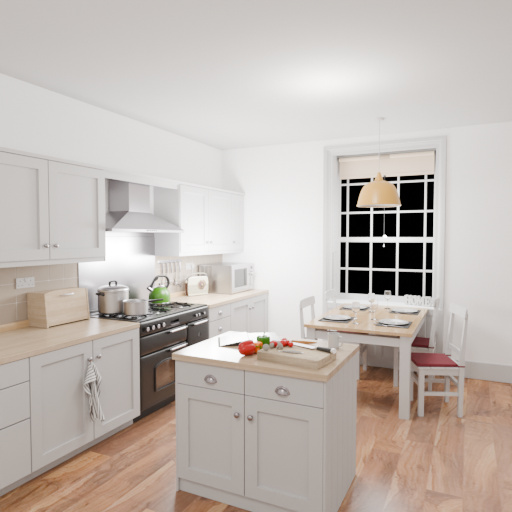}
            & \bitImg{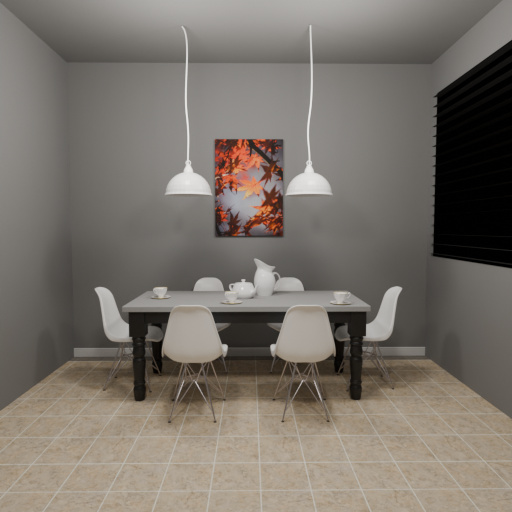}
            & \bitImg{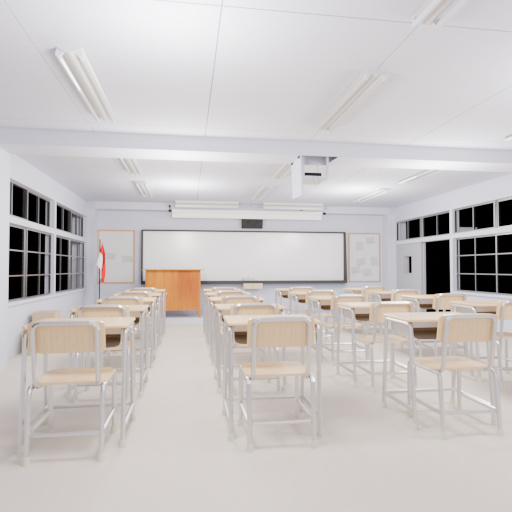} \\[0.025in]
            \bitRow{Ours (1-Step)}
            & \bitTag{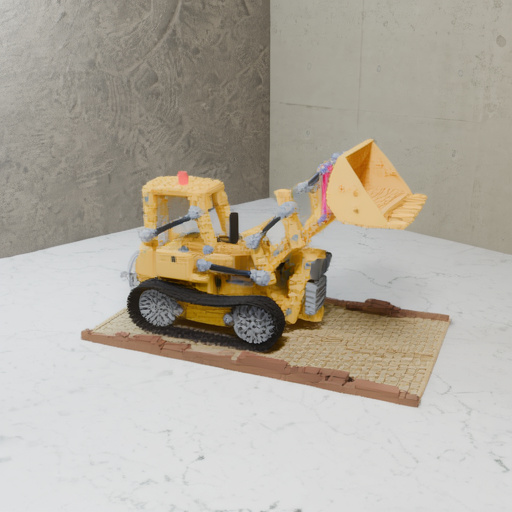}{22.94 dB}
            & \bitTag{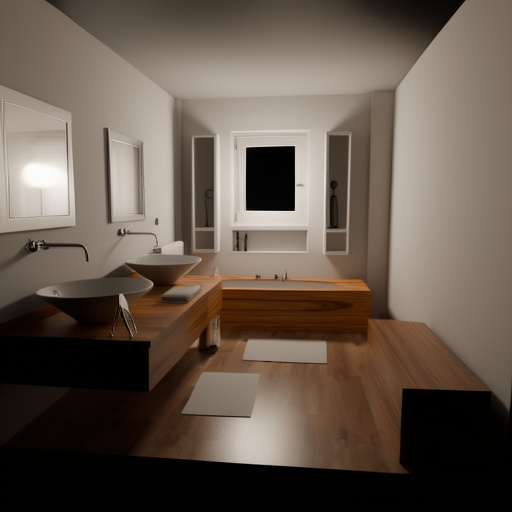}{17.63 dB}
            & \bitTag{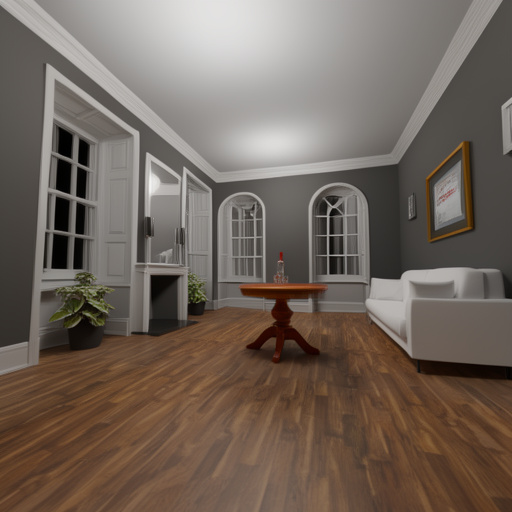}{15.88 dB}
            & \bitTag{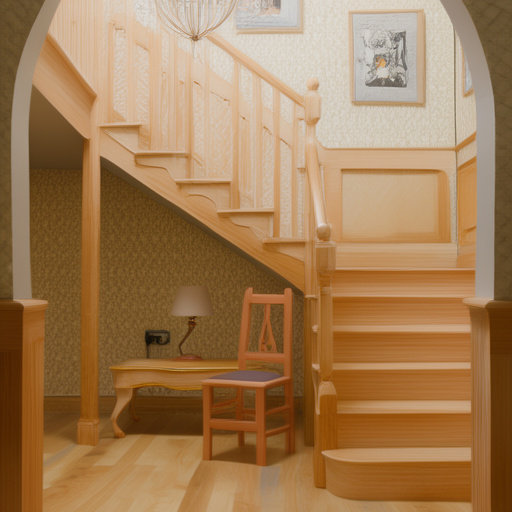}{19.07 dB}
            & \bitTag{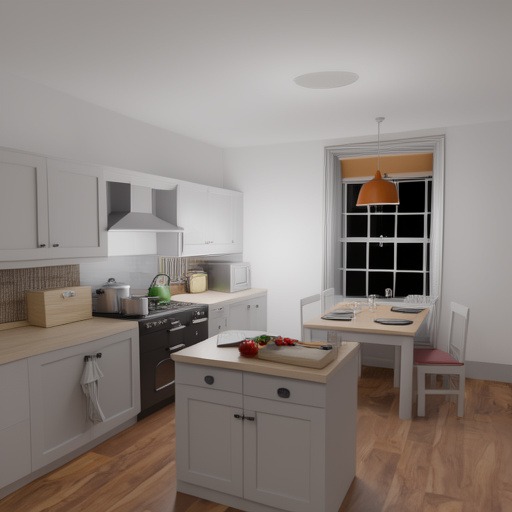}{12.94 dB}
            & \bitTag{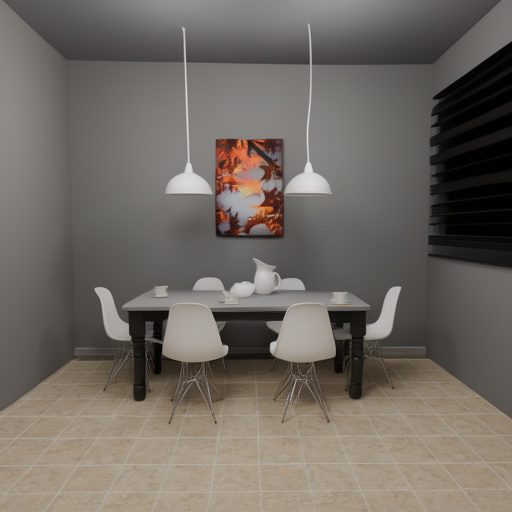}{23.90 dB}
            & \bitTag{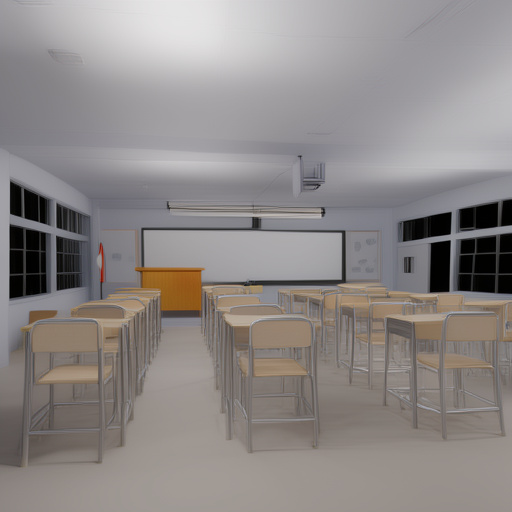}{12.08 dB} \\[0.025in]
            \bitRow{Ours (5-Step)}
            & \bitTag{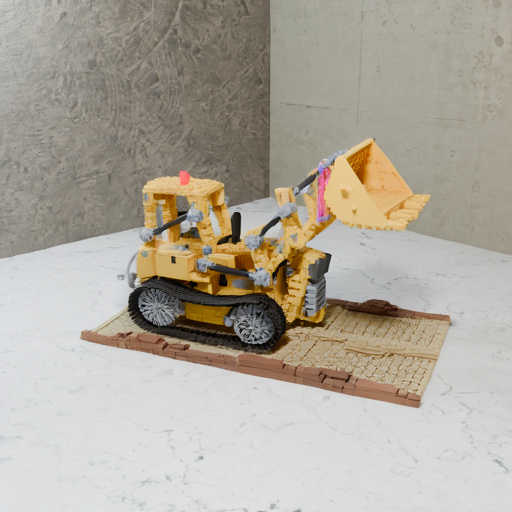}{22.71 dB}
            & \bitTag{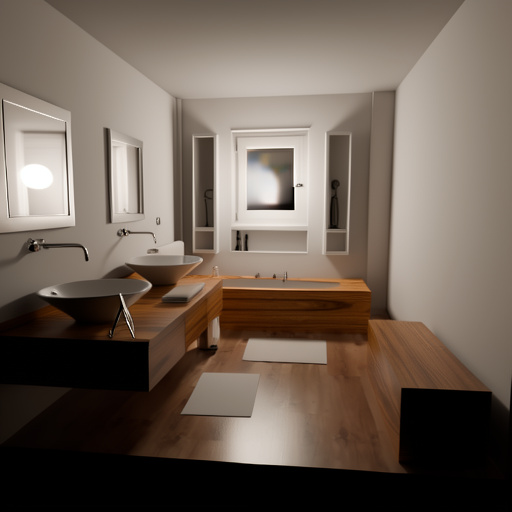}{17.94 dB}
            & \bitTag{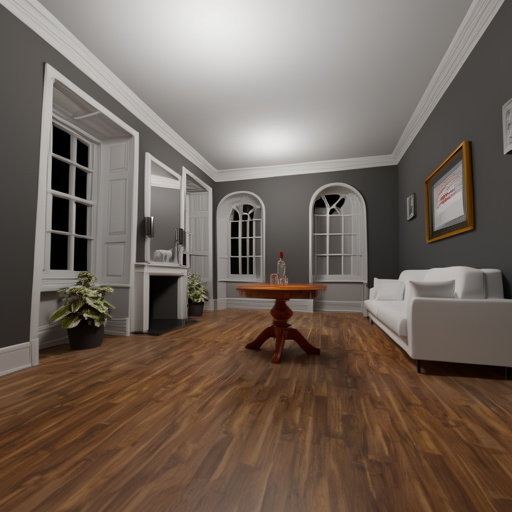}{15.55 dB}
            & \bitTag{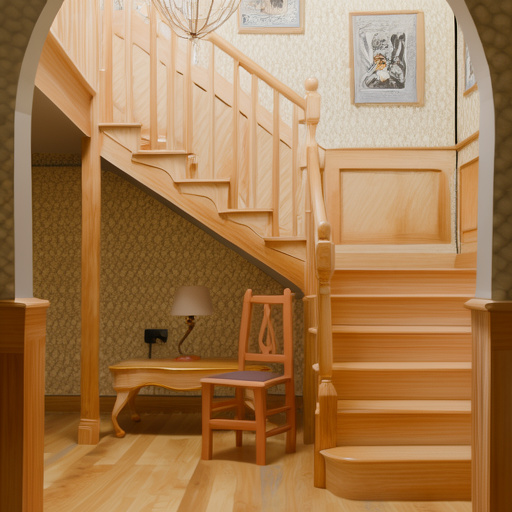}{18.62 dB}
            & \bitTag{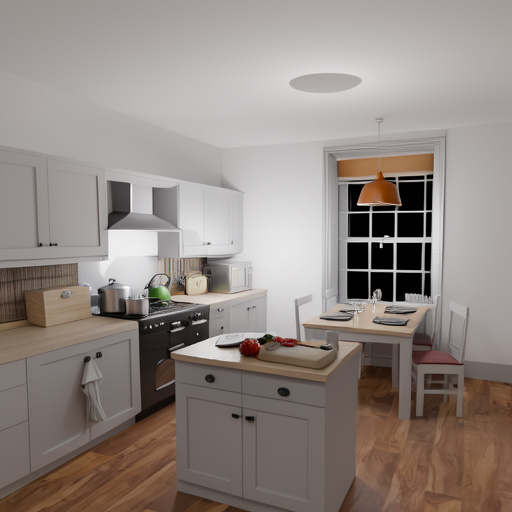}{13.24 dB}
            & \bitTag{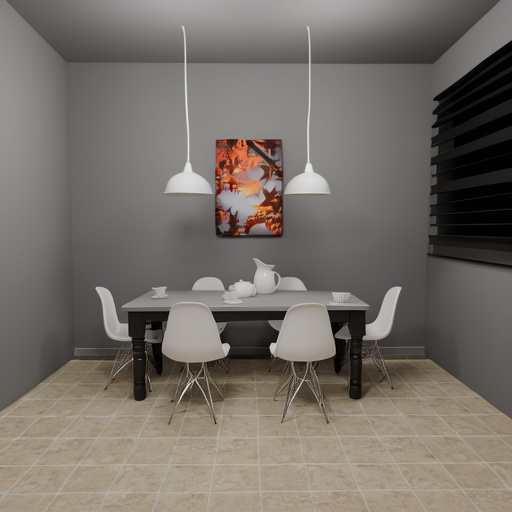}{25.58 dB}
            & \bitTag{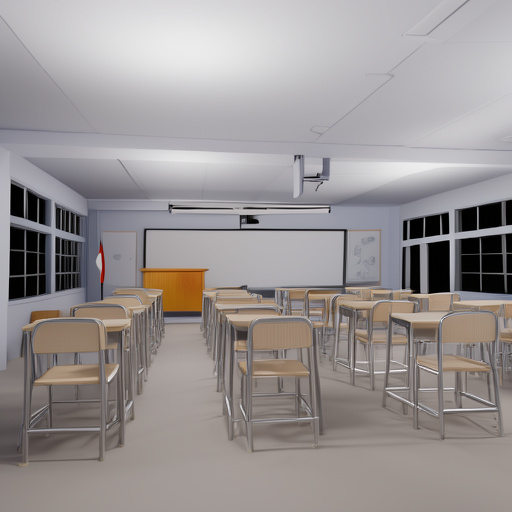}{13.17 dB} \\[0.025in]
            \bitRow{Cosmos-DR}
            & \bitTag{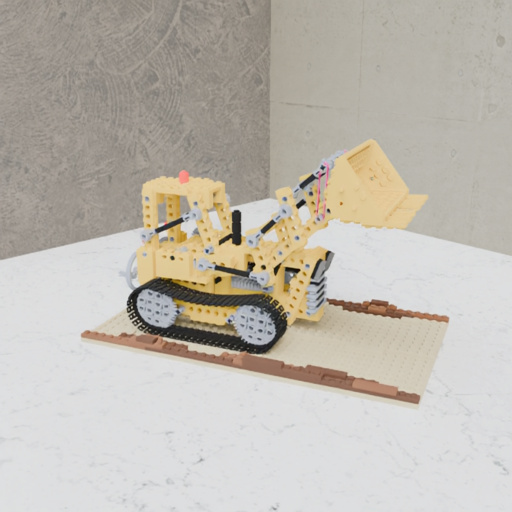}{18.32 dB}
            & \bitTag{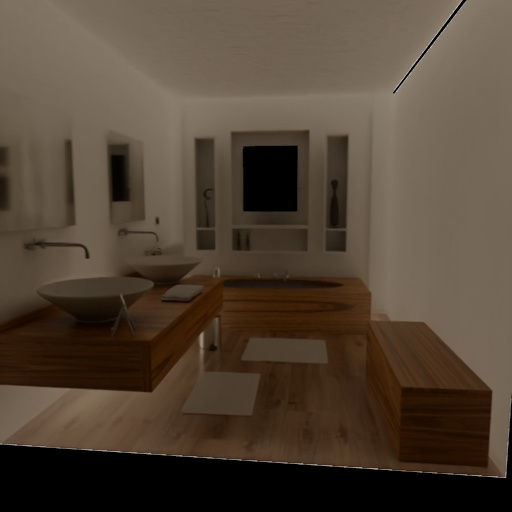}{11.83 dB}
            & \bitTag{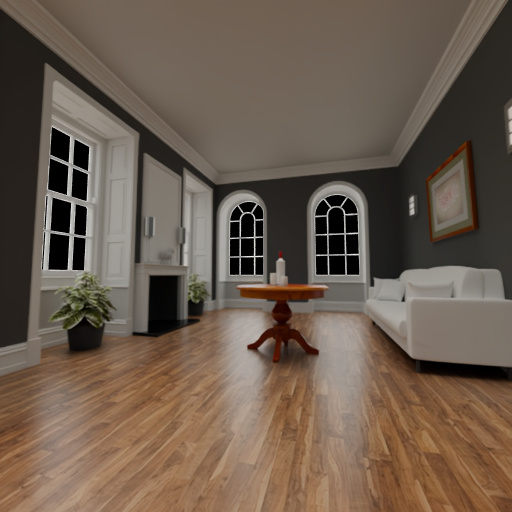}{12.58 dB}
            & \bitTag{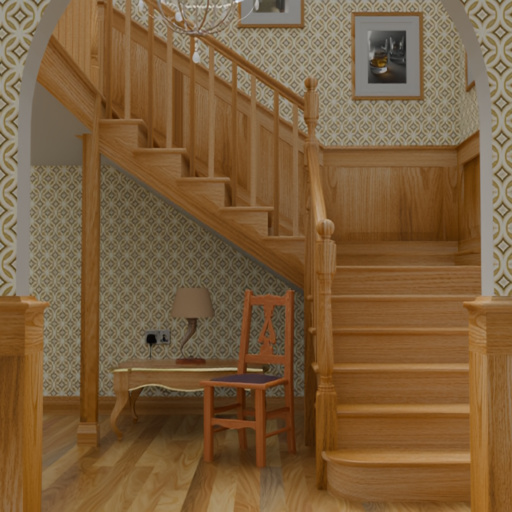}{11.26 dB}
            & \bitTag{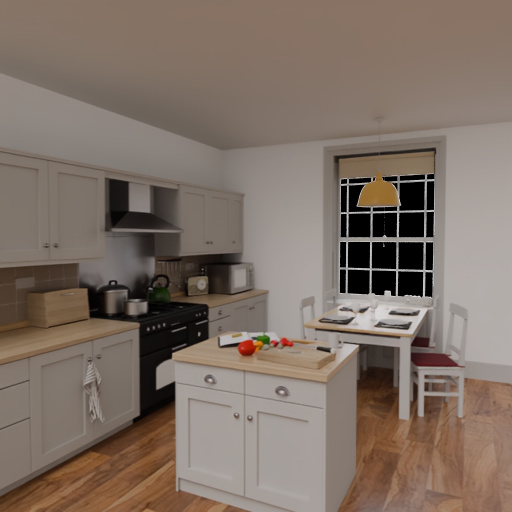}{10.04 dB}
            & \bitTag{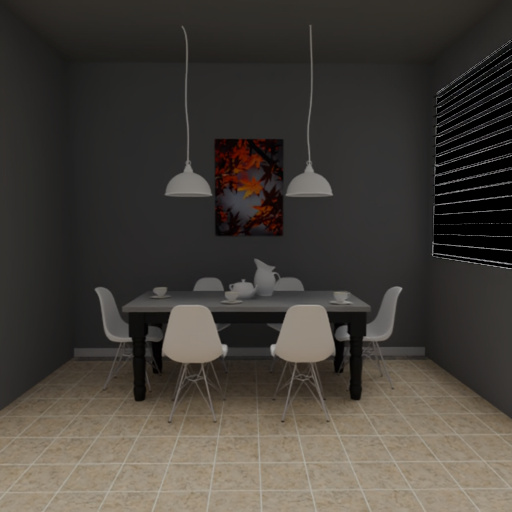}{12.35 dB}
            & \bitTag{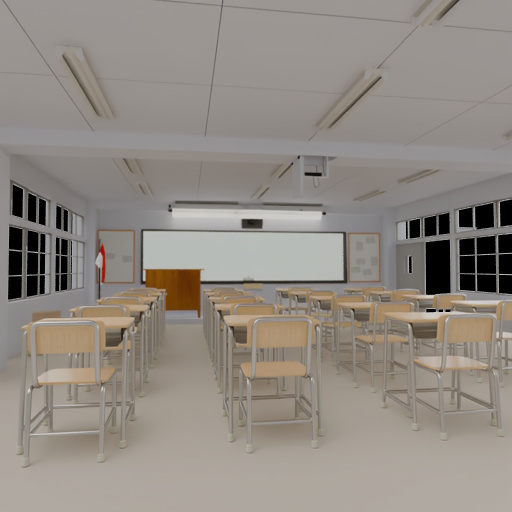}{12.20 dB} \\[0.025in]
            \rotatebox{90}{\makebox[\bitTileW][c]{\shortstack{\scriptsize\textbf{\rftwo}\\[-1pt]\tiny\textbf{($64\text{k}$)}}}}
            & \bitTag{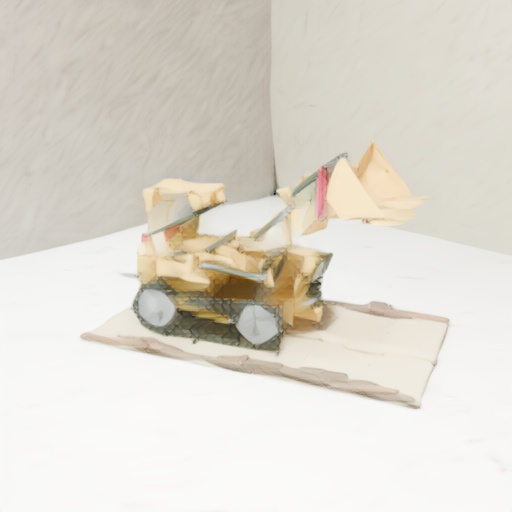}{12.15 dB}
            & \bitTag{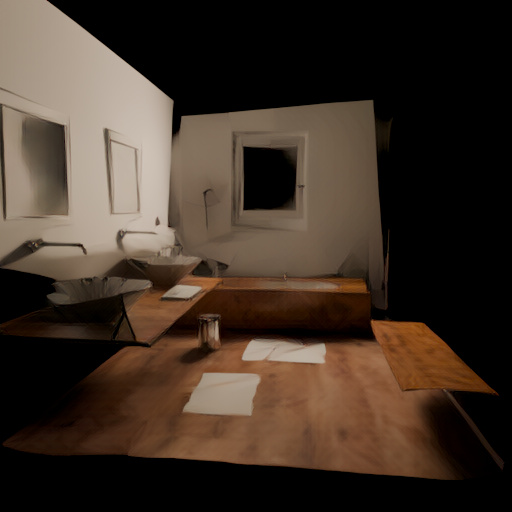}{8.75 dB}
            & \bitTag{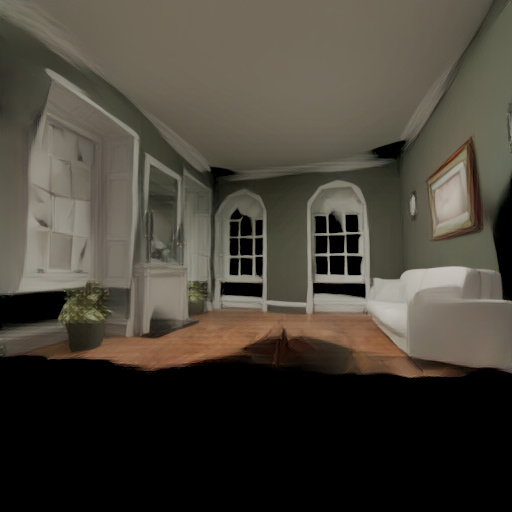}{9.07 dB}
            & \bitTag{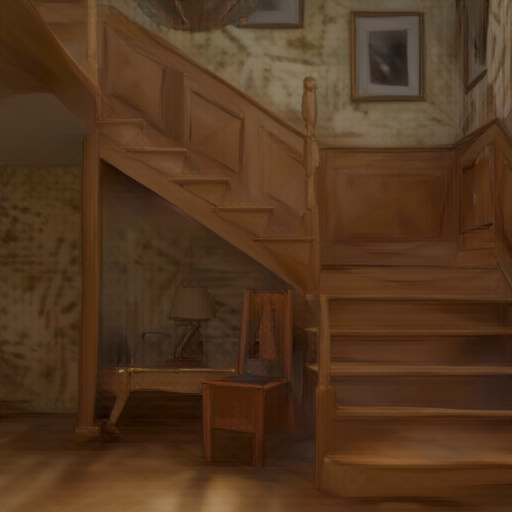}{8.40 dB}
            & \bitTag{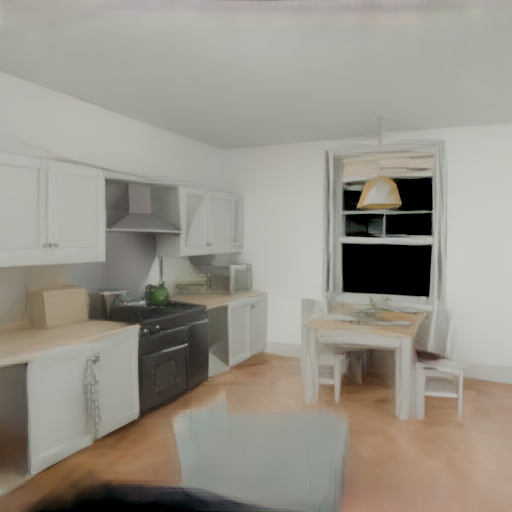}{13.57 dB}
            & \bitTag{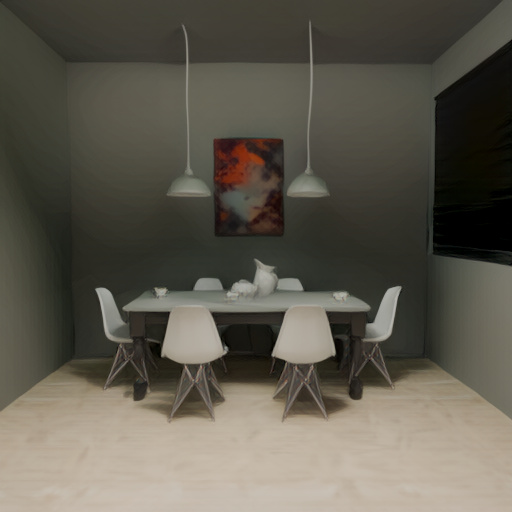}{15.02 dB}
            & \bitTag{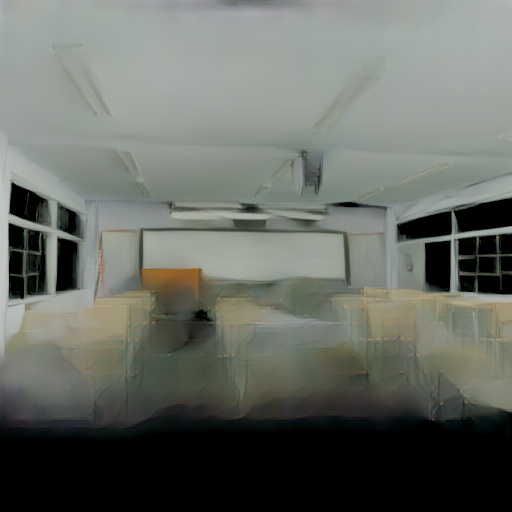}{7.24 dB}
        \end{tabular}%
    }
    \caption{\textbf{Qualitative comparison on publicly available Bitterli scenes~\cite{bitterli2016rendering}} (\cref{tab:supp_bitterli}); corner labels report PSNR. Across complex multi-million-triangle objects (\emph{Lego}) and enclosed interiors (\emph{Bathroom~2}, \emph{Living Room}, \emph{Staircase}, \emph{Kitchen}, \emph{Dining Room}, and \emph{Classroom}), \rftwo~\cite{zeng2026renderformer} severely under-illuminates rooms with ceilings and loses fine geometry under decimation, while Cosmos-DR~\cite{liang2025diffusion} renders flatter illumination with weak shadows; \paper preserves coherent global illumination and surface detail in both $1$-step and $5$-step modes.}
    \label{fig:supp_bitterli}
\end{figure*}

%% file: supp/13_user_study.tex
\section{Perceptual User Study}
\label{sec:supp_user_study}

\begin{table}[!htbp]
\centering
\small
\caption{\textbf{Perceptual user study.} Win rate (\%) of \paper ($1$-Step): the share of judgments that choose it over the other method as closer to the path-traced reference ($50\%$ = no preference; below $50\%$ means the other method is preferred), with wins/judgments in parentheses.}
\label{tab:supp_user_study}
\begin{tabular}{lc}
\toprule
\textbf{Ours (1-Step) vs.} & \textbf{Win rate (\%)} \\
\midrule
Cosmos-DR (Video)~\cite{liang2025diffusion} & $96.8$ (302/312) \\
\rftwo~\cite{zeng2026renderformer} & $97.8$ (306/313) \\
Ours (5-Step) & $38.8$ (121/312) \\
\bottomrule
\end{tabular}
\end{table}

To complement the pixel metrics in \cref{tab:main_comparison}, we run a two-alternative forced-choice study.
Each trial shows the path-traced reference and two renderings of the same content, one from \paper and one from another method, and asks which option resembles the reference overall.
The other method is either \paper at $5$-Step, \rftwo~\cite{zeng2026renderformer}, or Cosmos-DR~\cite{liang2025diffusion}, each configured as in \cref{sec:supp_baselines}.
The $15$ scenes come from the Synthetic Test Set, 3D-Front rooms, the Caustic Benchmark, and Bitterli scenes, shown as still images or videos at $512\times512$ with the same tone mapping.
We hide method names and randomize left/right placement and trial order.
$20$ participants made $937$ judgments in total.

Participants choose \paper ($1$-Step) over Cosmos-DR and \rftwo in $96.8\%$ and $97.8\%$ of judgments as shown in (\cref{tab:supp_user_study}), consistent with the metrics in \cref{tab:main_comparison}.
Between our two modes, the $5$-step mode is preferred in $61.2\%$ of judgments, consistent with its sharper fine detail (\cref{fig:decoder_ablation}) despite its lower PSNR, which reflects the perception--distortion trade-off~\cite{blau2018perception}.

%% file: supp/5_high_poly_cad.tex
\section{Extended High-Poly CAD Evaluation}
\label{sec:supp_high_poly_cad}

We extend the \textbf{High-Poly CAD} evaluation in \cref{tab:main_comparison} to include Cosmos-DR~\cite{liang2025diffusion}, rasterizing screen-space G-buffers from the full-resolution meshes under the same single-draw $15$-step protocol used for the other benchmarks (\cref{tab:supp_high_poly_cad,fig:supp_high_poly_cad}).
Because its conditioning G-buffers preserve native geometry regardless of triangle count, Cosmos-DR retains fine CAD structures that collapse under quadric decimation in \rftwo~\cite{zeng2026renderformer}, yet its purely screen-space formulation struggles with global light transport, exhibiting view-to-view exposure shifts, colour casts, and missing cast shadows.
\paper surpasses Cosmos-DR by $+8.33\text{ dB}$ in PSNR and $2.4\times$ lower LPIPS, preserving both fine CAD geometry and physically consistent global illumination without mesh decimation.

\begin{table}[!htbp]
\centering
\small
\renewcommand{\arraystretch}{1.12}
\caption{\textbf{Quantitative Comparison on High-Poly CAD~\cite{zhou2016thingi10k}} extending \cref{tab:main_comparison} to include Cosmos-DR~\cite{liang2025diffusion}.}
\label{tab:supp_high_poly_cad}
\resizebox{\linewidth}{!}{%
\begin{tabular}{llccc}
\toprule
\textbf{Benchmark} & \textbf{Method} & \textbf{PSNR} $\uparrow$ & \textbf{SSIM} $\uparrow$ & \textbf{LPIPS} $\downarrow$ \\
\midrule
\multirow{4}{*}{\shortstack[l]{High-Poly\\CAD~\cite{zhou2016thingi10k}}}
& Cosmos-DR~\cite{liang2025diffusion} & $15.35$ & $0.825$ & $0.323$ \\
& \rftwo ($200\text{k}$)~\cite{zeng2026renderformer} & $9.51$ & $0.702$ & $0.439$ \\
& \rftwo ($64\text{k}$)~\cite{zeng2026renderformer} & $12.04$ & $0.779$ & $0.371$ \\
& Ours (1-Step) & $\mathbf{23.68}$ & $\mathbf{0.918}$ & $\mathbf{0.132}$ \\
\bottomrule
\end{tabular}%
}
\end{table}

%% file: supp/6_bitterli.tex
\section{Public Bitterli Scene Benchmark}
\label{sec:supp_bitterli}

\begin{table}[!htbp]
\centering
\small
\caption{\textbf{Quantitative Comparison on Public Bitterli Scenes~\cite{bitterli2016rendering}}. The benchmark uses $28$ scenes with $14$ object scenes and $14$ enclosed interiors, culminating to a total of $84$ views.}
\label{tab:supp_bitterli}
\resizebox{\linewidth}{!}{%
\begin{tabular}{llccc}
\toprule
\textbf{Benchmark} & \textbf{Method} & \textbf{PSNR} $\uparrow$ & \textbf{SSIM} $\uparrow$ & \textbf{LPIPS} $\downarrow$ \\
\midrule
\multirow{5}{*}{\shortstack[l]{Bitterli\\Scenes~\cite{bitterli2016rendering}}}
& Cosmos-DR~\cite{liang2025diffusion} & $14.03$ & $0.744$ & $0.335$ \\
& \rftwo ($64\text{k}$)~\cite{zeng2026renderformer} & $11.19$ & $0.605$ & $0.492$ \\
& Ours (5-Step) & $\mathbf{19.57}$ & $0.733$ & $0.242$ \\
& Ours (1-Step) & $19.52$ & $\mathbf{0.748}$ & $\mathbf{0.240}$ \\
\bottomrule
\end{tabular}%
}
\end{table}

To evaluate out-of-distribution generalization on a transparent, community-standard external benchmark beyond our synthetic and curated evaluation suites, we benchmark \paper against Cosmos-DR~\cite{liang2025diffusion} and \rftwo~\cite{zeng2026renderformer} on $28$ publicly available scenes from the Bitterli rendering resources~\cite{bitterli2016rendering}, spanning $14$ object assets and $14$ enclosed architectural interiors with $3$ views per scene in \cref{tab:supp_bitterli,fig:supp_bitterli}.
All methods receive identical converted scene geometry, materials, and matched point-light illumination, while meshes exceeding $64\text{k}$ triangles are decimated for \rftwo.
Both modes of \paper outperform Cosmos-DR and \rftwo by a wide margin (\cref{tab:supp_bitterli}), preserving coherent global illumination in enclosed rooms where the baselines under-expose or drift in color (\cref{fig:supp_bitterli}).

%% file: fig/supp_envmap.tex
\begin{figure}[!htbp]
    \centering
    \providecommand{\emW}{0.232\linewidth}
    \providecommand{\emImg}[1]{\includegraphics[width=\emW]{fig/supp_envmap/#1.jpg}}
    \providecommand{\emRow}[1]{\rotatebox{90}{\makebox[\emW][c]{\scriptsize #1}}}
    \setlength{\tabcolsep}{0.5pt}
    \renewcommand{\arraystretch}{0.4}
    \begin{tabular}{ccccc}
        & {\scriptsize Reference} & {\scriptsize Ours (1-Step)} & {\scriptsize \rftwo} & {\scriptsize Cosmos-DR (Video)} \\[2pt]
        \emRow{$0^\circ$}   & \emImg{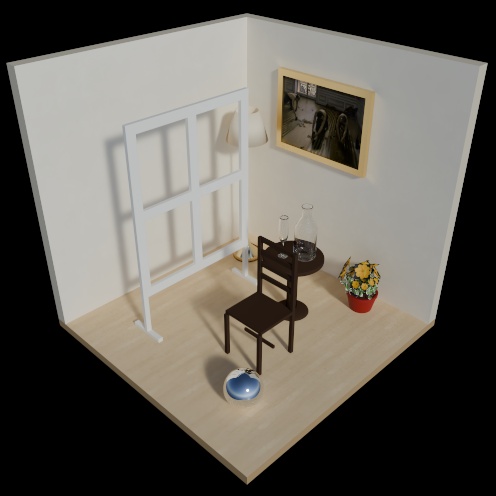} & \emImg{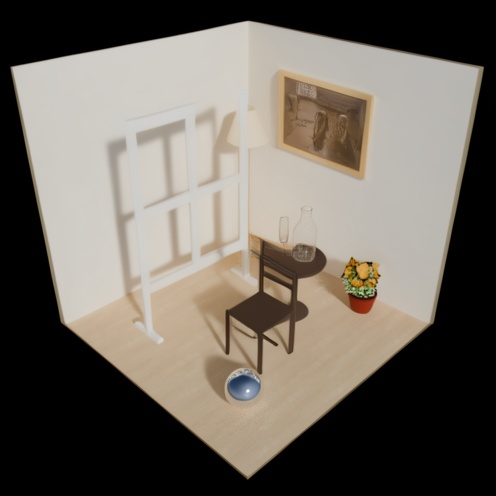} & \emImg{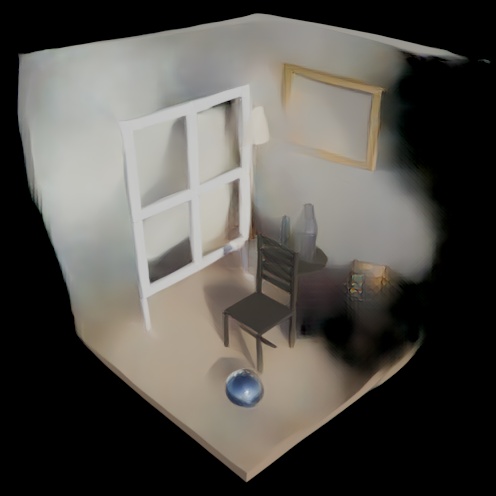} & \emImg{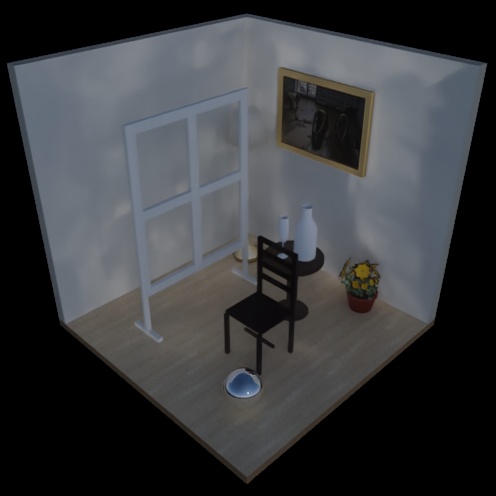} \\
        \emRow{$90^\circ$}  & \emImg{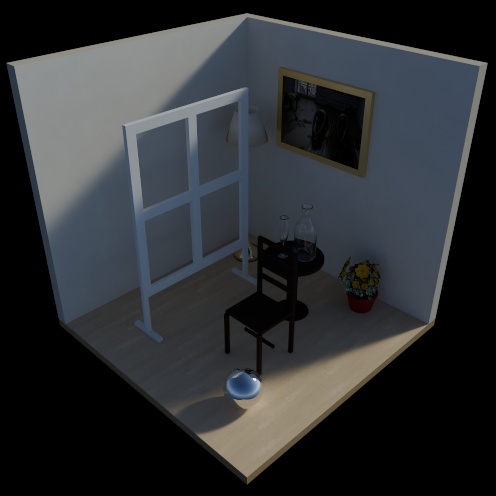} & \emImg{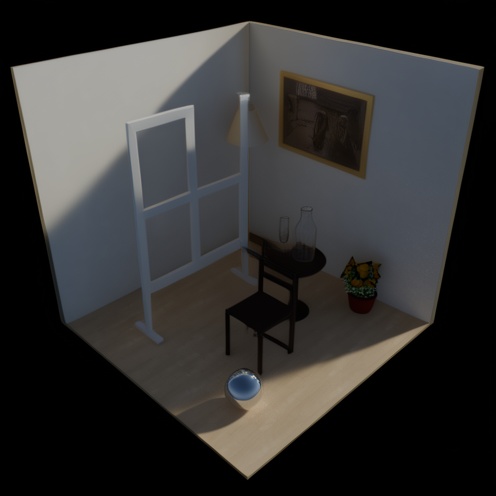} & \emImg{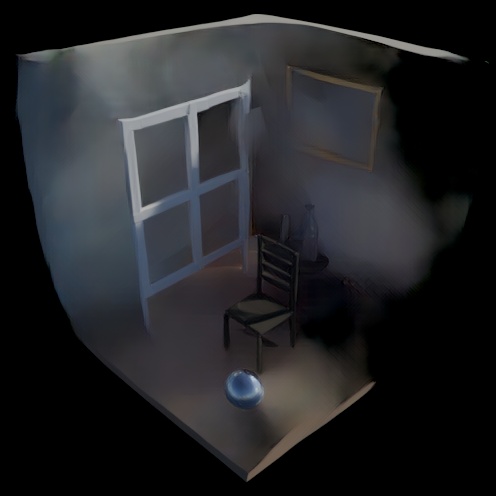} & \emImg{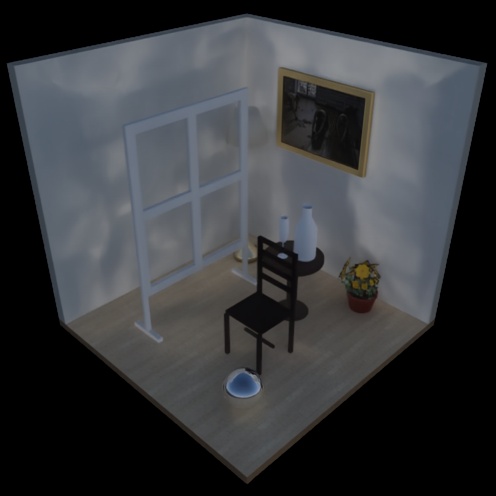} \\
        \emRow{$180^\circ$} & \emImg{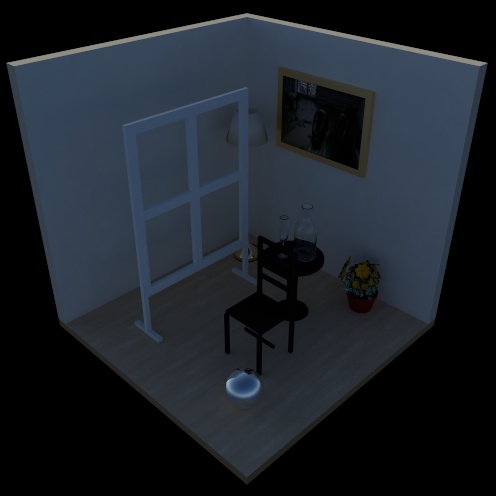} & \emImg{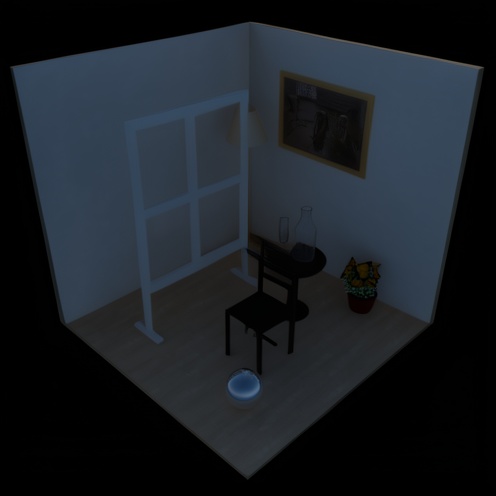} & \emImg{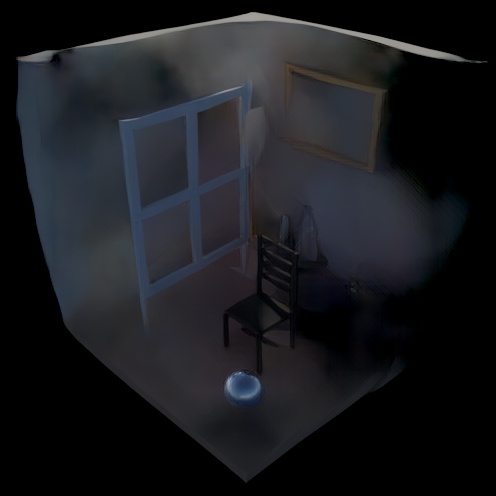} & \emImg{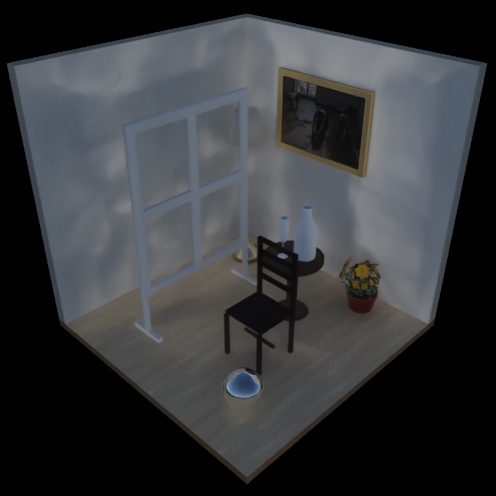} \\
        \emRow{$270^\circ$} & \emImg{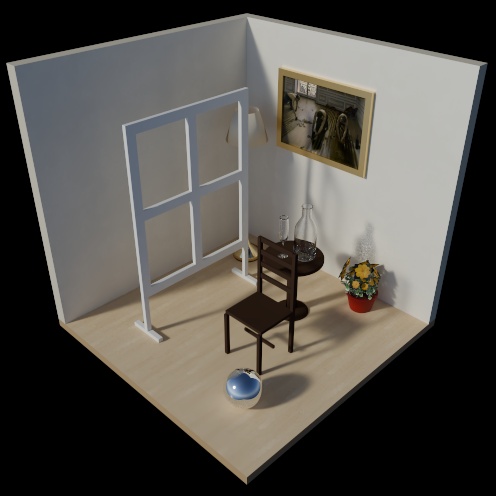} & \emImg{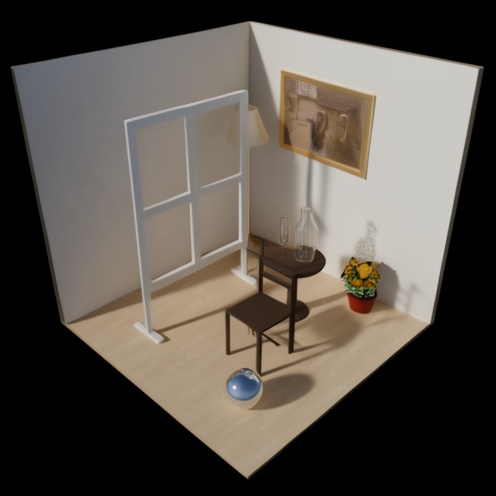} & \emImg{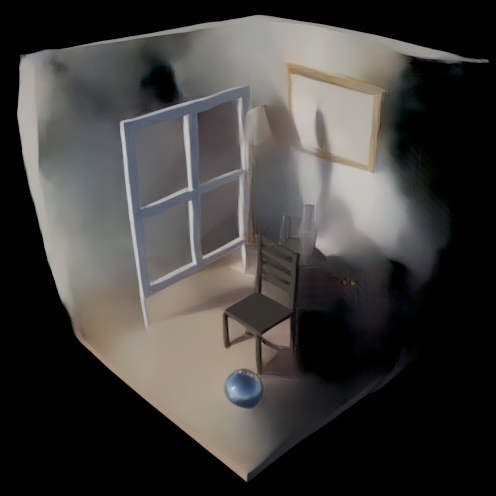} & \emImg{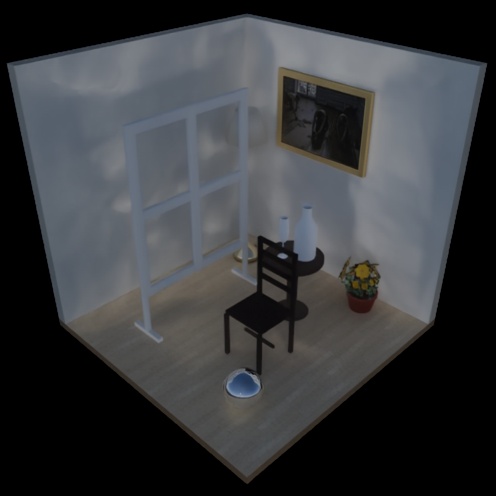} \\
    \end{tabular}
    \vspace{-4pt}
    \caption{\textbf{Rotating environment-map rendering} under a clear sky HDRI map, rotated about the vertical axis (rows) with a fixed camera. \paper follows the moving sun and its shadows, \rftwo~\cite{zeng2026renderformer} leaves dark artifacts in the room, and the shading of Cosmos-DR~\cite{liang2025diffusion} brightens and dims with the rotation but casts no sun shadows.}
    \label{fig:supp_envmap}
\end{figure}

%% file: fig/supp_consistency.tex
\begin{figure*}[!t]
    \centering
    \providecommand{\mvcW}{0.496in}
    \providecommand{\mvcRow}[1]{\rotatebox{90}{\makebox[\mvcW][c]{\fontsize{6.2}{7.2}\selectfont\textbf{#1}}}}
    \providecommand{\mvcImg}[1]{{\setlength{\fboxsep}{0pt}\setlength{\fboxrule}{0.25pt}\fcolorbox{black!22}{white}{\includegraphics[width=\mvcW]{fig/supp_consistency/#1.jpg}}}}
    \providecommand{\mvcSub}[1]{{\fontsize{6.5}{7.5}\selectfont #1}}
    \setlength{\tabcolsep}{0pt}
    \renewcommand{\arraystretch}{0}
    \resizebox{\textwidth}{!}{%
        \begin{tabular}{@{}p{0.14in}@{\hspace{0.025in}}c@{\hspace{0.055in}}c@{\hspace{0.011in}}c@{\hspace{0.011in}}c@{\hspace{0.011in}}c@{\hspace{0.055in}}c@{\hspace{0.011in}}c@{\hspace{0.011in}}c@{\hspace{0.011in}}c@{\hspace{0.055in}}c@{\hspace{0.011in}}c@{\hspace{0.011in}}c@{\hspace{0.011in}}c@{}}
            & {\fontsize{6.8}{8}\selectfont\textbf{Reference}}
            & \multicolumn{4}{c}{\footnotesize\textbf{Ours (1-Step)}}
            & \multicolumn{4}{c}{\footnotesize\textbf{\rftwo}}
            & \multicolumn{4}{c}{\footnotesize\textbf{Cosmos-DR}} \\[1.5pt]
            \cmidrule{2-2}\cmidrule{3-6}\cmidrule{7-10}\cmidrule{11-14}
            \noalign{\vspace{1.5pt}}
            & \mvcSub{GT}
            & \mvcSub{Render} & \mvcSub{CVVDP} & \mvcSub{3D} & \mvcSub{Flow}
            & \mvcSub{Render} & \mvcSub{CVVDP} & \mvcSub{3D} & \mvcSub{Flow}
            & \mvcSub{Render} & \mvcSub{CVVDP} & \mvcSub{3D} & \mvcSub{Flow} \\[2.5pt]
            \mvcRow{Dining Room}
            & \mvcImg{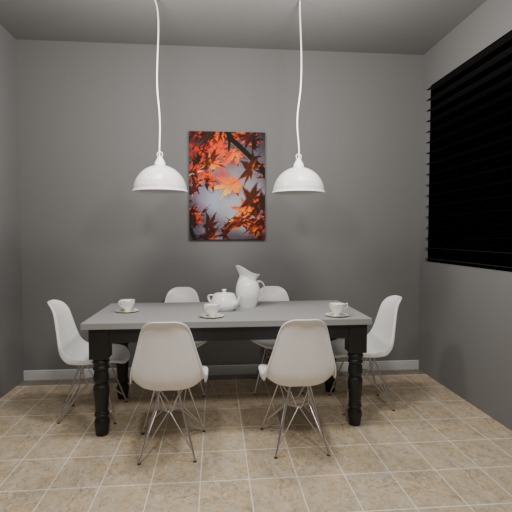}
            & \mvcImg{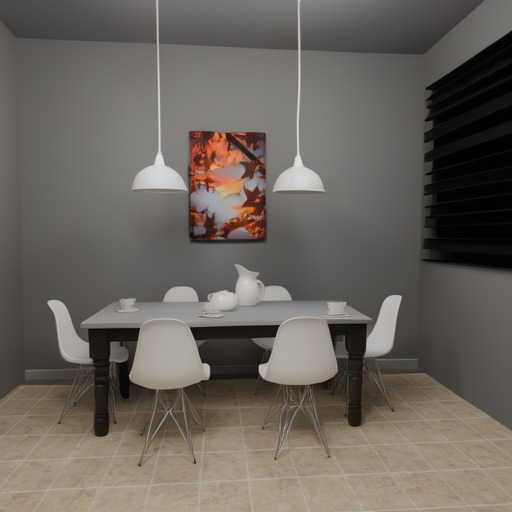} & \mvcImg{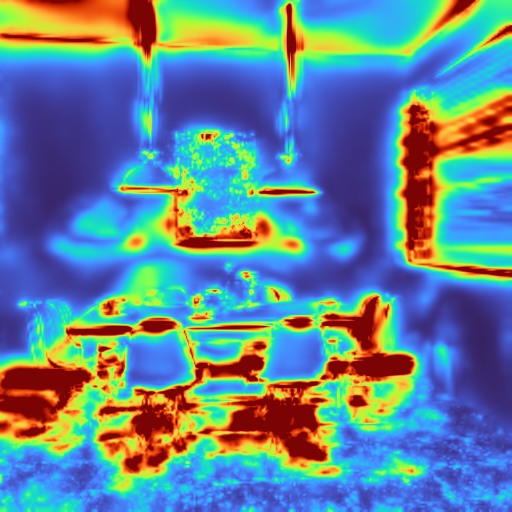} & \mvcImg{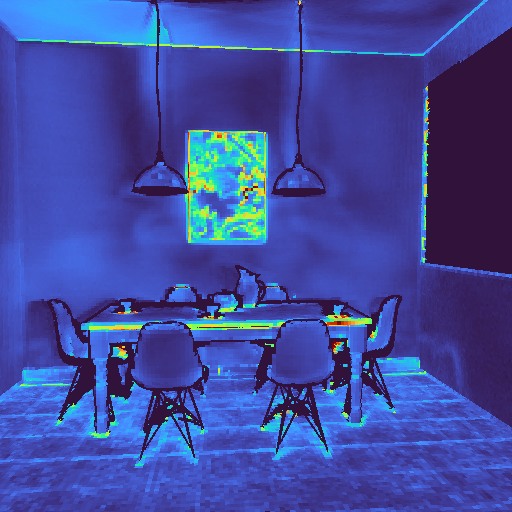} & \mvcImg{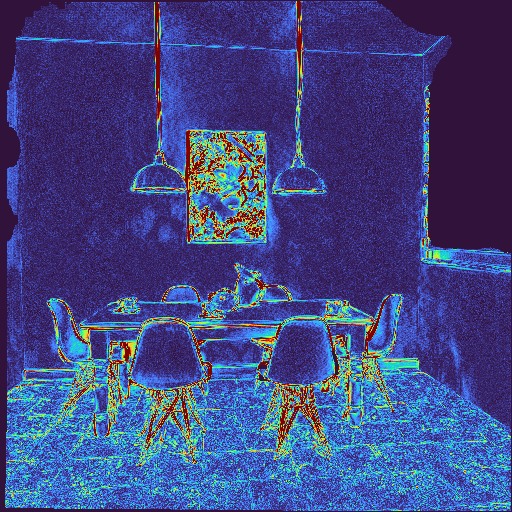}
            & \mvcImg{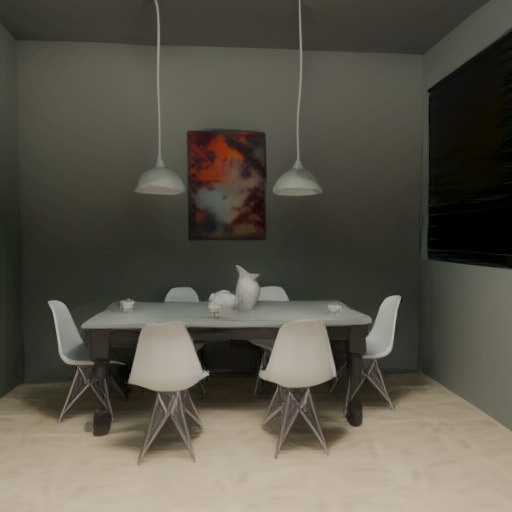}   & \mvcImg{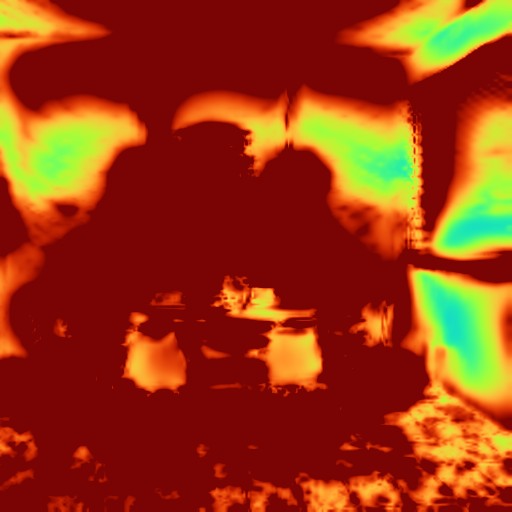}   & \mvcImg{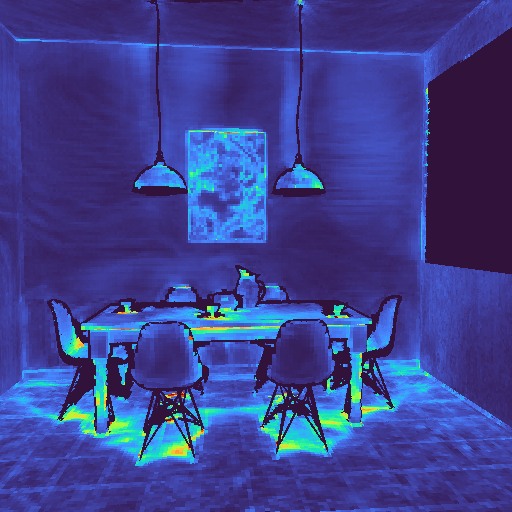}   & \mvcImg{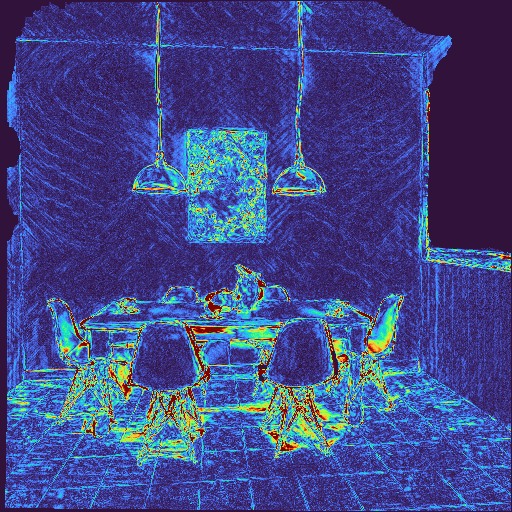}
            & \mvcImg{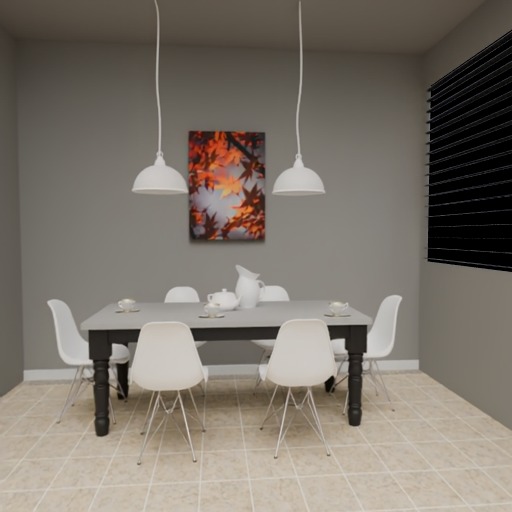} & \mvcImg{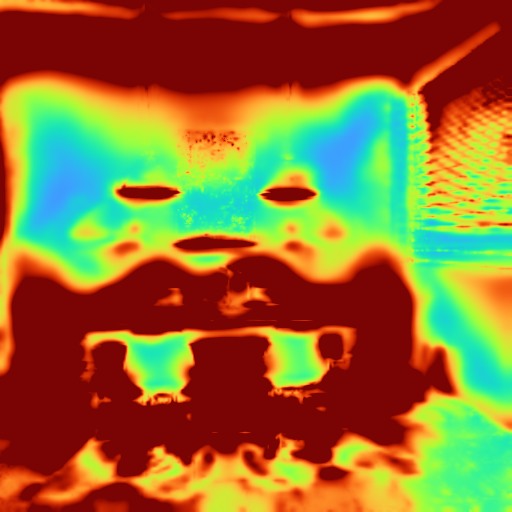} & \mvcImg{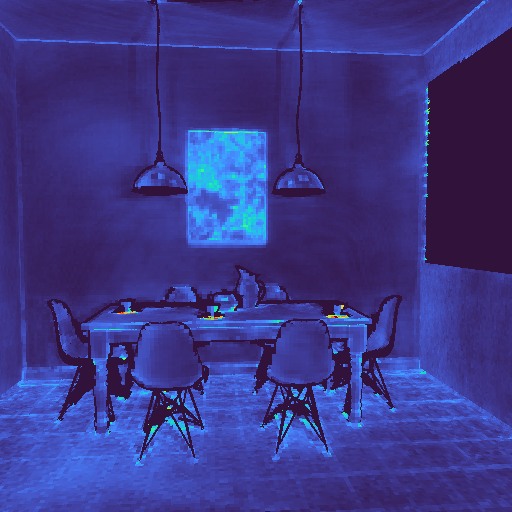} & \mvcImg{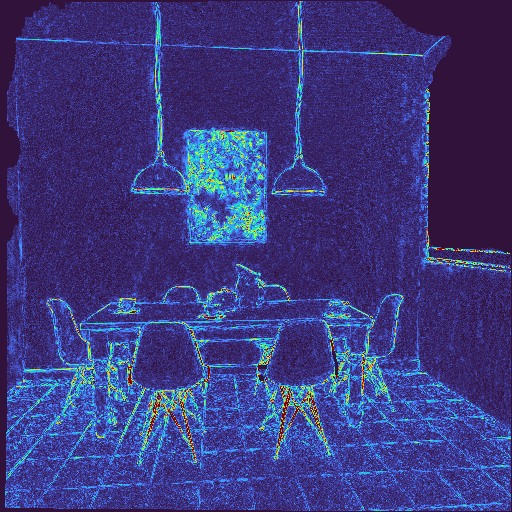} \\[0.024in]
            \mvcRow{Kitchen}
            & \mvcImg{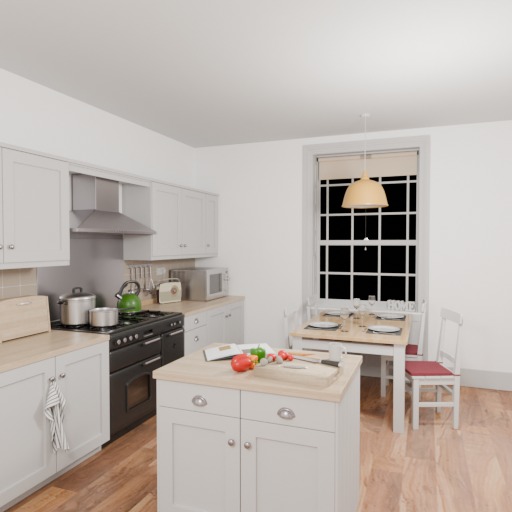}
            & \mvcImg{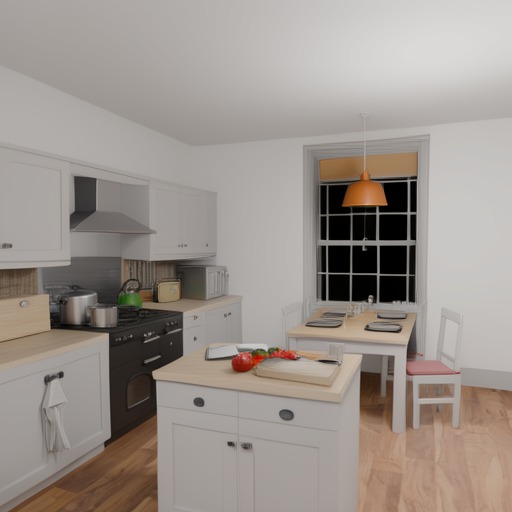} & \mvcImg{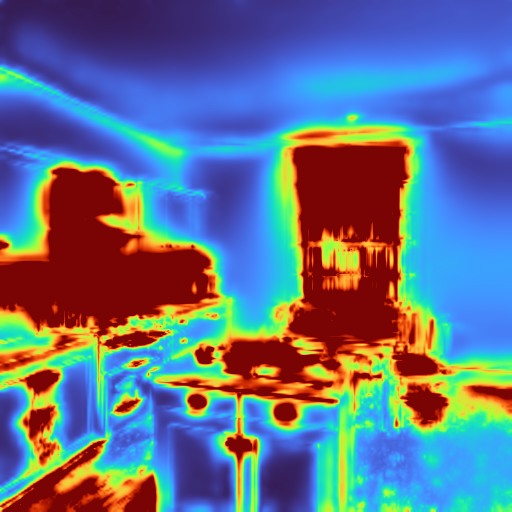} & \mvcImg{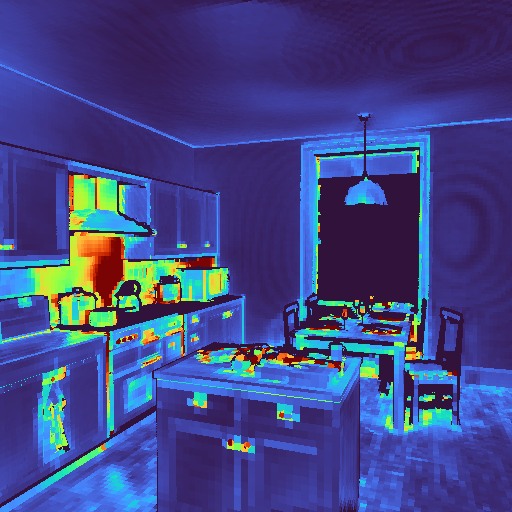} & \mvcImg{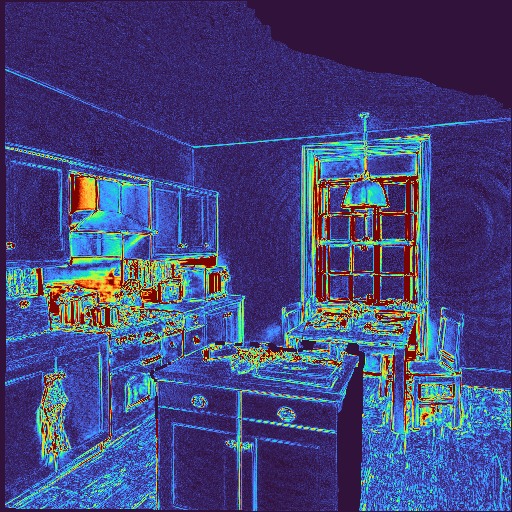}
            & \mvcImg{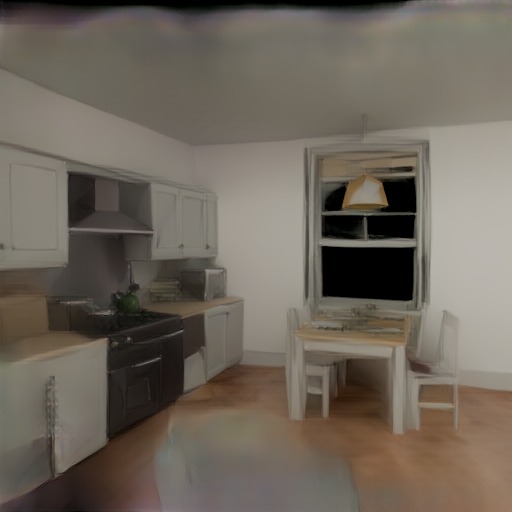}   & \mvcImg{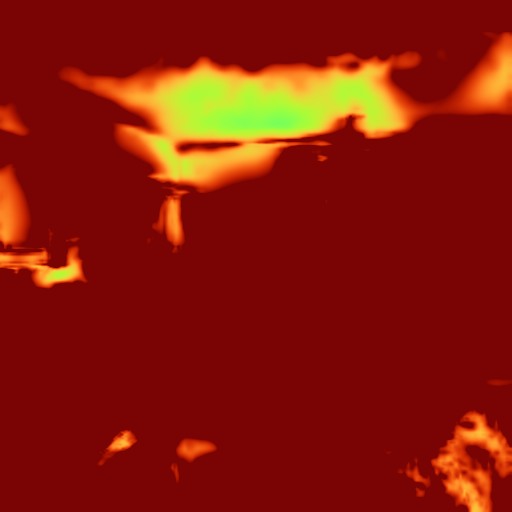}   & \mvcImg{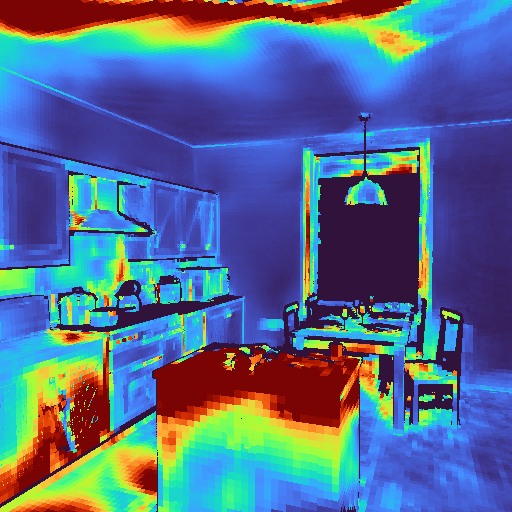}   & \mvcImg{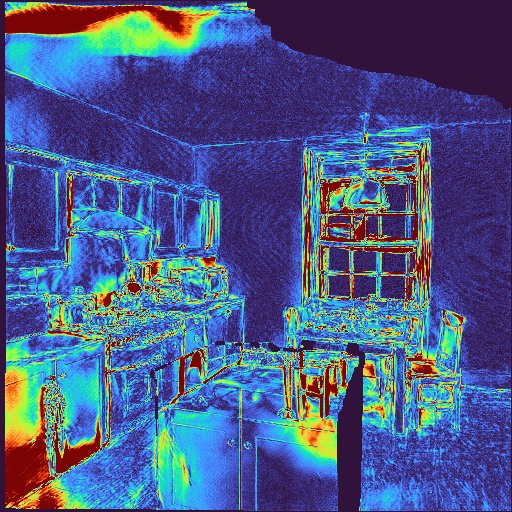}
            & \mvcImg{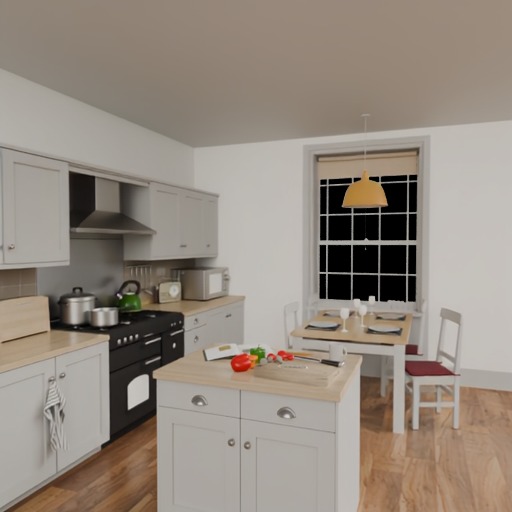} & \mvcImg{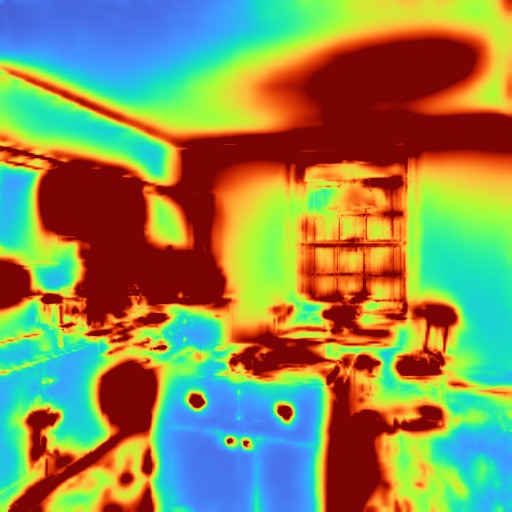} & \mvcImg{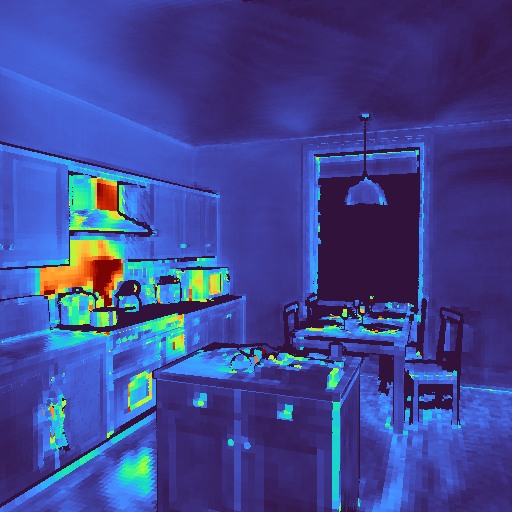} & \mvcImg{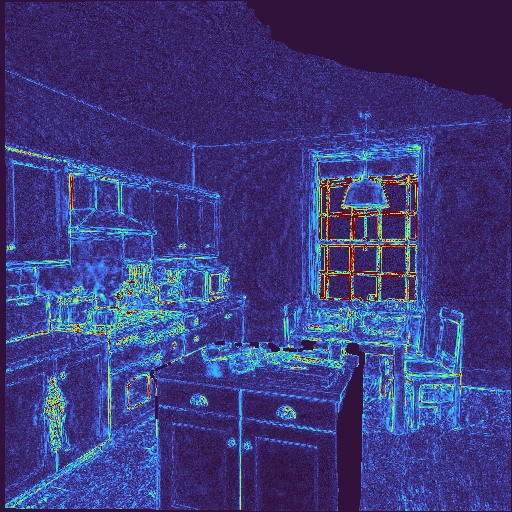} \\[0.024in]
            \mvcRow{Staircase}
            & \mvcImg{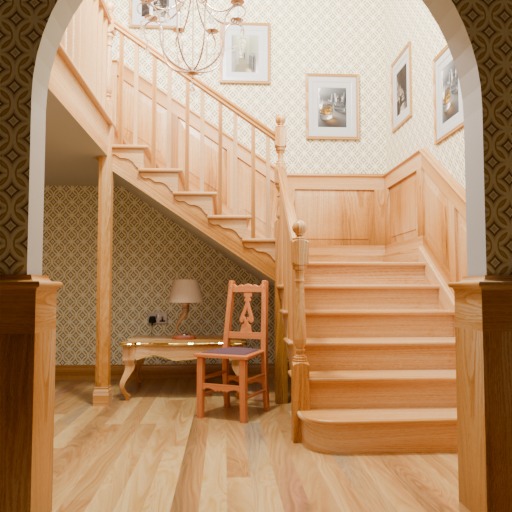}
            & \mvcImg{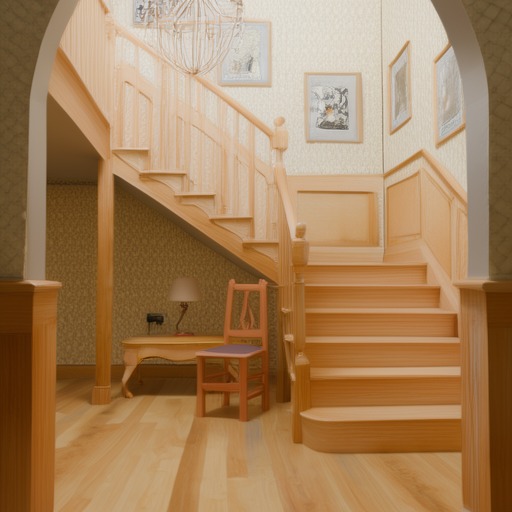} & \mvcImg{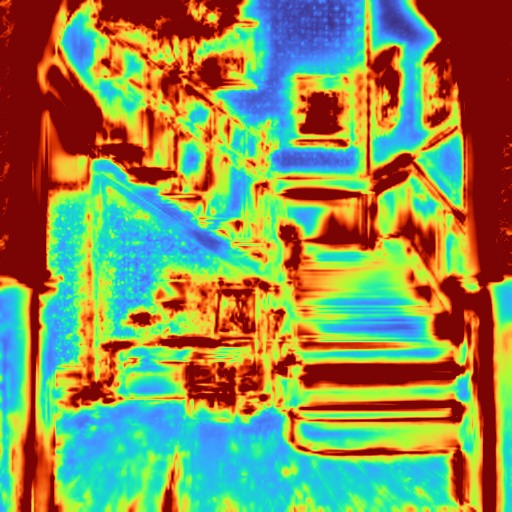} & \mvcImg{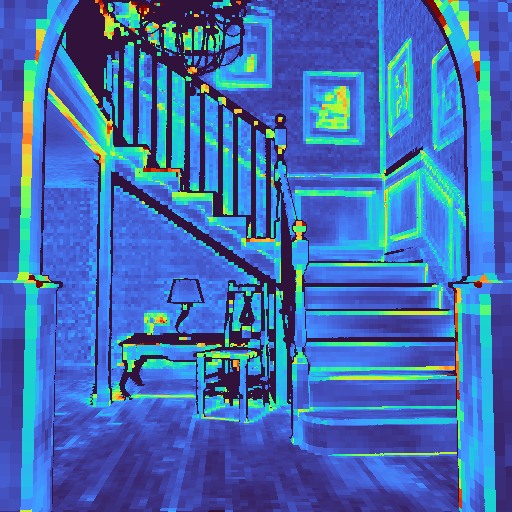} & \mvcImg{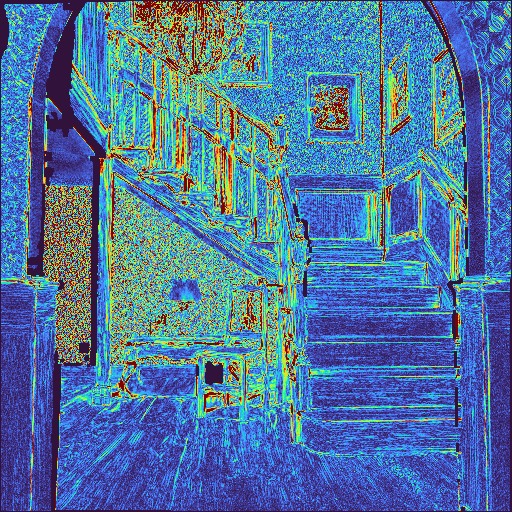}
            & \mvcImg{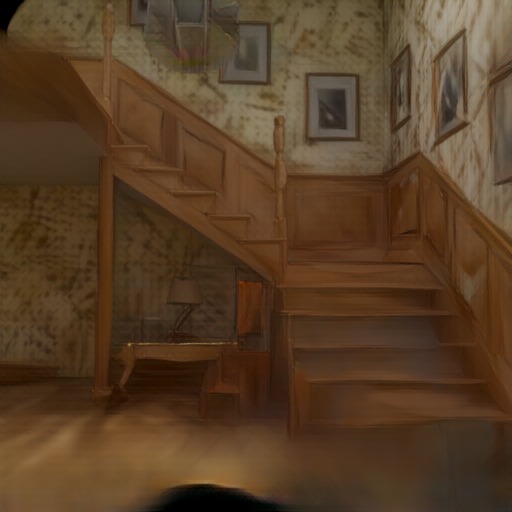}   & \mvcImg{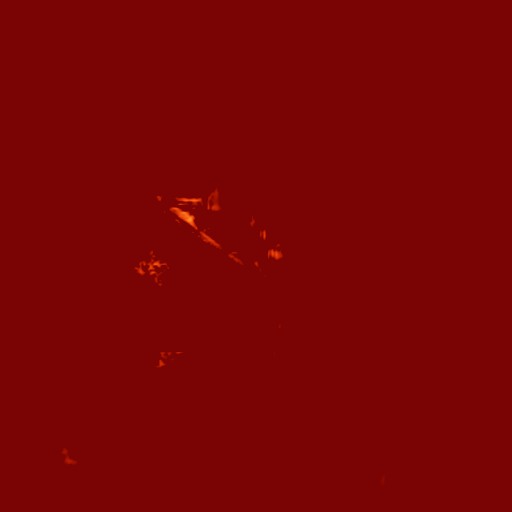}   & \mvcImg{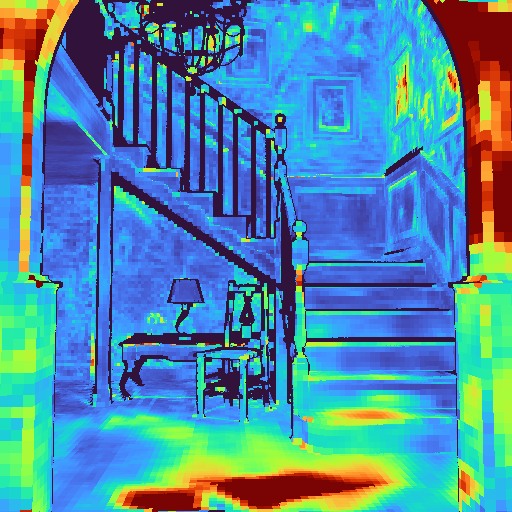}   & \mvcImg{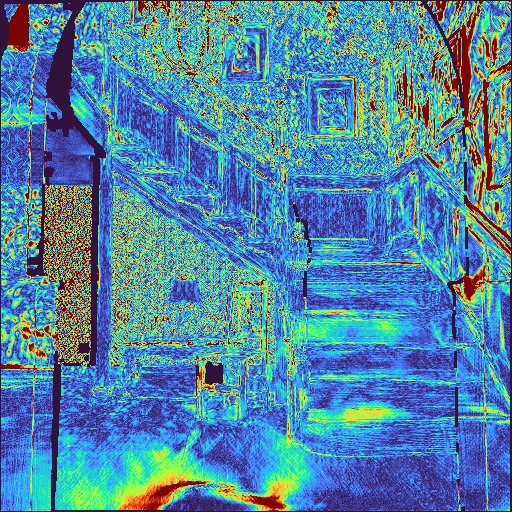}
            & \mvcImg{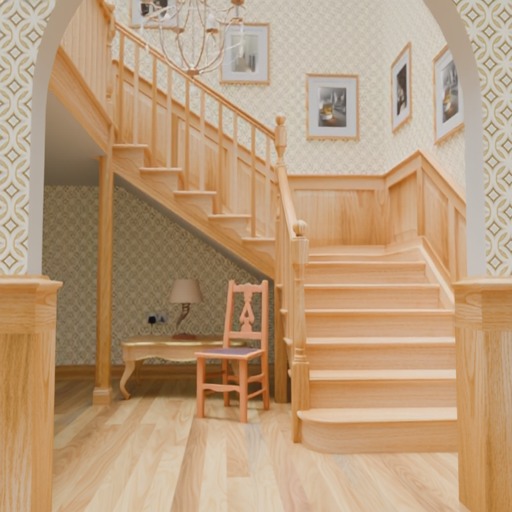} & \mvcImg{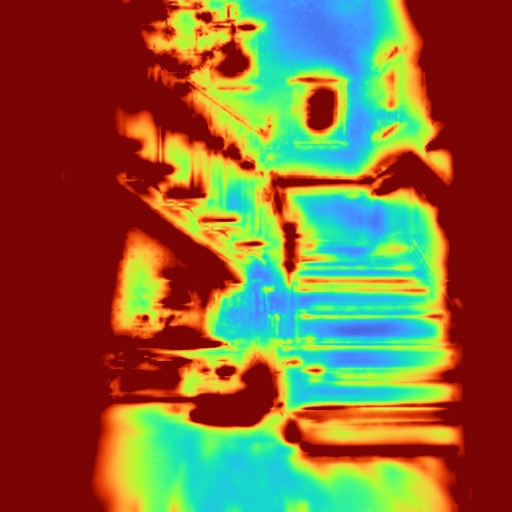} & \mvcImg{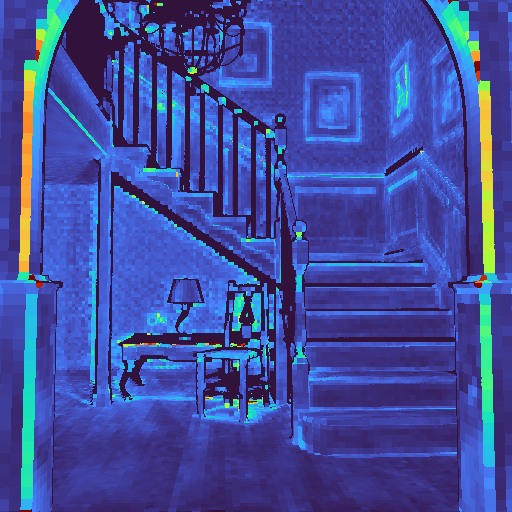} & \mvcImg{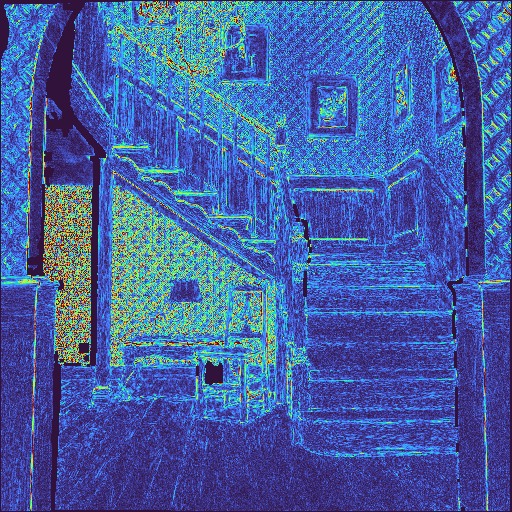}
        \end{tabular}%
    }
    \vspace{-6pt}
    \caption{\textbf{Multi-view consistency and perceptual error analysis on Bitterli interior scenes~\cite{bitterli2016rendering}}. For each method, we show the rendered frame alongside spatio-temporal \textbf{CVVDP} perceptual degradation~\cite{mantiuk2024colorvideovdp}, world-space \textbf{3D} surface consistency error, and 2D optical-\textbf{Flow} warp error~\cite{teed2020raft}.}
    \label{fig:supp_consistency}
    \vspace{-13pt}
\end{figure*}

%% file: supp/11_envmap_relighting.tex
\section{Rotating Environment-Map Relighting}
\label{sec:supp_envmap}

\begin{table*}[!t]
\centering
\small
\caption{\textbf{Rotating environment-map relighting} ($10$ scenes $\times$ $4$ HDRIs, each rotated in $36$ steps of $10^\circ$; $40$ sequences). PSNR is reported per HDRI and overall; SSIM, LPIPS, and Corr.\ are overall. Corr.\ is the per-pixel Pearson correlation between the method's and the reference's $36$-frame luminance series, averaged over pixels whose reference luminance changes with the rotation.}
\label{tab:supp_envmap}
\begin{tabular}{lccccc ccc}
\toprule
& \multicolumn{5}{c}{\textbf{PSNR} $\uparrow$} & & & \\
\cmidrule(lr){2-6}
\textbf{Method} & \textbf{Sun} & \textbf{Overcast} & \textbf{Urban} & \textbf{Dawn} & \textbf{All} & \textbf{SSIM} $\uparrow$ & \textbf{LPIPS} $\downarrow$ & \textbf{Corr.} $\uparrow$ \\
\midrule
Cosmos-DR (Video)~\cite{liang2025diffusion} & $14.37$ & $16.56$ & $12.17$ & $14.62$ & $14.43$ & $0.810$ & $0.409$ & $0.045$ \\
\rftwo~\cite{zeng2026renderformer} & $19.40$ & $20.36$ & $18.92$ & $17.76$ & $19.11$ & $0.807$ & $0.246$ & $0.833$ \\
Ours (1-Step) & $\mathbf{22.95}$ & $\mathbf{23.42}$ & $\mathbf{21.69}$ & $\mathbf{20.49}$ & $\mathbf{22.14}$ & $\mathbf{0.883}$ & $\mathbf{0.122}$ & $\mathbf{0.924}$ \\
\bottomrule
\end{tabular}
\end{table*}

To evaluate distant illumination, we keep the camera fixed, rotate an HDRI about the vertical axis in $36$ steps of $10^\circ$, and compare every frame with a path-traced reference in \cref{tab:supp_envmap}.
We use $10$ rooms with glass, mirrors, or metal ($5$ from the Caustic Benchmark and $5$ additional environment-lit rooms, none used in training), each seen from a fixed wide view, under $4$ HDRI.

\noindent\rftwo~\cite{zeng2026renderformer} receives inputs built with the same conventions and $64\text{k}$-triangle budget as in \cref{tab:main_comparison}.
Cosmos-DR receives per-frame G-buffers and the rotated environment map in camera space, and renders each sequence as one video clip with a fixed seed.

\paper is the most accurate method under every HDRI and improves on \rftwo by $3.0\text{ dB}$ PSNR overall while halving its LPIPS.
Its shading also follows the rotating light most closely (Corr.\ $0.92$ vs.\ $0.83$ for \rftwo), whereas Cosmos-DR's shading is uncorrelated with the rotation (Corr.\ $0.05$; \cref{fig:supp_envmap}).

%% file: supp/9_multiview_consistency.tex
\section{Multi-View Rendering Consistency}
\label{sec:supp_consistency}

\begin{table}[!htbp]
\centering
\small
\setlength{\tabcolsep}{1pt}
\renewcommand{\arraystretch}{0.95}
\caption{\textbf{Multi-View Consistency Comparison with Baselines} across $36$ moving-camera trajectories ($2{,}760$ views total; reference $= 10\text{ JOD}$ for CVVDP and $0$ for 3D/Flow error; Cosmos-DR runs in video mode).}
\label{tab:supp_consistency}
\vspace{-3pt}
\begin{tabular*}{\linewidth}{@{\extracolsep{\fill}}llccc@{}}
\toprule
\textbf{Benchmark} & \textbf{Method} & \textbf{CVVDP} $\uparrow$ & \textbf{3D Err.} $\downarrow$ & \textbf{Flow Err.} $\downarrow$ \\
& & \footnotesize (JOD) & \footnotesize ($\times 10^{-2}$) & \footnotesize ($\times 10^{-2}$) \\
\midrule
\multirow{3}{*}{\shortstack[l]{Synthetic\\Test Set}}
& Cosmos-DR & $2.45$ & $3.64$ & $1.19$ \\
& \rftwo & $2.08$ & $4.27$ & $1.82$ \\
& Ours (1-Step) & $\mathbf{5.99}$ & $\mathbf{1.69}$ & $\mathbf{1.10}$ \\
\midrule
\multirow{3}{*}{\shortstack[l]{3D-Front\\Rooms}}
& Cosmos-DR & $4.69$ & $1.63$ & $0.52$ \\
& \rftwo & $6.72$ & $\mathbf{0.42}$ & $0.45$ \\
& Ours (1-Step) & $\mathbf{8.12}$ & $0.55$ & $\mathbf{0.42}$ \\
\midrule
\multirow{3}{*}{\shortstack[l]{Caustic\\Bench.}}
& Cosmos-DR & $2.46$ & $2.35$ & $0.67$ \\
& \rftwo & $2.15$ & $0.76$ & $0.72$ \\
& Ours (1-Step) & $\mathbf{7.22}$ & $\mathbf{0.50}$ & $\mathbf{0.50}$ \\
\midrule
\multirow{3}{*}{\shortstack[l]{Bitterli\\Interiors}}
& Cosmos-DR & $1.81$ & $1.90$ & $\mathbf{1.18}$ \\
& \rftwo & $0.68$ & $1.51$ & $1.64$ \\
& Ours (1-Step) & $\mathbf{5.23}$ & $\mathbf{1.34}$ & $1.59$ \\
\bottomrule
\end{tabular*}
\vspace{-4pt}
\end{table}

We measure how consistently each method renders a scene along a camera trajectory.

\vspace{-4pt}
\paragraph{Benchmark.}
With geometry and lighting fixed, we render $36$ camera trajectories ($2{,}760$ views): an orbit, a walkthrough, and a dolly zoom for each of $4$ synthetic, $3$ 3D-Front~\cite{fu20213d}, and $3$ caustic scenes, and a walkthrough for each of $6$ Bitterli interiors~\cite{bitterli2016rendering}.
Baselines are configured as in \cref{sec:supp_baselines}, with Cosmos-DR~\cite{liang2025diffusion} in its video mode.
We report ColorVideoVDP (CVVDP)~\cite{mantiuk2024colorvideovdp}, a perceptual video metric that penalizes both flicker and deviation from the path-traced reference, together with two consistency diagnostics measured relative to the reference: the color error across views on shared world-space surface points (3D error) and the warp error between adjacent frames (flow error)~\cite{teed2020raft}.

\vspace{-4pt}
\paragraph{Results.}
\paper achieves the highest CVVDP on all four benchmarks, by $1.4$ to $4.8\text{ JOD}$ over the next best baseline (\cref{tab:supp_consistency,fig:supp_consistency}).
Notably, this consistency does not come from video training: \paper has no temporal layers or temporal losses, encodes the scene once into a view-independent sparse voxel latent (\cref{sec:method_slat}), and decodes every view independently from the same fixed noise.
In contrast, Cosmos-DR keeps adjacent frames smooth with its video attention but has a higher 3D error than ours on every benchmark, while the low residuals of \rftwo~\cite{zeng2026renderformer} on its dark, under-lit rooms come with a large perceptual gap that CVVDP exposes.

%% file: fig/supp_runtime_scaling.tex
\begin{figure*}[!t]
    \centering
    \includegraphics[width=0.85\textwidth]{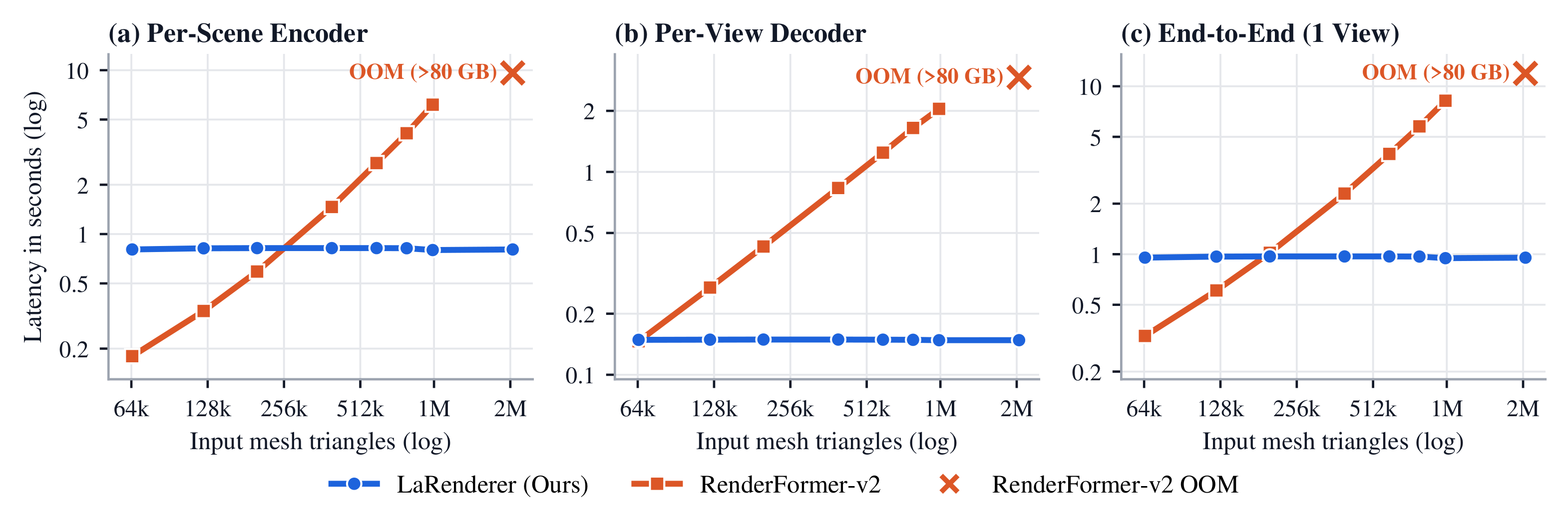}
    \vspace{-6pt}
    \caption{\textbf{End-to-end runtime across mesh complexity} (one H100, $512\times512$, batch $1$, warm median of $10$ runs, both methods in BF16). \textbf{(a)} Per-scene encoding: \rftwo grows super-linearly and runs out of memory at $2\text{M}$ triangles, while \paper stays constant. \textbf{(b)} Per-view decoding: \rftwo grows linearly, while \paper stays constant. \textbf{(c)} Single view: \paper overtakes \rftwo near $200\text{k}$ triangles.}
    \label{fig:supp_runtime_scaling}
    \vspace{-9pt}
\end{figure*}

%% file: supp/3_runtime_scaling.tex
\section{Runtime Breakdown and Mesh Scaling}
\label{sec:supp_runtime}

In \cref{fig:mesh_scaling}, \rftwo~\cite{zeng2026renderformer} runs in its released FP32/TF32 configuration and runs out of memory from $939\text{k}$ triangles.
For a matched comparison, here both methods run in BF16, in which \rftwo fits up to $1\text{M}$ triangles and runs out of memory only at $2\text{M}$; we time both end to end from in-memory meshes on High-Poly CAD assemblies with $64\text{k}$ to $2\text{M}$ triangles (\cref{fig:supp_runtime_scaling,tab:supp_runtime_breakdown}).
Time splits into once-per-scene encoding and per-view decoding: \rftwo tokenizes the triangles and runs its sliding-window transformer once, then its view transformer per view; \paper voxelizes the mesh and runs the SC-VAE and scene encoder once, then the one-step decoder and FLUX.2 VAE per view.

\vspace{-4pt}
\paragraph{Scaling with mesh complexity.}
\rftwo's cost grows with the triangle count: its encoding grows super-linearly and runs out of memory at $2\text{M}$ triangles, and its per-view decoding grows linearly.
\paper's token count depends on the surface area rather than the tessellation, so its cost stays constant, under $1\text{ s}$ for a single view.
\rftwo is faster on small meshes, where our fixed SC-VAE cost dominates; single-view times reach parity near $200\text{k}$ triangles, and \paper is $8.7\times$ faster at $1\text{M}$ triangles and renders $2\text{M}$-triangle scenes that \rftwo cannot fit in memory.

\vspace{-6pt}
\begin{table}[!htbp]
\centering
\small
\renewcommand{\arraystretch}{0.88}
\caption{\textbf{Per-module H100 BF16 runtime breakdown (s)} across input triangle bins ($512\times 512$, batch $1$). \paper's once-per-scene encoding sums GPU voxelization (\textbf{Vox.}), \textbf{SC-VAE}, and \textbf{Enc.}; \textbf{$32$-View} reports total latency for $32$ cameras. In BF16, the output of \rftwo overflows on one $1\text{M}$-triangle scene; its runtime is still reported.}
\label{tab:supp_runtime_breakdown}
\vspace{-4pt}
\resizebox{\linewidth}{!}{%
\begin{tabular}{lcccccc|cc}
\toprule
& \multicolumn{6}{c|}{\textbf{\paper (Ours, $1$-Step)}} & \multicolumn{2}{c}{\textbf{\rftwo~\cite{zeng2026renderformer}}} \\
\textbf{Tris} & \textbf{Vox.} & \textbf{SC-VAE} & \textbf{Enc.} & \textbf{Dec.} & \textbf{$1$-View} & \textbf{$32$-View} & \textbf{$1$-View} & \textbf{$32$-View} \\
\midrule
$64\text{k}$  & $0.022$ & $0.57$ & $0.22$ & $0.15$ & $0.95$ & $5.56$ & $\mathbf{0.33}$ & $\mathbf{4.86}$ \\
$200\text{k}$ & $0.024$ & $0.58$ & $0.22$ & $0.15$ & $\mathbf{0.97}$ & $\mathbf{5.59}$ & $1.02$ & $14.31$ \\
$800\text{k}$ & $0.026$ & $0.58$ & $0.22$ & $0.15$ & $\mathbf{0.97}$ & $\mathbf{5.58}$ & $5.77$ & $56.84$ \\
$1\text{M}$   & $0.026$ & $0.56$ & $0.21$ & $0.15$ & $\mathbf{0.95}$ & $\mathbf{5.54}$ & $8.21$ & $71.64$ \\
$2\text{M}$   & $0.031$ & $0.56$ & $0.21$ & $0.15$ & $\mathbf{0.95}$ & $\mathbf{5.55}$ & OOM & OOM \\
\bottomrule
\end{tabular}%
}
\vspace{-8pt}
\end{table}

%% file: fig/supp_encoder_attention.tex
\newcommand{\seaTileW}{1.318in}
\newcommand{\seaRow}[1]{\rotatebox{90}{\makebox[\seaTileW][c]{\footnotesize\textbf{#1}}}}
\newcommand{\seaHead}[1]{\textbf{#1}}
\newcommand{\seaImg}[1]{\includegraphics[width=\seaTileW]{fig/supp_encoder_attention/#1.png}}
\begin{figure*}[!t]
    \centering
    \footnotesize
    \setlength{\tabcolsep}{0pt}
    \renewcommand{\arraystretch}{0}
    \resizebox{\textwidth}{!}{%
        \begin{tabular}{@{}p{0.18in}@{}*{5}{@{\hspace{0.03in}}c}@{}}
            \multicolumn{1}{c}{}
            & \seaHead{Reference}
            & \seaHead{Full Softmax}
            & \seaHead{Full Linear}
            & \seaHead{Hybrid (Linear + Full)}
            & \seaHead{Hilbert SWA + Full} \\[3pt]
            \seaRow{Bridge}
            & \seaImg{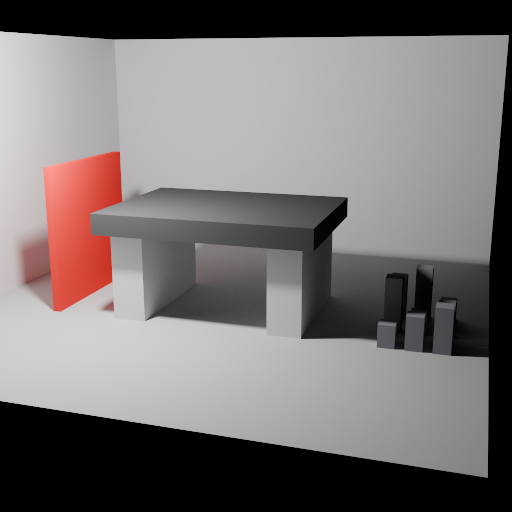}
            & \seaImg{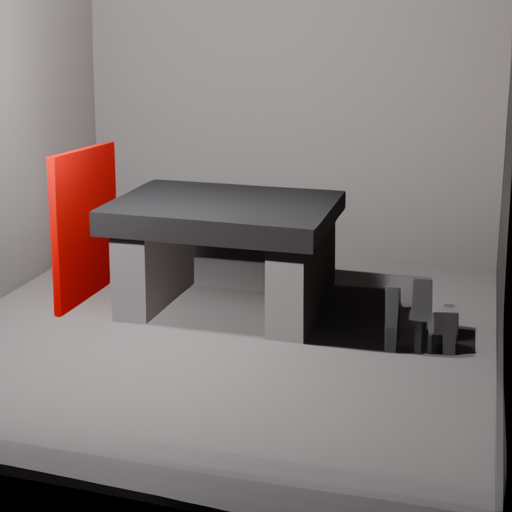}
            & \seaImg{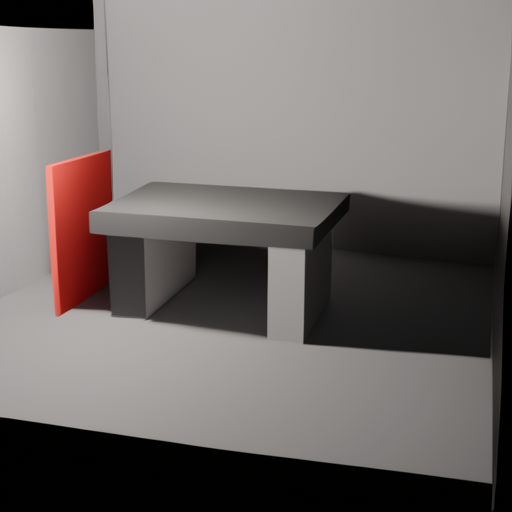}
            & \seaImg{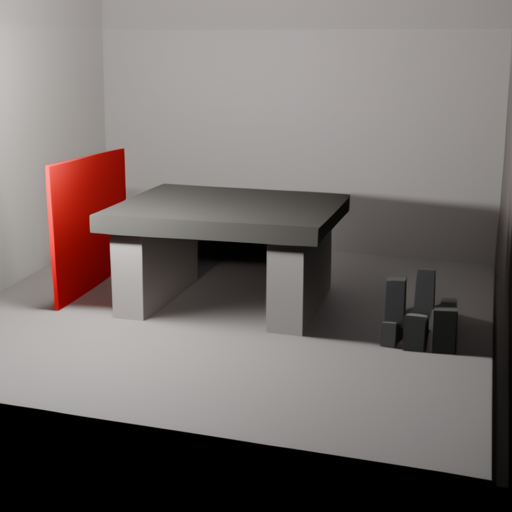}
            & \seaImg{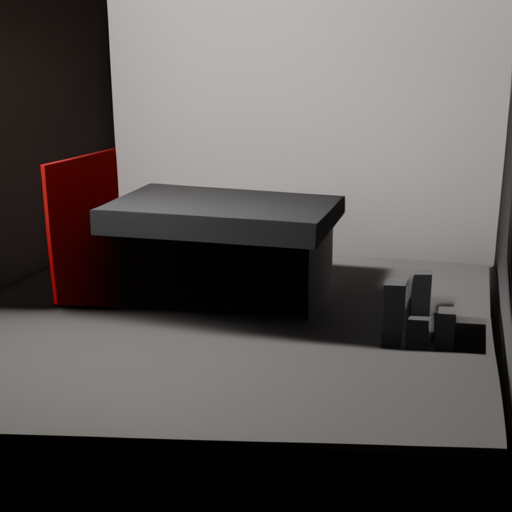} \\[0.03in]
            \seaRow{Shelf}
            & \seaImg{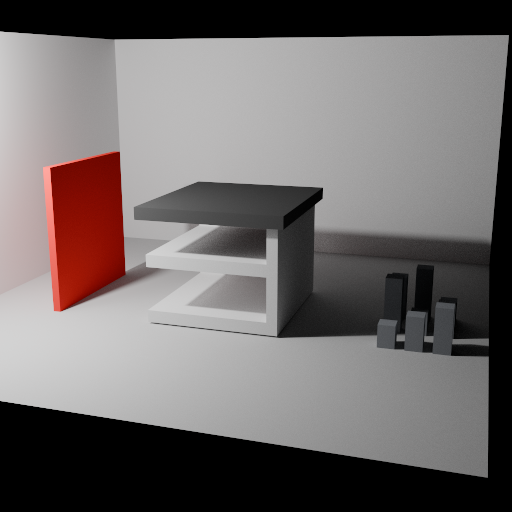}
            & \seaImg{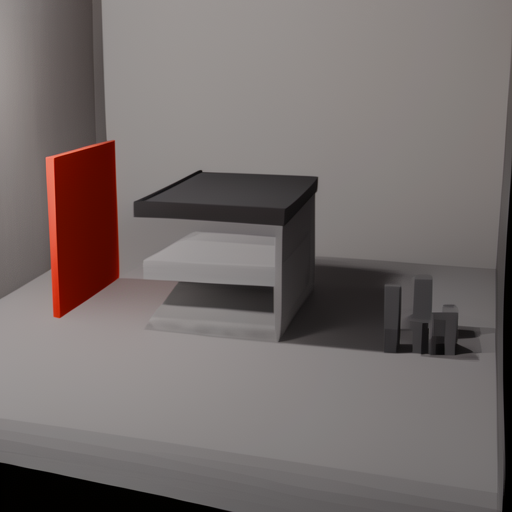}
            & \seaImg{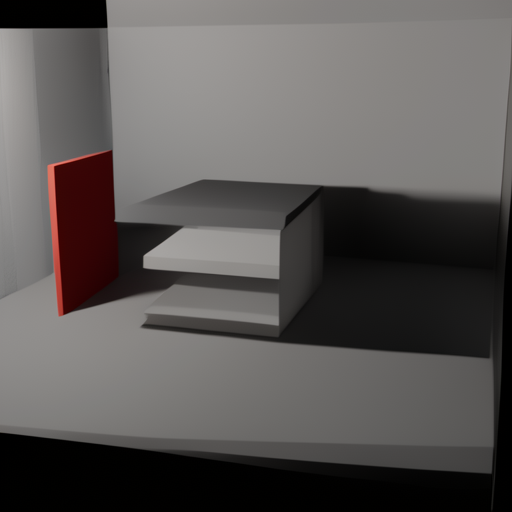}
            & \seaImg{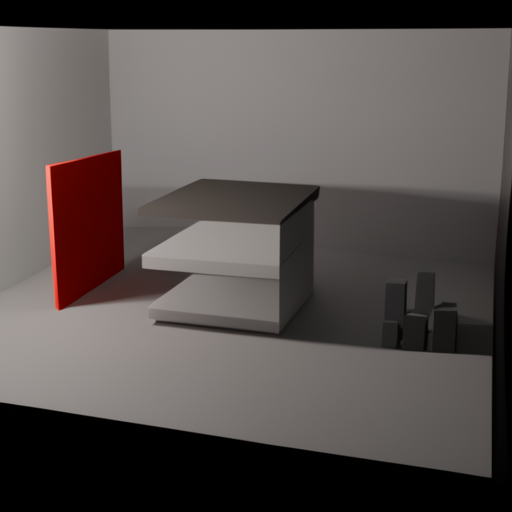}
            & \seaImg{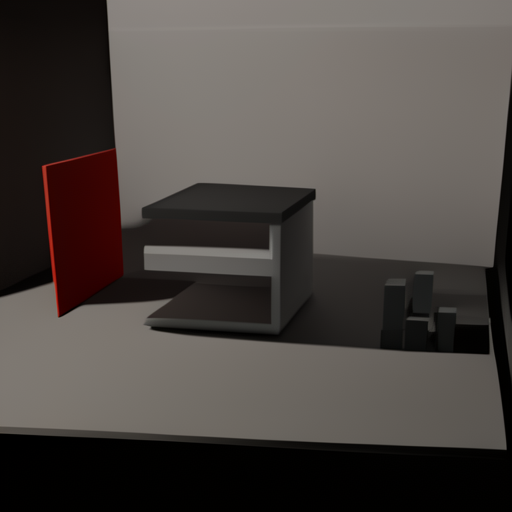} \\[0.03in]
            \seaRow{Staircase}
            & \seaImg{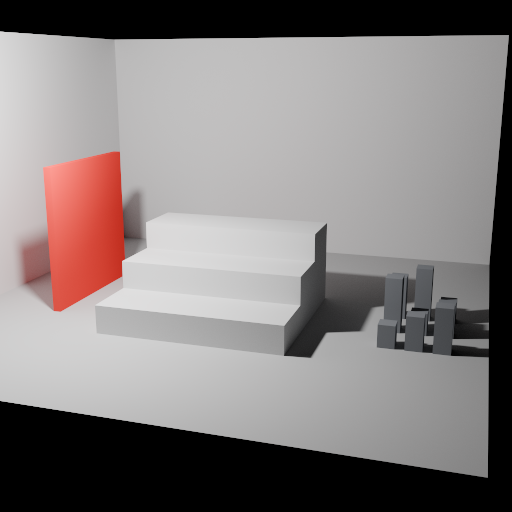}
            & \seaImg{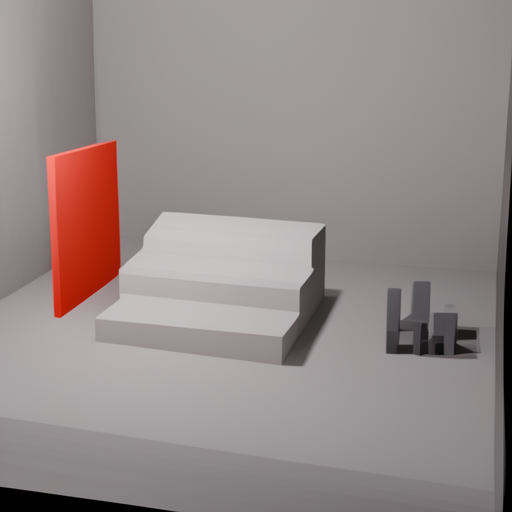}
            & \seaImg{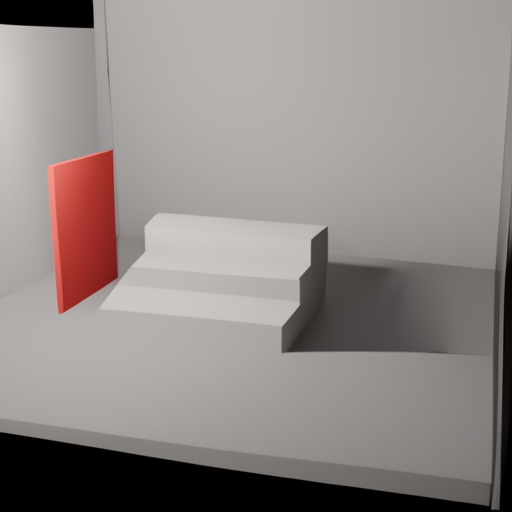}
            & \seaImg{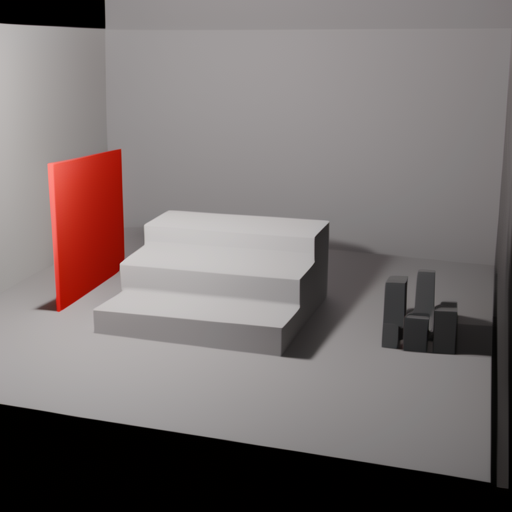}
            & \seaImg{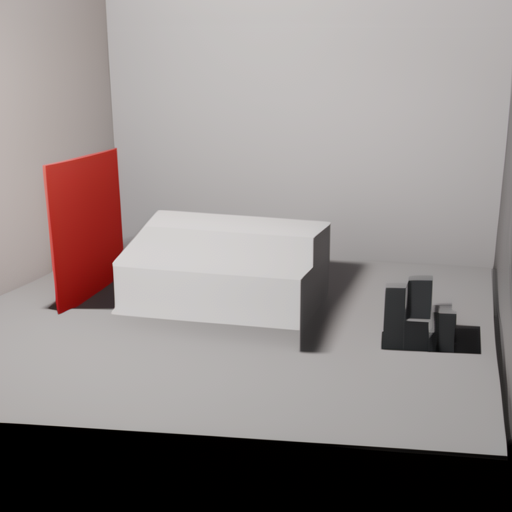}
        \end{tabular}%
    }
    \caption{\textbf{Scene encoder attention on unseen handcrafted structures} (\cref{tab:ablation_encoder}). Compared to \textbf{Hilbert SWA + Full}, which darkens supports and merges staircase risers, and standalone \textbf{Full Linear}, which drops fine detail, our \textbf{Hybrid (Linear + Full)} encoder preserves structural geometry closely matching the \textbf{Full Softmax} reference.}
    \label{fig:supp_encoder_attention}
\end{figure*}

%% file: supp/1_encoder_attention.tex
\section{Scene Encoder Attention Analysis}
\label{sec:supp_encoder_attention}

To evaluate scene encoder architectures (\cref{tab:ablation_encoder}), we train all four $20$-layer variants on the same small-scale multiview scene dataset with a matched training budget and a shared frozen rendering decoder.
All-dense \textbf{Full Softmax} naturally achieves the strongest metrics and serves as an upper-bound reference for comparison, whereas prior work (\rftwo~\cite{zeng2026renderformer}) showed that scalable neural rendering can be performed with Hilbert-ordered sliding-window attention.
Alternating ten full-attention blocks with ten operator-specific blocks, either order-free global linear attention~\cite{xi2026video} (\textbf{Hybrid (Linear + Full)}) or Hilbert-ordered sliding-window attention (\textbf{Hilbert SWA + Full}), directly compares our formulation against sliding-window attention under identical capacity, alongside standalone \textbf{Full Linear}.
While our linear-attention hybrid performs only slightly above the sliding-window hybrid on the validation set in \cref{tab:ablation_encoder}, we examine here why we specifically choose order-free linear attention.

\paragraph{Generalization under Limited-Data Training.}
Although global illumination is not learned perfectly across any of the four variants due to small-scale training, evaluating generalization on unseen simple geometric configurations (\cref{fig:supp_encoder_attention}) reveals substantial qualitative differences in preserving global scene geometry.
In the bridge example, our order-free hybrid better preserves visible support structure and scene illumination, whereas the Hilbert sliding-window hybrid produces severe darkening and obscures structural elements.
The shelf and staircase further illustrate differences in the visibility of supports and the preservation of riser proportions, where sliding-window attention loses geometric fidelity and standalone \textbf{Full Linear} drops secondary detail.
The bridge and shelf appearance advantages persist across three nearby viewpoints and three matched inference seeds.
These results support an advantage for the tested order-free hybrid in preserving scene geometry under limited-data training, consistent with scene-wide aggregation avoiding the 1D serialization ordering biases that sliding-window attention imposes on local 3D regions.

%% file: supp/2_distillation.tex
\vspace{-5pt}
\section{One-Step Distillation Analysis}
\label{sec:supp_distillation}
\vspace{-4pt}

\begin{table}[!htbp]
\centering
\small
\renewcommand{\arraystretch}{0.90}
\caption{\textbf{One-step distillation objective comparison} at $5\text{K}$ updates on $124$ held-out scenes ($494$ views; \cref{tab:ablation_decoder}).}
\label{tab:supp_dmd_vs_regression}
\vspace{-4pt}
\resizebox{\linewidth}{!}{%
\begin{tabular}{lcccc}
\toprule
\textbf{Method} & \textbf{PSNR} $\uparrow$ & \textbf{SSIM} $\uparrow$ & \textbf{LPIPS} $\downarrow$  \\
\midrule
Flow Teacher ($5$-Step CFG) & $19.91$ & $0.738$ & $0.2531$  \\
\midrule
DMD~\cite{yin2024one} ($1$-Step) & $20.21$ & $0.739$ & $0.2593$  \\
Distilled (Ours, $1$-Step) & $\mathbf{21.04}$ & $\mathbf{0.757}$ & $\mathbf{0.2503}$  \\
\bottomrule
\end{tabular}%
}
\vspace{-8pt}
\end{table}

Unlike open-ended image generation, physically-based rendering maps a specified 3D scene and camera to a well-defined target view, making paired trajectory regression more suitable than distribution-matching distillation~\cite{yin2024one}.
In \cref{eq:distill_loss}, both the frozen multi-step teacher and one-step student $\mathcal{D}_\phi$ start from the same Gaussian draw $\boldsymbol{x}_{\text{init}} = \sigma\boldsymbol{\varepsilon}$, pairing teacher trajectory supervision with ground-truth latent and image fidelity losses.
As shown in \cref{tab:supp_dmd_vs_regression}, paired regression matches the teacher's perceptual sharpness while outperforming a distribution-matching (DMD~\cite{yin2024one}) baseline across reconstruction and perceptual metrics at matched updates, without requiring auxiliary score critics or adversarial losses.

%% file: fig/supp_voxel_resolution.tex
\newcommand{\svrTileW}{1.62in}
\newcommand{\svrRow}[1]{\rotatebox{90}{\makebox[\svrTileW][c]{\footnotesize\textbf{#1}}}}
\newcommand{\svrHead}[1]{\textbf{#1}}
\newcommand{\svrImg}[1]{\includegraphics[width=\svrTileW]{fig/supp_voxel_resolution/#1.png}}
\begin{figure*}[!t]
    \centering
    \footnotesize
    \setlength{\tabcolsep}{0pt}
    \renewcommand{\arraystretch}{0}
    \resizebox{0.97\textwidth}{!}{%
        \begin{tabular}{@{}p{0.18in}@{}*{4}{@{\hspace{0.035in}}c}@{}}
            \multicolumn{1}{c}{}
            & \svrHead{Reference}
            & \svrHead{SC-VAE $1024^3$}
            & \svrHead{SC-VAE $512^3$}
            & \svrHead{SC-VAE $256^3$} \\[3pt]
            \svrRow{Painting}
            & \svrImg{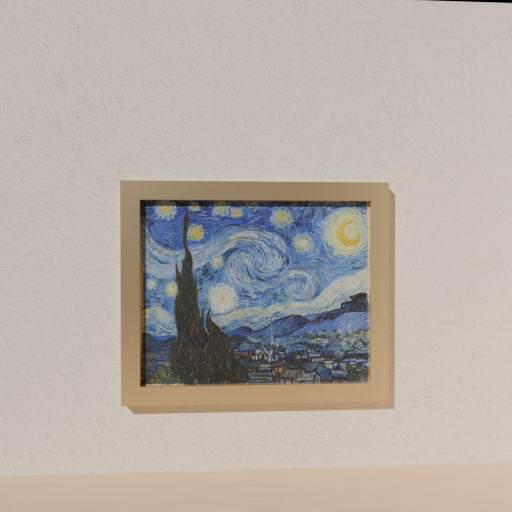}
            & \svrImg{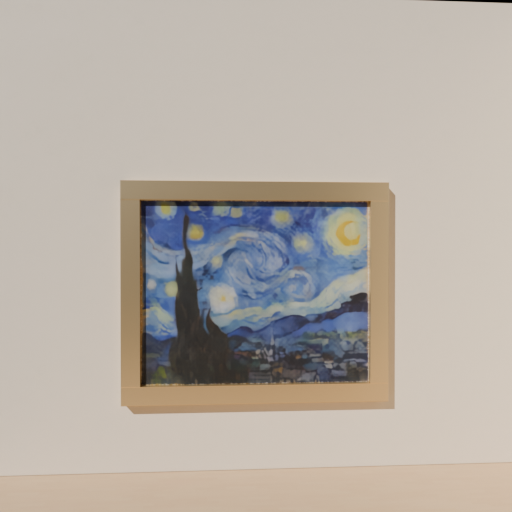}
            & \svrImg{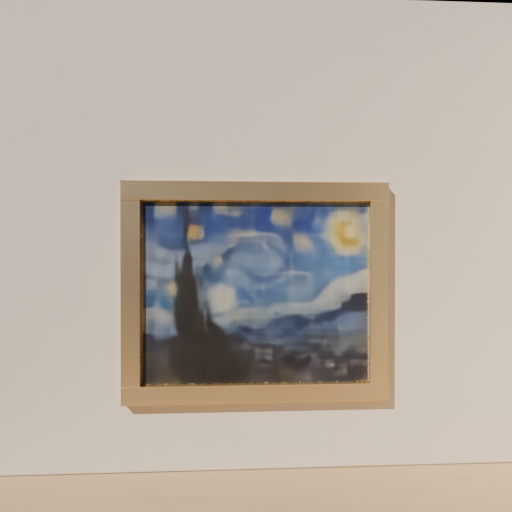}
            & \svrImg{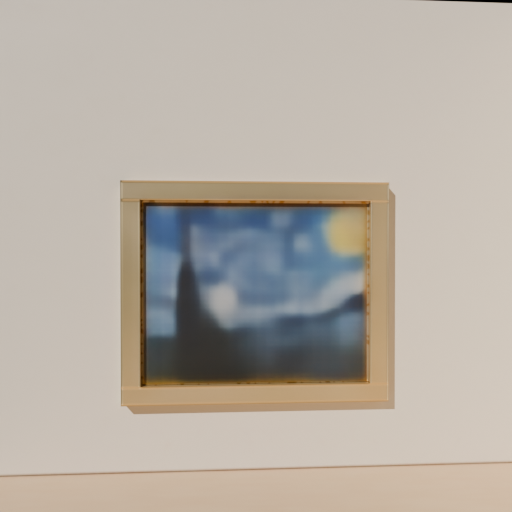} \\[0.035in]
            \svrRow{Bedroom}
            & \svrImg{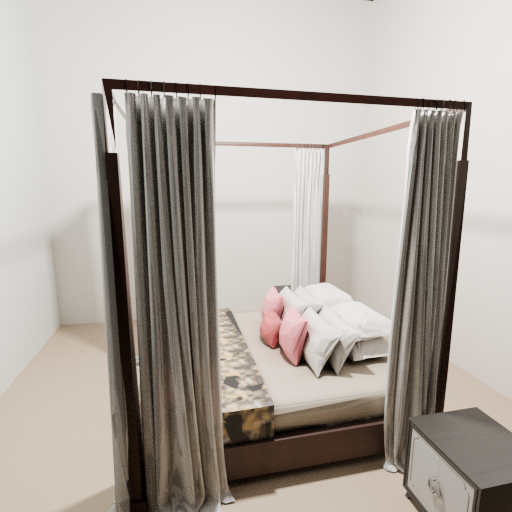}
            & \svrImg{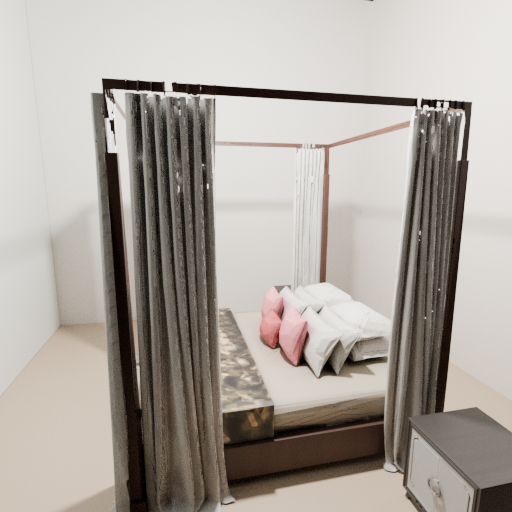}
            & \svrImg{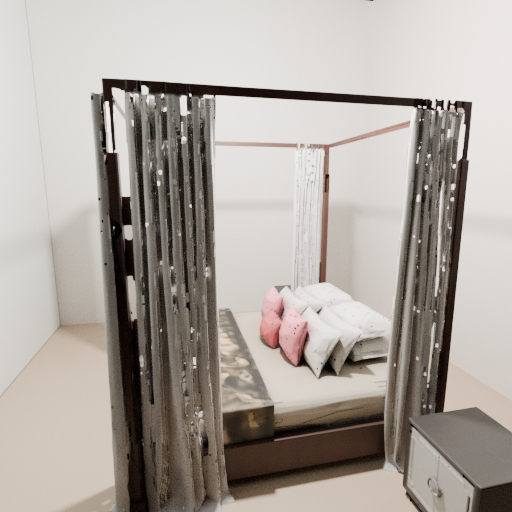}
            & \svrImg{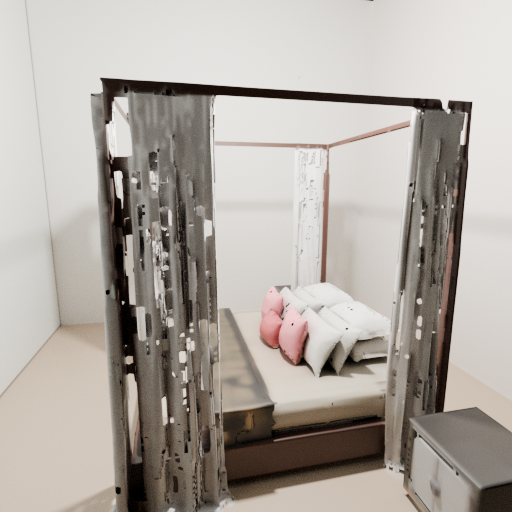} \\[0.035in]
            \svrRow{Library}
            & \svrImg{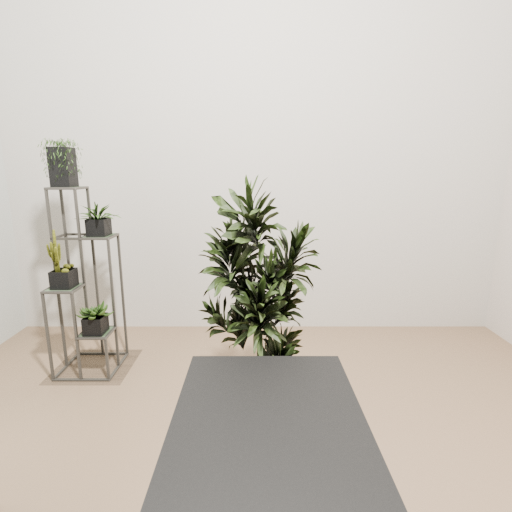}
            & \svrImg{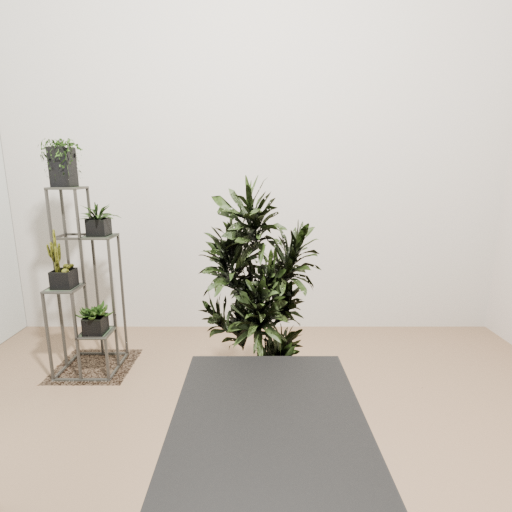}
            & \svrImg{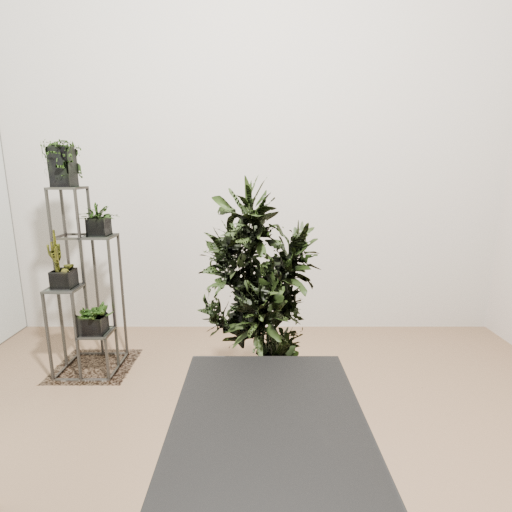}
            & \svrImg{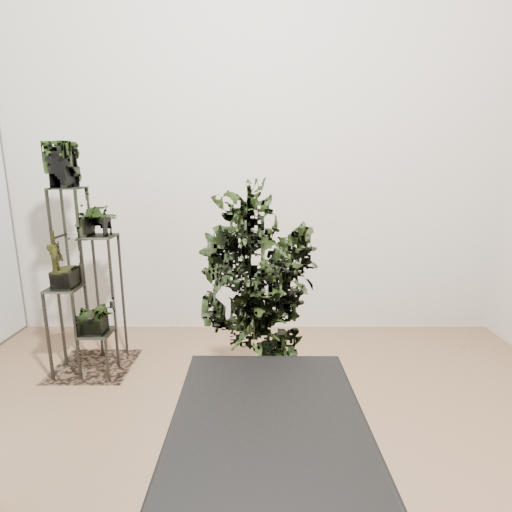}
        \end{tabular}%
    }
    \vspace{-4pt}
    \caption{\textbf{3D SC-VAE round-trip reconstruction across sparse voxel resolutions} (\cref{tab:supp_scvae_recon}). Each scene is voxelized, encoded, and decoded through the SC-VAE~\cite{xiang2026native} without our neural renderer, then path-traced under identical cameras and lights. Fine brushwork (\textbf{Painting}), marbled bed-runner patterns and pleated curtains (\textbf{Bedroom}), and fine foliage, gravel, and thin metallic supports (\textbf{Library}) are preserved at $1024^3$ ($64^3$ latent) but progressively smoothed or fragmented at $512^3$ and $256^3$.}
    \label{fig:supp_voxel_resolution}
    \vspace{-10pt}
\end{figure*}

%% file: supp/4_voxel_resolution.tex
\section{Sparse Voxel Resolution Analysis}
\label{sec:supp_voxel_resolution}

\subsection{3D SC-VAE Reconstruction Across Voxel Resolutions}
\label{sec:supp_scvae_resolution}

Because \paper renders directly from compressed 3D scene latents, its output fidelity is bounded by the geometric and material detail retained by the frozen SC-VAE~\cite{xiang2026native}, which averages surface PBR attributes within each active voxel before spatial compression.
To isolate this representation bottleneck from our neural renderer, we voxelize, encode, and decode a diverse set of richly textured rooms, props, and paintings across three grid resolutions, and render the decoded meshes with the ground-truth path tracer under identical cameras and lighting (\cref{tab:supp_scvae_recon,fig:supp_voxel_resolution}).

\vspace{-4pt}
\begin{table}[!htbp]
\centering
\small
\renewcommand{\arraystretch}{0.90}
\caption{\textbf{Standalone 3D SC-VAE reconstruction across voxel resolutions} ($20$ textured scenes, $80$ views, evaluated with the SC-VAE~\cite{xiang2026native} alone). We compare unlit base-color (\textbf{Albedo}) and path-traced (\textbf{Shaded}) renders of the decoded scenes against the originals.}
\label{tab:supp_scvae_recon}
\resizebox{\linewidth}{!}{%
\begin{tabular}{lcccc}
\toprule
\textbf{Voxel (Latent)} & \textbf{Albedo PSNR} $\uparrow$ & \textbf{Albedo LPIPS} $\downarrow$ & \textbf{Shaded PSNR} $\uparrow$ & \textbf{Shaded LPIPS} $\downarrow$ \\
\midrule
$256^3$ ($16^3$) & $25.07$ & $0.286$ & $22.06$ & $0.323$ \\
$512^3$ ($32^3$) & $26.68$ & $0.246$ & $24.22$ & $0.295$ \\
$1024^3$ ($64^3$) & $\mathbf{29.88}$ & $\mathbf{0.190}$ & $\mathbf{26.92}$ & $\mathbf{0.248}$ \\
\bottomrule
\end{tabular}%
}
\vspace{-8pt}
\end{table}

At room scale, coarse grids span centimetre-scale voxels, so fine textures (such as painting brushwork, curtain pleats, and plant foliage) and thin structural supports are smoothed or fragmented during encoding.
Scaling the grid to $1024^3$ ($\sim\!0.5\text{ cm}$ voxels) substantially sharpens both unlit albedo and shaded appearance (\cref{tab:supp_scvae_recon}). Geometric round-trip test also confirms near-complete recovery of thin glassware and CAD structures; which is consistent with TRELLIS.2~\cite{xiang2026native}.

\vspace{-4pt}
\subsection{Cross-Resolution Generalization Under Balanced Training}
\label{sec:supp_balanced_resolution}

\begin{table}[!htbp]
\centering
\small
\renewcommand{\arraystretch}{0.90}
\caption{\textbf{Cross-resolution generalization under balanced training} on $130$ held-out procedural validation views ($5$-step flow teacher prior to high-resolution fine-tuning; $256^3$ is zero-shot).}
\label{tab:supp_balanced_voxel_res}
\vspace{-4pt}
\resizebox{\linewidth}{!}{%
\begin{tabular}{lcccc}
\toprule
\textbf{Voxel (Latent)} & \textbf{Tokens $T$} & \textbf{PSNR} $\uparrow$ & \textbf{SSIM} $\uparrow$ & \textbf{LPIPS} $\downarrow$ \\
\midrule
$256^3$ ($16^3$) & $0.66\text{k}$ & $13.79$ & $0.537$ & $0.451$ \\
$512^3$ ($32^3$) & $2.71\text{k}$ & $19.17$ & $0.722$ & $0.269$ \\
$1024^3$ ($64^3$) & $11.2\text{k}$ & $\mathbf{21.22}$ & $\mathbf{0.780}$ & $\mathbf{0.231}$ \\
\bottomrule
\end{tabular}%
}
\vspace{-8pt}
\end{table}

Because high-resolution fine-tuning specializes the final model toward $1024^3$ inputs (\cref{tab:resolution_scaling}), we also evaluate the preceding base checkpoint, trained on an equal mix of coarse and fine voxel grids (\cref{sec:supp_method}) and examine cross-resolution generalization on identical validation scenes (\cref{tab:supp_balanced_voxel_res}).
A single checkpoint generalizes across both training scales, which we attribute to the encoder operating on continuous normalized 3D coordinates rather than fixed grid indices: halving the grid resolution trades a moderate drop in detail (reflecting the coarser SC-VAE input in \cref{sec:supp_scvae_resolution}) for a roughly fourfold reduction in active tokens, as surface sparsity keeps token growth sub-cubic with grid resolution.
Evaluation at $256^3$ degrades more noticeably, as out-of-distribution token density compounds with severe input-level texture and geometry loss.

%% file: supp/12_inverse_rendering.tex
\vspace{-4pt}
\section{Latent Inverse Rendering}
\label{sec:supp_inverse}
\vspace{-6pt}

\input{fig/supp_inverse_pathtraced}
\begin{table}[!htbp]
\renewcommand{\arraystretch}{0.82}
\centering
\small
\caption{\textbf{Latent inverse rendering against path-traced targets.} Held-out L1 error reduction and decoded object albedo error (starting scene $\rightarrow$ fitted scene after $1{,}000$ updates), with the albedo error of the same fit against self-rendered targets for comparison.}
\label{tab:supp_inverse}
\resizebox{\linewidth}{!}{%
\begin{tabular}{llccc}
\toprule
& & \multicolumn{2}{c}{\textbf{Path-traced targets}} & \textbf{Self-rendered} \\
\cmidrule(lr){3-4}\cmidrule(lr){5-5}
\textbf{Corruption} & \textbf{Object} & \textbf{Held-out L1} $\downarrow$ & \textbf{Albedo MAE} $\downarrow$ & \textbf{Albedo MAE} $\downarrow$ \\
\midrule
\multirow{4}{*}{Albedo} & Goblet (gold) & $-54\%$ & $0.309 \rightarrow 0.216$ & $0.309 \rightarrow 0.196$ \\
& Bucket (plastic) & $-76\%$ & $0.313 \rightarrow 0.179$ & $0.313 \rightarrow 0.172$ \\
& Crate (wood) & $-78\%$ & $0.258 \rightarrow 0.174$ & $0.258 \rightarrow 0.182$ \\
& Pot (ceramic) & $-81\%$ & $0.211 \rightarrow 0.129$ & $0.211 \rightarrow 0.140$ \\
\midrule
\multirow{4}{*}{All three} & Goblet (gold) & $-63\%$ & $0.309 \rightarrow 0.289$ & $0.309 \rightarrow 0.297$ \\
& Bucket (plastic) & $-73\%$ & $0.313 \rightarrow 0.211$ & $0.313 \rightarrow 0.211$ \\
& Crate (wood) & $-83\%$ & $0.258 \rightarrow 0.221$ & $0.258 \rightarrow 0.239$ \\
& Pot (ceramic) & $-78\%$ & $0.212 \rightarrow 0.183$ & $0.212 \rightarrow 0.188$ \\
\bottomrule
\end{tabular}}
\end{table}

Because the one-step renderer is deterministic and differentiable, a scene can be fitted to images by gradient descent on its 3D latents (\cref{fig:inverse_one_step}); we show this against both path-traced and self-rendered targets.

\paragraph{Setup.}
We freeze the distilled $1$-step renderer of \cref{tab:ablation_decoder}, including its fixed noise, and optimize only the scene latents with Adam to minimize the sRGB mean squared error over $8$ fitting cameras; each update costs one scene-encoder pass and one decoder pass per camera.
We measure accuracy on $8$ held-out cameras placed midway between consecutive fitting cameras.
Targets are path-traced with Blender Cycles from the true scenes.
Each of four Objaverse objects stands on a platform lit by four point lights, with corrupted BSDF values. Against path-traced targets, the held-out L1 error drops in every case, by $54$--$81\%$ when the albedo is corrupted (\cref{tab:supp_inverse,fig:supp_inverse_pt}).

%% file: fig/supp_inverse_pathtraced.tex
\begin{figure}[!htbp]
    \centering
    \providecommand{\ipW}{0.315\linewidth}
    \providecommand{\ipImg}[1]{\includegraphics[width=\ipW]{fig/supp_inverse_pt/#1.jpg}}
    \setlength{\tabcolsep}{0.6pt}
    \renewcommand{\arraystretch}{0.4}
    \begin{tabular}{ccc}
        {\scriptsize Path-traced target} & {\scriptsize Start} & {\scriptsize Fitted} \\[2pt]
        \ipImg{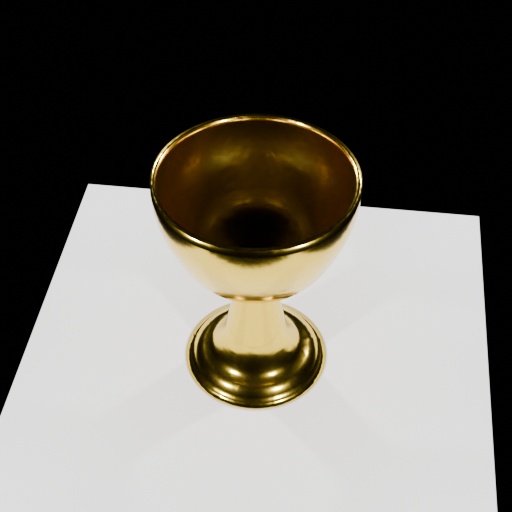} & \ipImg{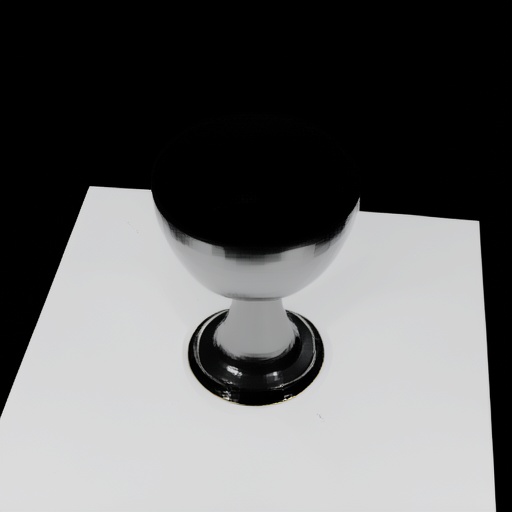} & \ipImg{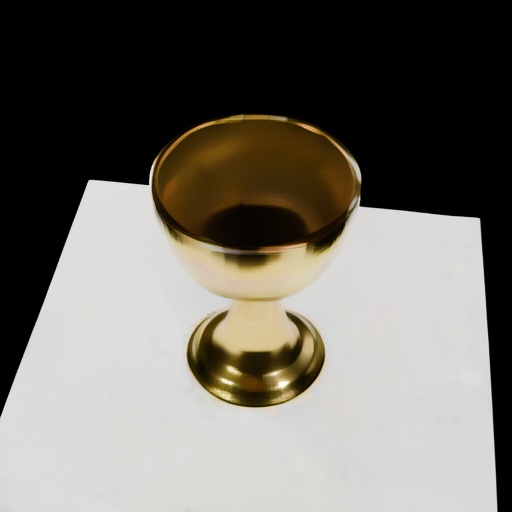} \\
        \ipImg{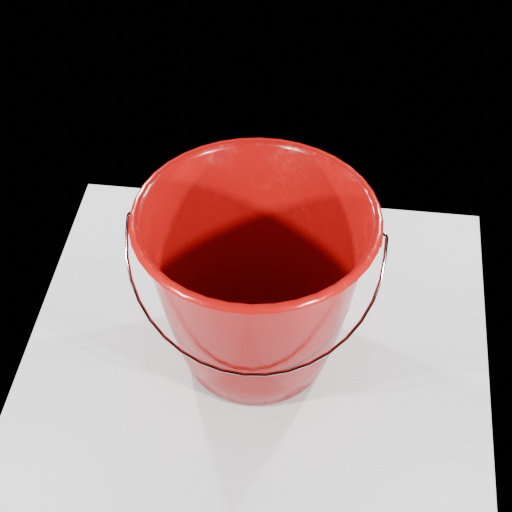} & \ipImg{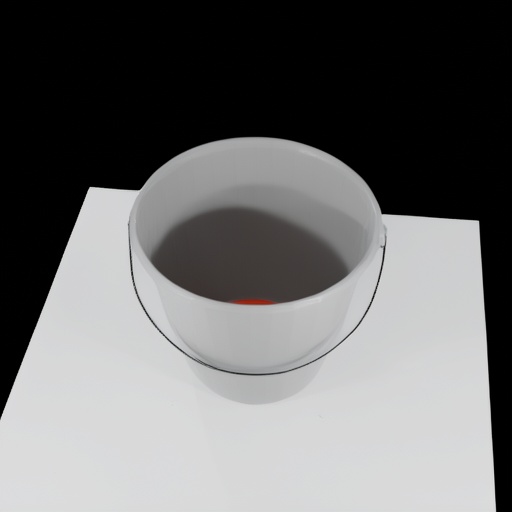} & \ipImg{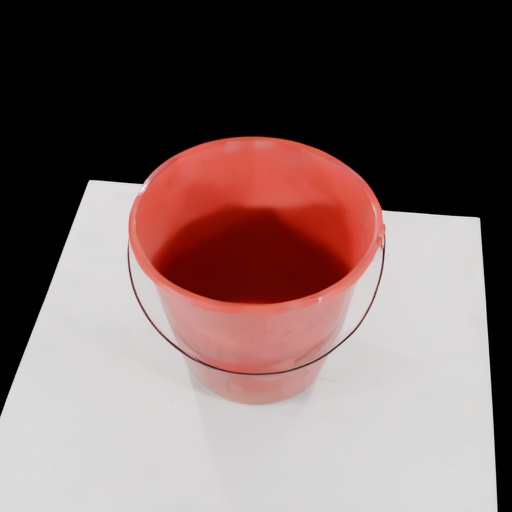} \\
        \ipImg{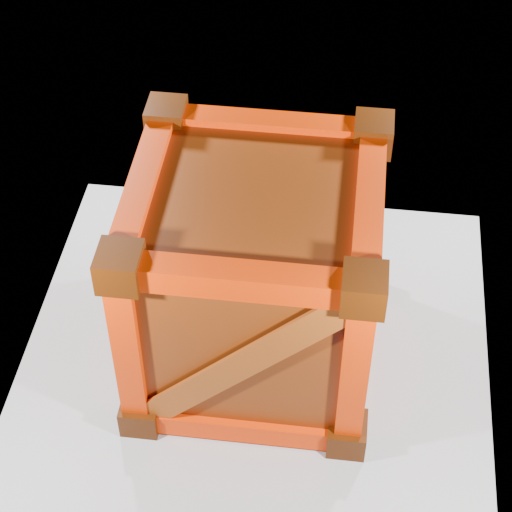} & \ipImg{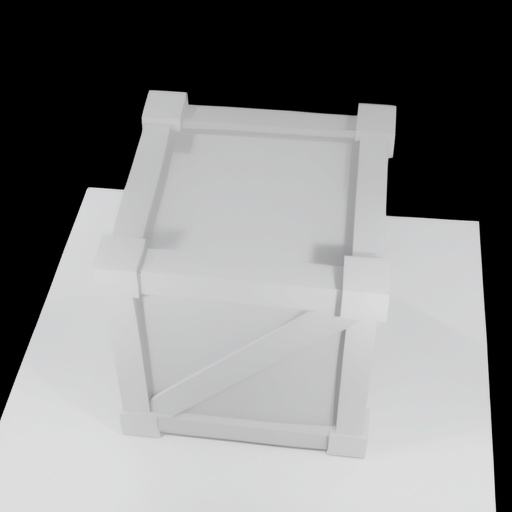} & \ipImg{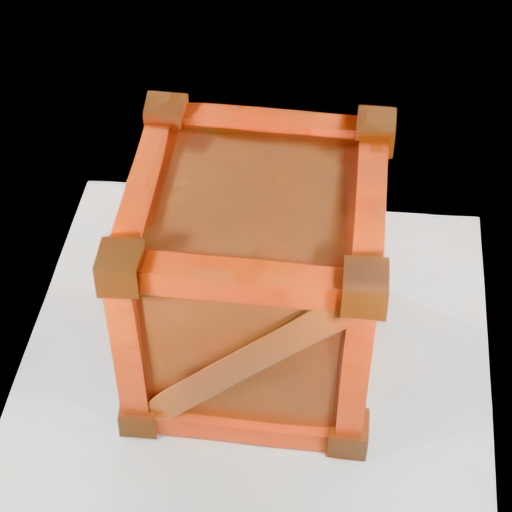} \\
        \ipImg{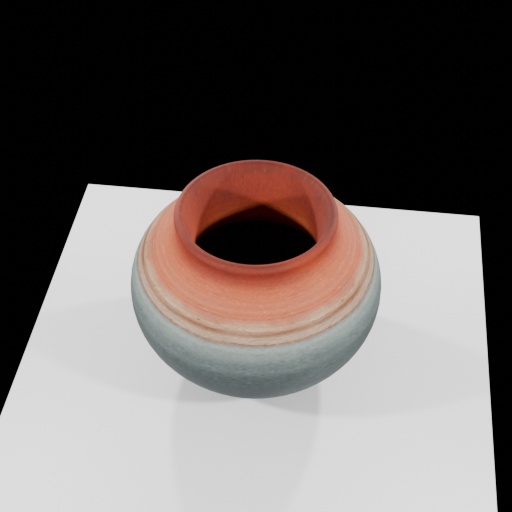} & \ipImg{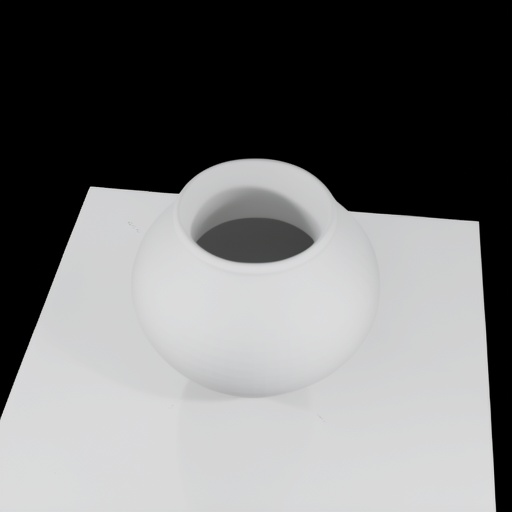} & \ipImg{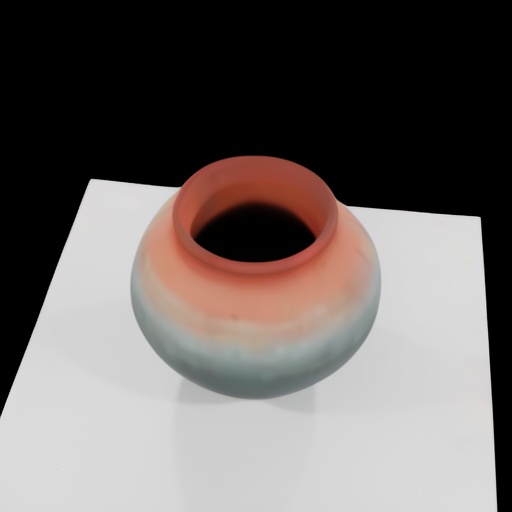} \\
    \end{tabular}
    \vspace{-4pt}
    \caption{\textbf{Latent inverse rendering against path-traced targets} (held-out view). Starting from a randomly initialized BSDF, fitting the BSDF latents to Cycles renders recovers each object's appearance on views not used for fitting.}
    \label{fig:supp_inverse_pt}
\end{figure}

%% file: fig/supp_non_mesh.tex
\begin{figure*}[!t]
    \centering
    \providecommand{\nmW}{0.178\linewidth}
    \providecommand{\nmRow}[1]{\rotatebox{90}{\makebox[\nmW][c]{\scriptsize\textbf{#1}}}}
    \providecommand{\nmImg}[1]{\includegraphics[width=\nmW]{fig/supp_non_mesh/#1.jpg}}
    \providecommand{\nmTag}[2]{\nmImg{#1}\hspace{-\nmW}\rlap{\raisebox{2pt}{\hspace{2pt}{\setlength{\fboxsep}{1.2pt}\colorbox{black!65}{\color{white}\tiny #2}}}}\hspace{\nmW}}
    \setlength{\tabcolsep}{1.2pt}
    \renewcommand{\arraystretch}{0.6}
    \begin{tabular}{@{}c cccc@{}}
        & \multicolumn{4}{c}{\footnotesize\textbf{NURBS / B-Rep CAD Assemblies }} \\
        \cmidrule(l){2-5}
        & {\scriptsize Workbench} & {\scriptsize Biped Robot} & {\scriptsize Bearing Blocks} & {\scriptsize Mechanical Hardware} \\[2pt]
        \nmRow{Reference}
        & \nmImg{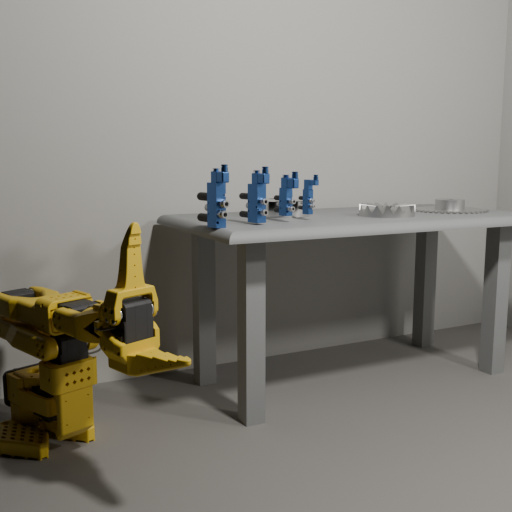} & \nmImg{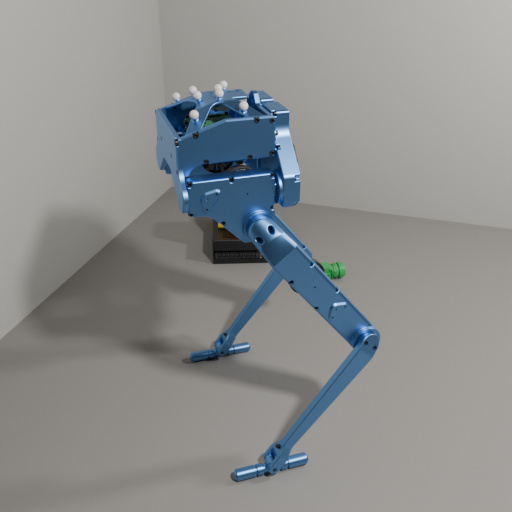} & \nmImg{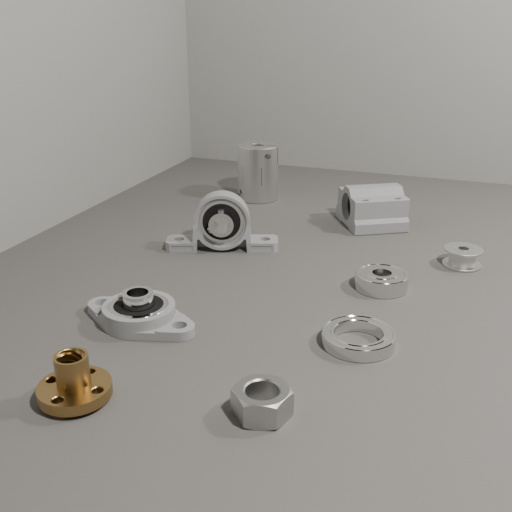} & \nmImg{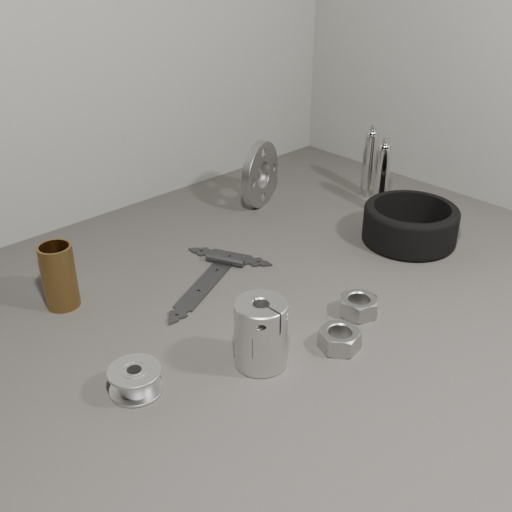} \\[1.5pt]
        \nmRow{Ours}
        & \nmTag{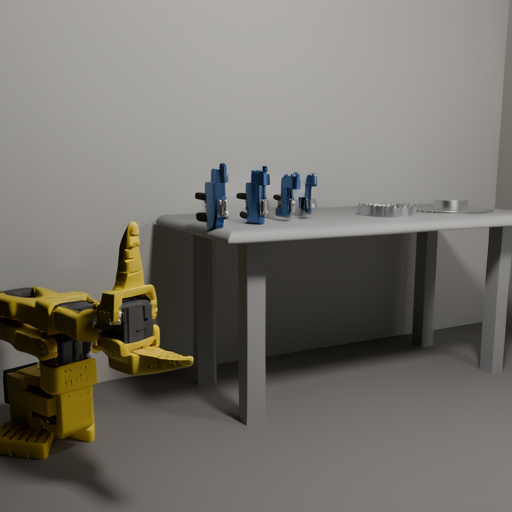}{21.99 dB} & \nmTag{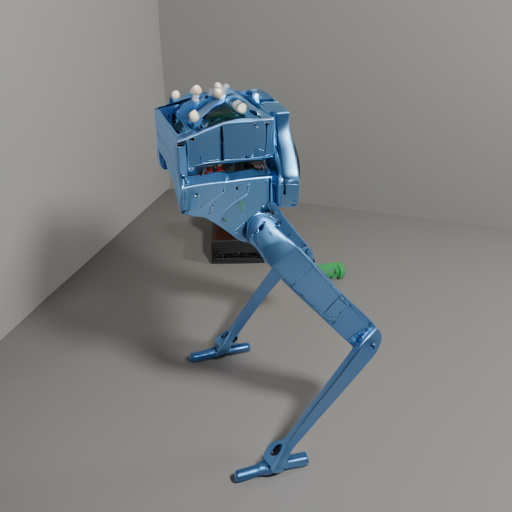}{21.99 dB} & \nmTag{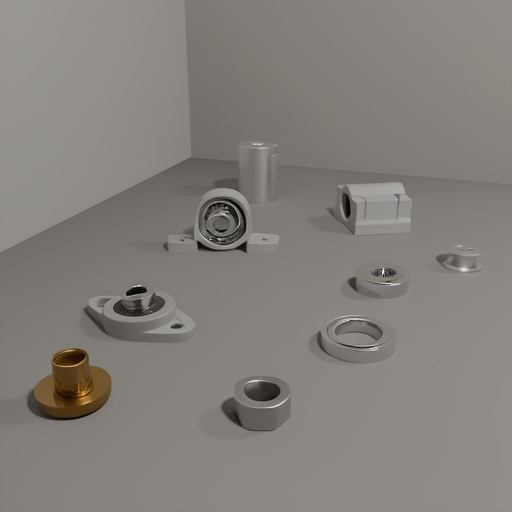}{19.71 dB} & \nmTag{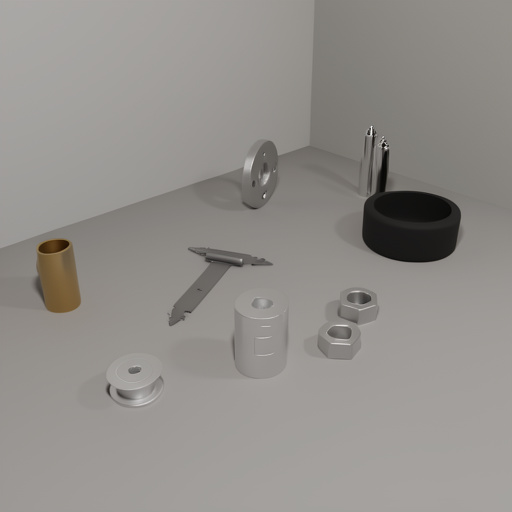}{24.84 dB} \\[5pt]
        & \multicolumn{4}{c}{\footnotesize\textbf{3D Gaussian Splatting}} \\
        \cmidrule(l){2-5}
        & {\scriptsize Chair} & {\scriptsize Drums} & {\scriptsize Lego} & {\scriptsize Ficus} \\[2pt]
        \nmRow{Input 3DGS}
        & \nmImg{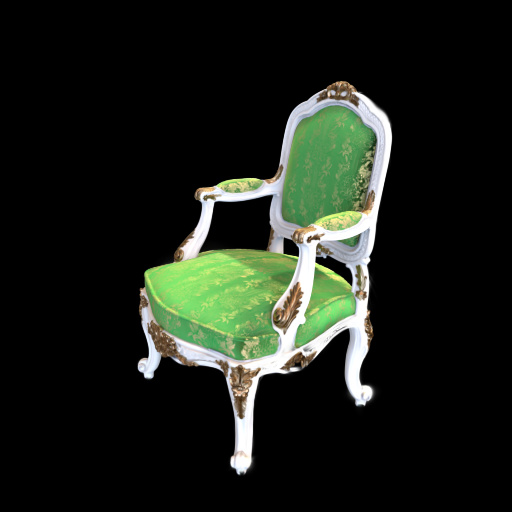} & \nmImg{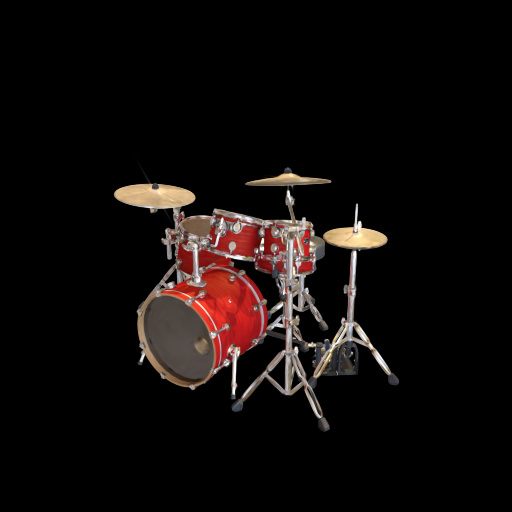} & \nmImg{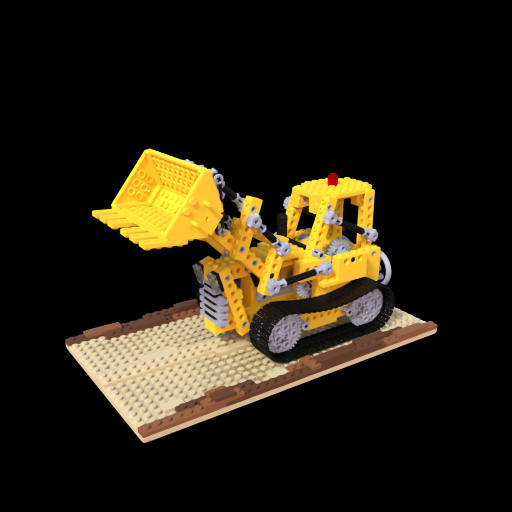} & \nmImg{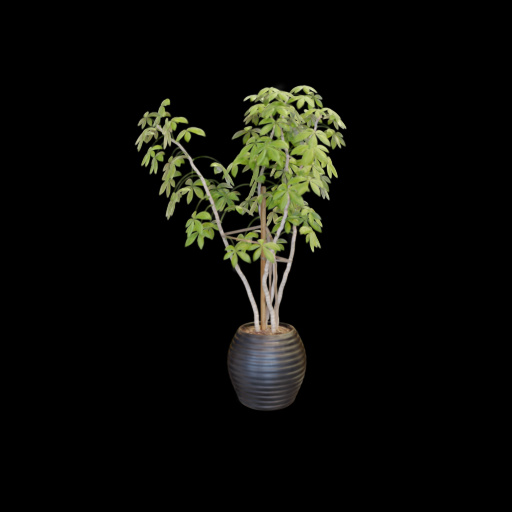} \\[1.5pt]
        \nmRow{Ours}
        & \nmImg{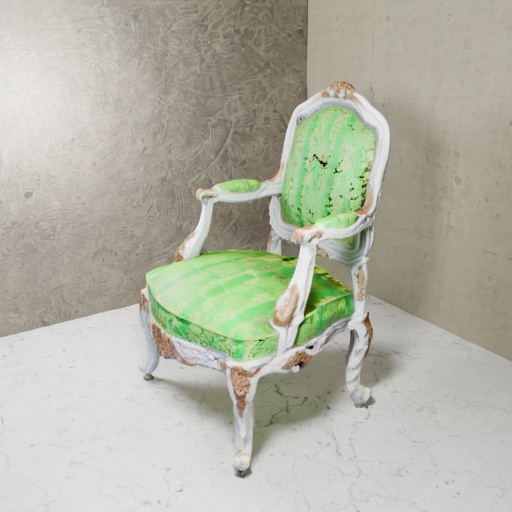} & \nmImg{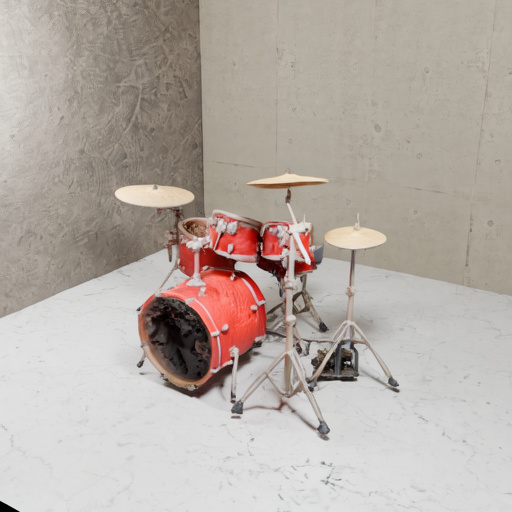} & \nmImg{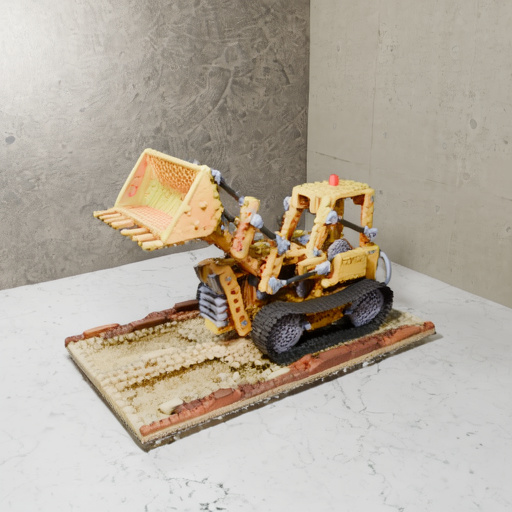} & \nmImg{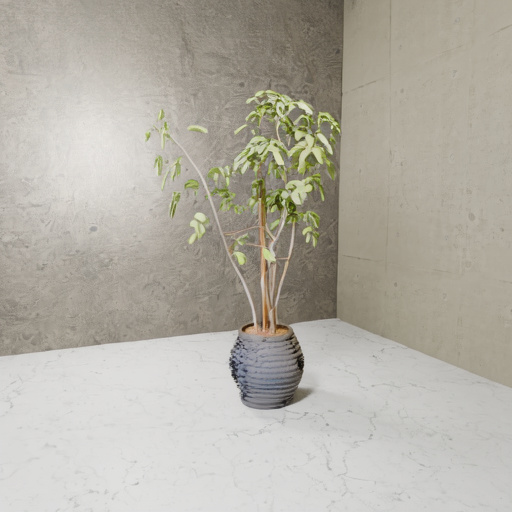} \\
    \end{tabular}
    \vspace{-4pt}
    \caption{\textbf{Rendering non-mesh scene primitives} ($5$-step mode). \emph{Top:} NURBS / B-rep CAD assemblies from \texttt{STEP} files against path-traced references; corner labels report PSNR. \emph{Bottom:} 3DGS objects~\cite{kerbl20233d} placed in a room, rendered without a G-buffer estimate: splat color serves as the diffuse albedo and the remaining PBR attributes take default values.}
    \label{fig:supp_non_mesh}
\end{figure*}

%% file: fig/supp_resolution_scaling.tex
\newcommand{\rsFullW}{1.615in}
\newcommand{\rsCropW}{0.790in}
\newcommand{\rsRow}[1]{\rotatebox{90}{\makebox[\rsFullW][c]{\footnotesize\textbf{#1}}}}
\newcommand{\rsHead}[1]{\textbf{#1}}
\newcommand{\rsFull}[1]{\hbox{\includegraphics[width=\rsFullW,height=\rsFullW]{fig/supp_resolution_scaling/#1_full.jpg}}}
\newcommand{\rsPair}[2]{\vbox to \rsFullW{\hbox{\includegraphics[width=\rsCropW,height=\rsCropW]{fig/supp_resolution_scaling/#1.jpg}}\vss\hbox{\includegraphics[width=\rsCropW,height=\rsCropW]{fig/supp_resolution_scaling/#2.jpg}}}}
\begin{figure*}[!t]
    \centering
    \footnotesize
    \setlength{\tabcolsep}{0pt}
    \renewcommand{\arraystretch}{0}
    \begin{tabular}{@{}p{0.155in}@{}c@{\hspace{0.080in}}c*{3}{@{\hspace{0.036in}}c}@{}}
        \multicolumn{1}{c}{}
        & \rsHead{Reference (Full)}
        & \rsHead{Ours ($512$ Bicubic)}
        & \rsHead{Ours ($1024$)}
        & \rsHead{Ours ($2048$)}
        & \rsHead{Reference ($2048$)} \\[3pt]
        \rsRow{Mason Jars}
        & \rsFull{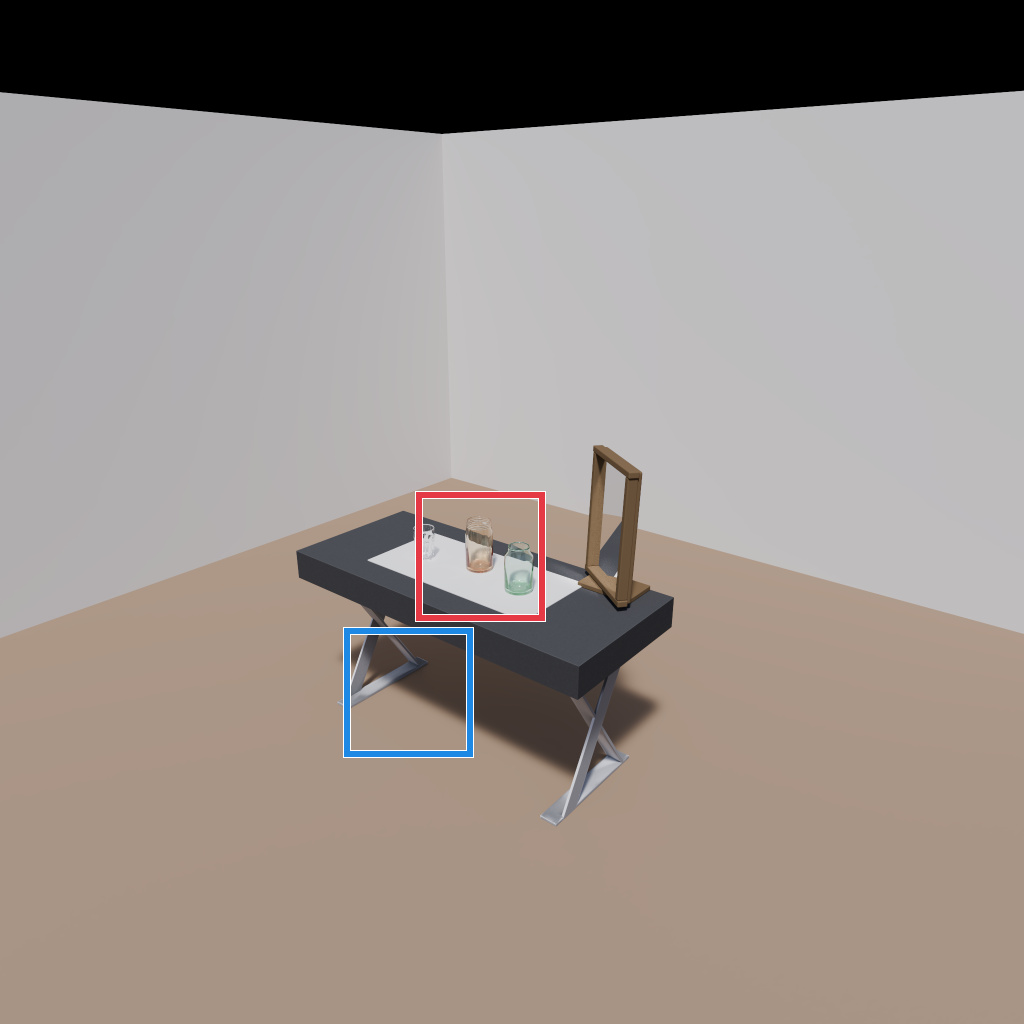}
        & \rsPair{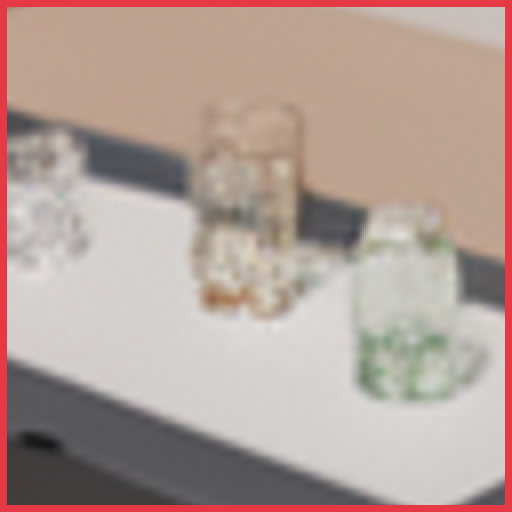}{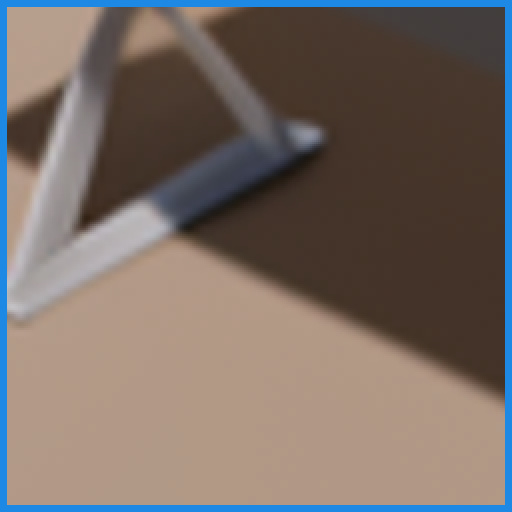}
        & \rsPair{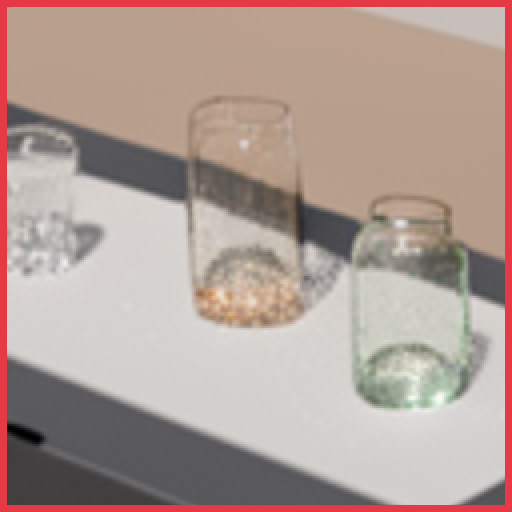}{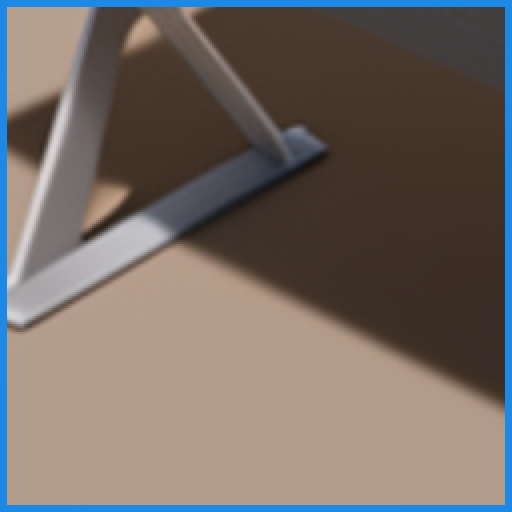}
        & \rsPair{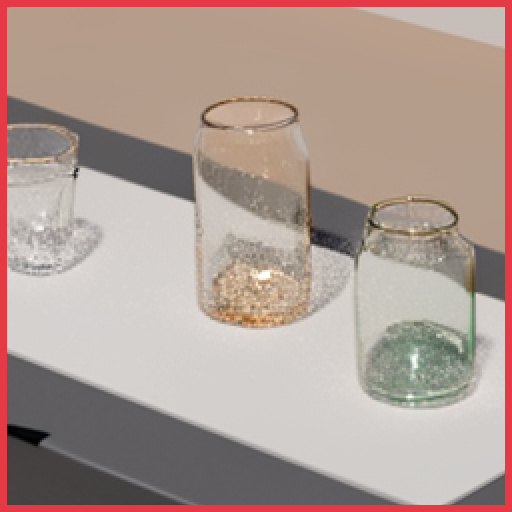}{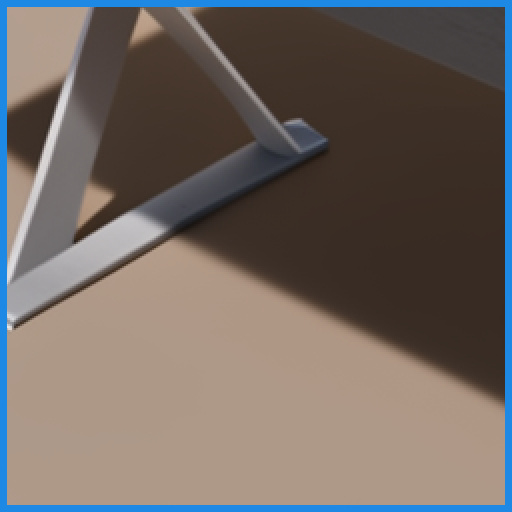}
        & \rsPair{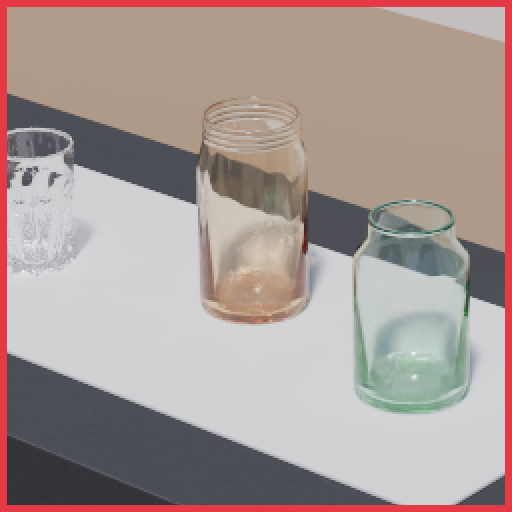}{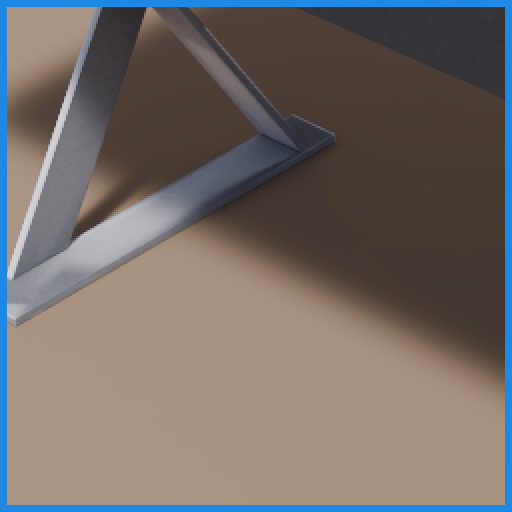} \\[0.055in]
        \rsRow{Starry Night}
        & \rsFull{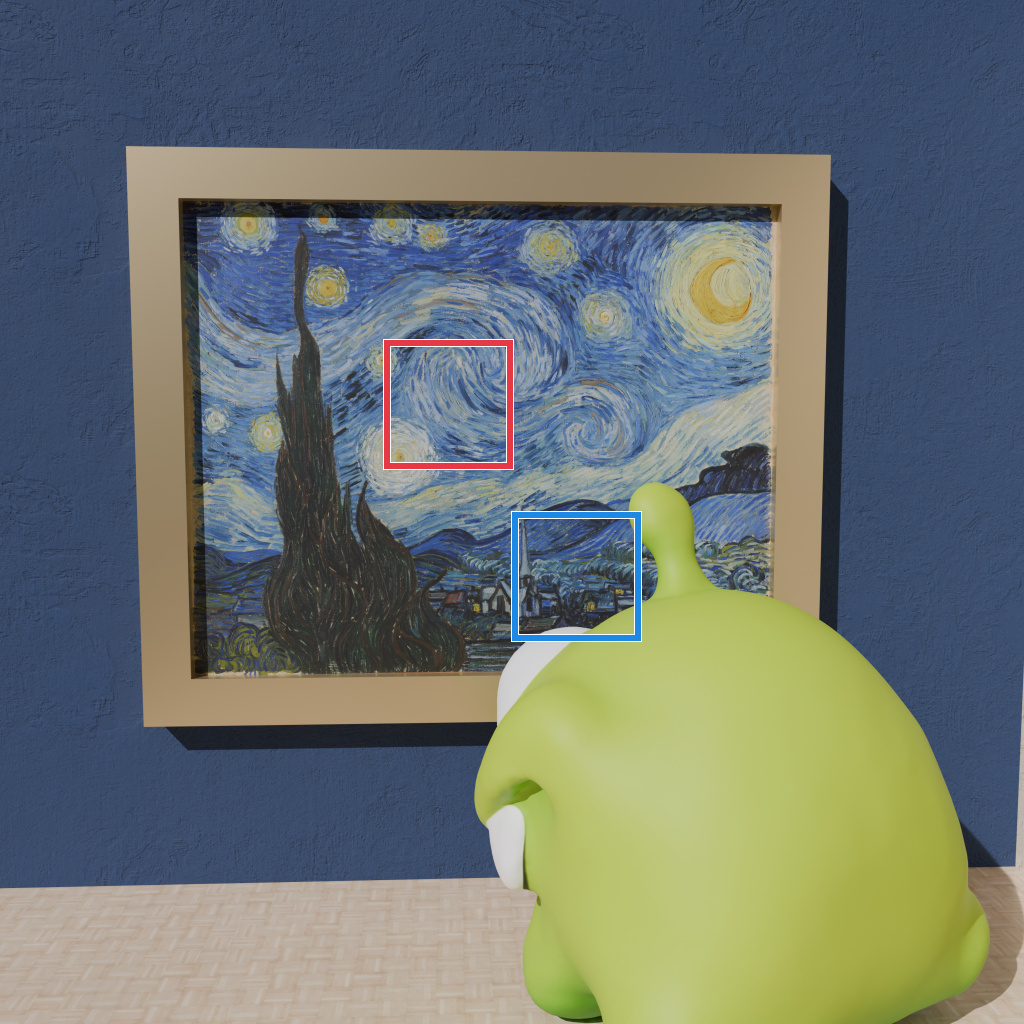}
        & \rsPair{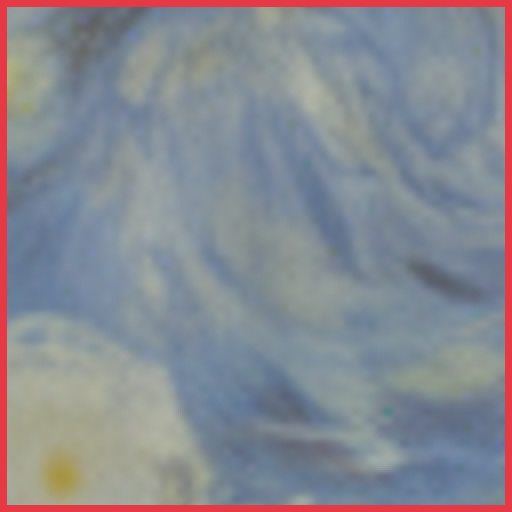}{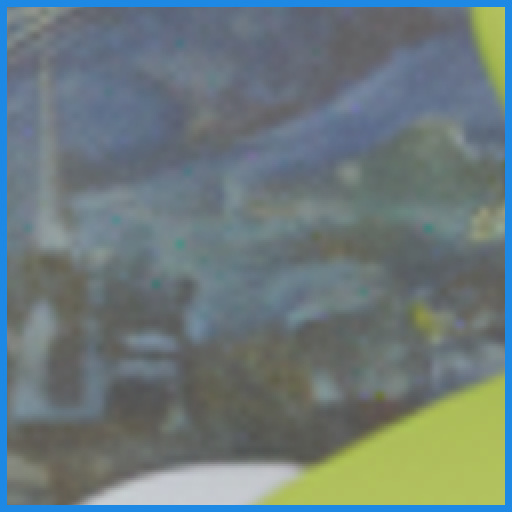}
        & \rsPair{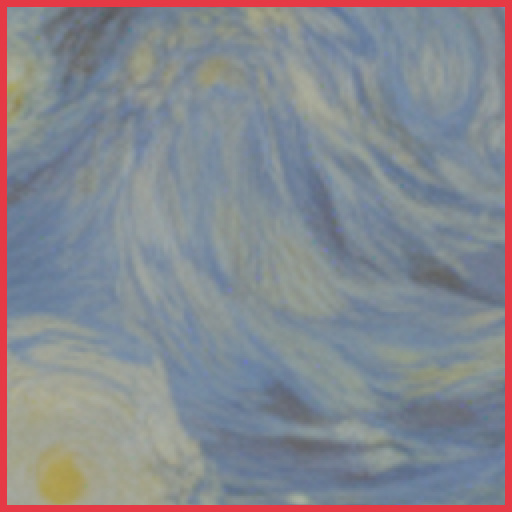}{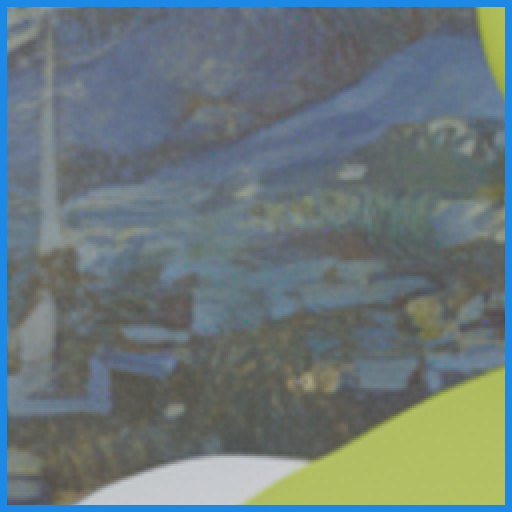}
        & \rsPair{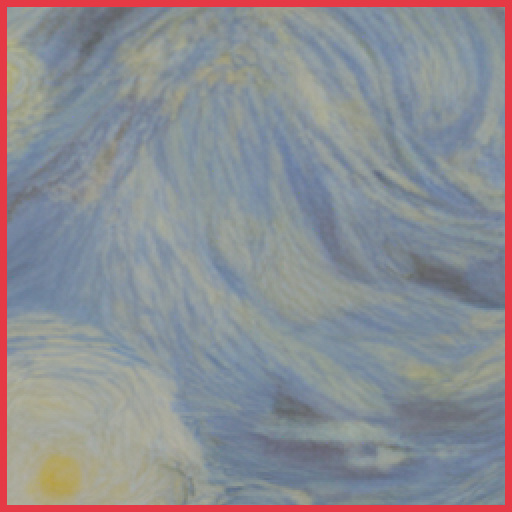}{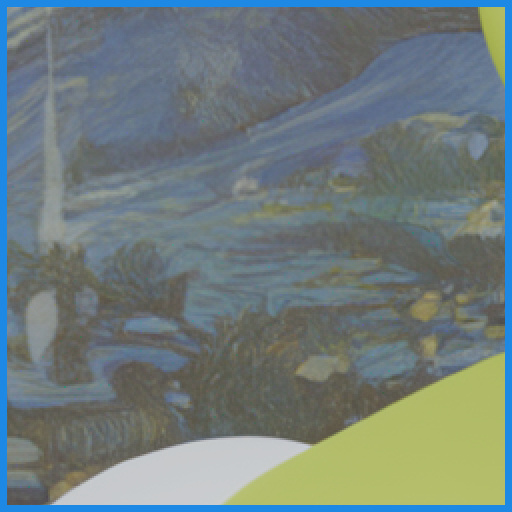}
        & \rsPair{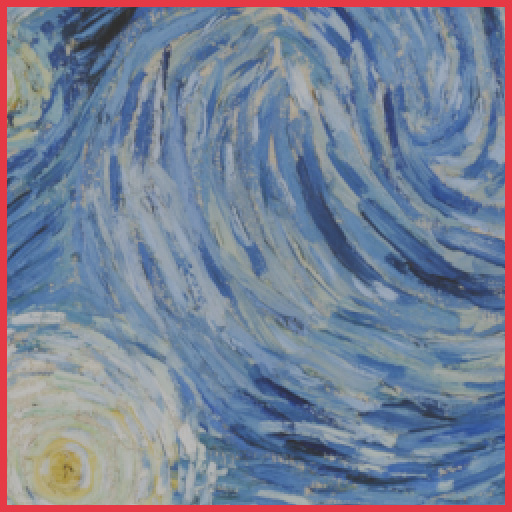}{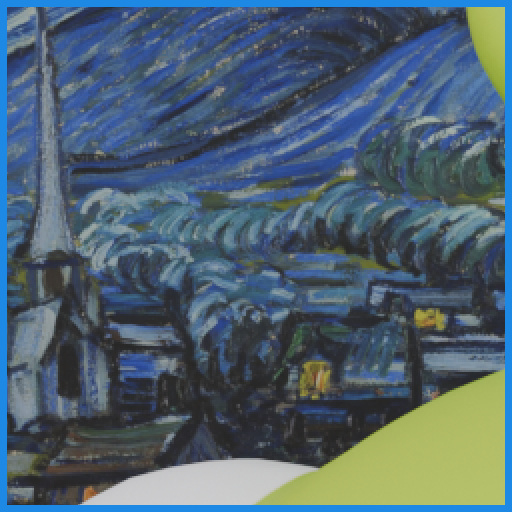}
    \end{tabular}
    \vspace{-4pt}
    \caption{\textbf{Output resolution scaling} ($5$-step mode). Although trained exclusively at $512 \times 512$ image resolution, \paper extends directly to $1024 \times 1024$ and $2048 \times 2048$ at inference without retraining or architectural changes. Compared with bicubic upsampling of the $512 \times 512$ render, native high-resolution decoding progressively sharpens dielectric glassware contours, refractions, metallic table legs, and cast shadows (\textbf{Mason Jars}) as well as fine brushwork and architectural silhouettes (\textbf{Starry Night}), without window or tile boundary artifacts.}
    \label{fig:supp_resolution_scaling}
    \vspace{-5pt}
\end{figure*}

%% file: supp/7_non_mesh_primitives.tex
\section{Rendering Non-Mesh Scene Primitives}
\label{sec:supp_non_mesh}

Because \paper voxelizes surface and material features onto a sparse $1024^3$ grid (\cref{sec:method_slat}) instead of tokenizing mesh faces~\cite{zeng2025renderformer,zeng2026renderformer}, its input is not restricted to meshes: primitives such as tessellated B-rep CAD and 3D Gaussian splats can be rendered without retraining, as long as surface occupancy and PBR materials can be sampled onto the grid (\cref{fig:supp_non_mesh}).

\paragraph{NURBS and B-rep CAD.}
Non-uniform rational B-spline (NURBS) surfaces and boundary-representation (B-rep) solids, the native primitives of CAD and industrial design, are tessellated from their \texttt{STEP} files in OpenCASCADE and then voxelized.

\paragraph{3D Gaussian splatting.}
For 3DGS~\cite{kerbl20233d}, we fuse the splats' rendered depth into a TSDF surface for occupancy and normals and project the splat colors onto its voxels.
Since 3DGS bakes the capture illumination into these colors, photorealistic rendering additionally requires an estimated G-buffer (albedo, roughness, metallic)~\cite{jiang2024gaussianshader,liang2024gs,liang2025diffusion}; without it, the splat color must serve as the diffuse albedo and the remaining PBR attributes fall back to default values, yielding a physically inaccurate appearance (\cref{fig:supp_non_mesh}, bottom).

\InputIfFileExists{fig/supp_gs_insertion.tex}{}{}

%% file: supp/10_resolution_scaling.tex
\section{Image Resolution Scaling}
\label{sec:supp_resolution_scaling}

Although \paper is trained exclusively on $512 \times 512$ images ($64 \times 64$ FLUX.2~\cite{labs2025flux} latents), its two-stage formulation contains no fixed-resolution spatial buffers and extends naturally to higher output resolutions at inference without retraining or architectural modification (\cref{fig:supp_resolution_scaling}).

\vspace{-3pt}
\paragraph{Resolution-agnostic decoding.}
Because the hybrid scene encoder $\mathcal{E}$ operates purely in 3D on the sparse voxel grid (\cref{sec:method_slat}), the scene radiance tokens $\mathcal{Z}$ are independent of image resolution and are computed once per scene and reused across arbitrary target resolutions.
In the camera flow decoder $\mathcal{D}_\theta$ (\cref{sec:method_hybrid}), every spatial operation generalizes directly across $(H/8) \times (W/8)$ latent grids:
(i)~each $8 \times 8$ pixel patch is conditioned on its bundle of camera rays;
(ii)~cross-attention to $\mathcal{Z}$ applies 3D RoPE on continuous 3D camera-to-voxel displacements $\tilde{\boldsymbol{p}}_j - \boldsymbol{o}$, independent of 2D image dimensions; and
(iii)~image-plane self-attention operates within shifted $8 \times 8$-token local windows~\cite{liu2021swin} where 2D RoPE encodes only relative offsets inside each window, avoiding out-of-distribution positional extrapolation when scaling from $64^2$ ($512^2$) to $128^2$ ($1024^2$) or $256^2$ ($2048^2$), followed by a convolutional latent readout head and the frozen 2D VAE.
Rendering at $1024 \times 1024$ or $2048 \times 2048$ therefore requires only generating camera rays at the target resolution and sampling initial Gaussian noise at $(H/8) \times (W/8)$, keeping all model weights, window sizes, and RoPE frequencies unchanged.

\vspace{-3pt}
\paragraph{High-resolution rendering behavior.}
\Cref{fig:supp_resolution_scaling} compares $512 \times 512$ renders (bicubic-upsampled to $2048^2$) against zero-shot native decoding at $1024^2$ and $2048^2$ alongside $2048^2$ path-traced references on \emph{Mason Jars} and \emph{Starry Night}.
Whereas bicubic upsampling blurs faceted glassware, thin metallic table legs, cast shadow boundaries, and fine brushwork, native $1024^2$ and $2048^2$ decoding recover crisp silhouettes, refractive contours, and surface detail without window or tile boundary seams.

%% file: supp/0_video_material.tex
\section{Video Material}
\label{sec:supp_video}

The supplementary video opens with a dynamic showcase reel featuring rotating lighting, falling glassware with moving caustics, deforming objects, and camera fly-throughs, followed by a brief overview of \paper's formulation and architecture (\cref{sec:method}).
It then compares held-out scenes rendered along continuous camera trajectories and under a rotating environment map against path-traced references and \rftwo~\cite{zeng2026renderformer}, and closes with downstream applications: 3D Gaussian splats rendered in mesh scenes, NURBS / B-rep CAD assemblies (\cref{sec:supp_non_mesh}), robotic simulation, and inverse rendering (\cref{sec:supp_inverse}).

\paragraph{Dynamic scene rendering.}
As an application outside our static-scene scope (\cref{sec:conclusion}), the video renders dynamic lighting, falling and deforming objects, and robotic workflows with realistic shadows, reflections, and caustics, despite training with zero video data or temporal supervision (\cref{sec:supp_data,sec:supp_consistency}).
However, because the static encoder $\mathcal{E}$ cannot reuse geometry encodings across frames, every frame must be re-voxelized ($1024^3$) and re-encoded from scratch before decoding.
This forfeits encode-once amortization and our speed advantage (\cref{tab:supp_runtime_breakdown}) and imposes no temporal constraint across consecutive encodings, leaving native dynamic token reuse to future work.